\documentclass{article}
\newif\ifarxiv
\arxivtrue
\usepackage{iclr2027_conference,times}
\ifarxiv\iclrfinalcopy\fi
\usepackage[T1]{fontenc}
\usepackage[utf8]{inputenc}
\usepackage{amsmath,amssymb,amsthm,mathtools}
\usepackage{graphicx,booktabs}
\usepackage{algorithm}
\usepackage[noend]{algorithmic}
\usepackage{microtype}
\usepackage[hidelinks]{hyperref}
\usepackage[capitalize,noabbrev]{cleveref}
\newtheorem{theorem}{Theorem}[section]
\newtheorem{proposition}[theorem]{Proposition}
\newtheorem{lemma}[theorem]{Lemma}
\newtheorem{corollary}[theorem]{Corollary}
\theoremstyle{definition}
\newtheorem{definition}[theorem]{Definition}
\newtheorem{assumption}[theorem]{Assumption}
\newtheorem{remark}[theorem]{Remark}

\allowdisplaybreaks[2]
\hypersetup{pdftitle={Gradient-Descent Based Convergence and Error Analysis for Flow Matching in Deep ReLU Networks},
  pdfauthor={Emile Anand, Archer Wang, Marin Soljacic}}
\title{Gradient-Descent Based Convergence, Error Analysis, and Sampling Guarantees for Flow Matching in Deep ReLU Networks}

\author{Emile Anand \\ Georgia Tech \\ Atlanta, GA \\ \texttt{emile@gatech.edu} \And Archer Wang \\ MIT \\ Cambridge, MA \\ \texttt{archerdw@mit.edu} \And Marin Soljačić\\ MIT \\ Cambridge, MA \\ \texttt{soljacic@mit.edu}}

\begin{document}
\maketitle
\ifarxiv\lhead{}\fi
\begin{abstract}
Flow matching has proven to be a highly efficient technique for generative modeling of complex data. It learns the velocity field of a continuous normalizing flow by least-squares regression on simple displacement labels. Most existing theoretical analyses of flow models assume that the velocity has already been approximated to a certain accuracy, and then use this a priori bound to control the error of generation. We provide a quantitative understanding of the whole generation process, from training to sampling. Given $n$ observations from a target on $[0,1]^d$, we pair each target and training time with an independent Gaussian source and run full-batch gradient descent on every weight and hidden bias of a fully connected ReLU network of any fixed depth. The trained network generates samples by explicit Euler integration. For fixed $d>4$, the root-mean-square terminal Wasserstein-2 error of this sampler is $O_d(n^{-1/d})$. Our bound separates the contributions of optimization, finite width and training grid, target estimation, stopping time, and Euler discretization. We also show that vanishing training loss can coexist with a large terminal error for a bias-free network trained only in its hidden layers.
\end{abstract}

\section{Introduction}\label{sec:intro}
Flow matching has emerged as a powerful alternative to diffusion models for generative modeling, offering simpler training objectives and more stable sample generation \citep{lipman2023flowmatchinggenerativemodeling,liu2022flow,albergo2023building}. Given samples from a source distribution $\pi_0$ (typically Gaussian) and a target distribution $\pi_1$, flow matching learns a time-dependent velocity field $v(x,t)$ that transports $\pi_0$ to $\pi_1$ through the ODE $\mathrm{d}Z_t=v(Z_t,t)\,\mathrm{d}t$. Training requires only samples of endpoints and times. For the linear interpolant $X_t=(1-t)G+tY$ between a source $G$ and a target $Y$, the regression label is simply the displacement $Y-G$.

While the empirical success of flow-based and diffusion generative models has been substantial \citep{esser2024scaling,lipman2024flowguide,wang2026unsupervised}, theoretical analyses of flow matching have so far treated the stages of the pipeline separately. Prior work bounds how an error in the velocity propagates to the generated distribution \citep{benton2024errorboundsflowmatching,chen2023probabilityflow}, studies the approximation power of neural networks for the optimal velocity and the statistical error of empirical risk minimization \citep{zhou2025an,fukumizu2025flow,gaur2025generative}, and analyzes the discretization error of ODE solvers given an accurate velocity. These analyses generally take for granted that training has already produced an accurate velocity field. The closest results are those of \citet{he2026theoryflowmatchingneural}, who connect gradient descent on a two-layer velocity network to a $W_1$ sampling guarantee, \citet{zhou2025an}, who obtain $W_2$ guarantees for bounded targets through empirical risk minimization, and \citet{kunkel2025minimax}, who use the smoothed empirical distribution as a reference for flow matching. We instead analyze a specified finite gradient descent checkpoint of a deep network, sampled with ordinary Euler steps, and obtain the sharp worst-case target-sample rate $n^{-1/d}$ in $W_2$. While we defer a more detailed study of the related work to Appendix~\ref{app:related}, we point to a gap in the literature that is central in practice.
\begin{center}
\emph{How does gradient-based training of the neural velocity field affect end-to-end generation quality?}
\end{center}

Closing this gap is non-trivial for reasons specific to flow matching. The velocity field must be learned jointly across all $t\in[0,T]$, so optimization couples a continuum of regression problems. Many endpoint pairs pass through the same neighborhood in space and time. The population-optimal field therefore averages different displacements, even though a wide network can match every displacement in a finite dataset, and a small empirical loss says little by itself about the generated samples. For example, a network trained by gradient descent can reach a small training loss while its samples stay far from the target in Wasserstein distance (Section~\ref{subsec:small-loss-large-error}). Finally, any residual velocity error compounds along the ODE trajectory at sampling time. Recent work by \citet{wang2024evaluatingdesignspacediffusionbased} proves exponential convergence of gradient descent for overparameterized score networks in diffusion models, and \citet{han2024neural} analyze the optimization and generalization of neural score estimation. These analyses rely on the score-matching structure and do not transfer directly to flow matching, whose objective regresses against the displacement $Y-G$ rather than a score.

\subsection{Contributions}\label{subsec:contributions}
Our main contribution is an end-to-end, optimization-aware analysis of flow matching with deep ReLU velocity networks. We follow the gradient descent iterates of a fully connected network of any fixed depth together with the Euler sampler built from them, and we count independent target observations separately from simulated Gaussian inputs.

\begin{itemize}
 \item \textbf{Training every layer.} Algorithm~\ref{alg:all-layers} trains all weights and biases of a deep ReLU network by gradient descent, with a fresh Gaussian source per target and time. Conditional on the targets, the labels estimate the empirical posterior velocity, and at any fixed horizon the wide network tracks kernel gradient descent with the last-hidden-layer kernel.
 \item \textbf{Terminal error and rate.} For $d>4$, Theorem~\ref{thm:all-layers} splits the terminal error into five terms, and Corollary~\ref{cor:all-layers} gives the rate $n^{-1/d}$ for every target on the cube. We quantify the width, training times, gradient updates and Euler steps that suffice for this rate in the Appendix.
 \item \textbf{Bias-free network.} For a bias-free network trained in its hidden layers, Theorem~\ref{theorem: learning error} proves geometric decay of the empirical loss under separation assumptions. Theorem~\ref{thm:gd-terminal-counterexample} and Proposition~\ref{prop:point-terminal} show that this network can reach small training loss with large terminal error.\looseness=-1
\end{itemize}

\section{Preliminaries}\label{sec:setup}

\textbf{Notation.}
We denote $[N]\coloneqq\{1,\ldots,N\}$. For symmetric matrices $A$ and $B$, we say $A\preceq B$ if $B-A$ is positive semidefinite. We denote the identity matrix in $\mathbb R^{d\times d}$ by $I_d$. We use $\|\cdot\|$ for the Euclidean norm of a vector, $\|\cdot\|_{\rm op}$ for the operator norm of a matrix, and $\|\cdot\|_{\rm F}$ for its Frobenius norm. For a probability measure $\pi$ on $\mathbb R^d$ and a vector field $v$, we define $\|v\|_{L^2(\pi)}\coloneqq(\int\|v(x)\|^2\,\mathrm{d}\pi(x))^{1/2}$. We use $O(\cdot)$ to hide absolute constants, a subscript such as $O_d(\cdot)$ to indicate the parameters on which the hidden constant depends, and $\widetilde O(\cdot)$ to hide polylogarithmic factors. Given distributions $\mu$ and $\nu$ with finite second moments, the Wasserstein-2 distance is
$W_2(\mu,\nu)\coloneqq\inf_{\gamma\in\Pi(\mu,\nu)}\sqrt{\mathbb E_{(x,y)\sim\gamma}\|x-y\|^2}$, where $\Pi(\mu,\nu)$ is the set of all couplings of $\mu$ and $\nu$, i.e. distributions on $\mathbb R^d\times\mathbb R^d$ whose marginals are $\mu$ and $\nu$ on the first and second factors, respectively. Finally, the KL-divergence is $\mathrm{KL}(p\,\|\,q)=\int\log(\mathrm{d}p/\mathrm{d}q)\,\mathrm{d}p$, and $\sigma(u)=\max\{u,0\}$ denotes the ReLU, applied coordinatewise to vectors. 

\textbf{Continuous normalizing flows (CNF).}
Consider a probability density path $p:[0,1]\times\mathbb R^d\to\mathbb R_{\ge0}$ with $\int p_t(x)\,\mathrm{d}x=1$ for every $t$, and a time-dependent vector field $v:[0,1]\times\mathbb R^d\to\mathbb R^d$. The field $v_t$ generates a flow $\phi_t:\mathbb R^d\to\mathbb R^d$ through
$\frac{\mathrm{d}\phi_t(x)}{\mathrm{d}t}=v_t(\phi_t(x))$ and $\phi_0(x)=x$. If $v_t=v_\theta(\cdot,t)$ is a neural network parameterized by $\theta$, then $\phi_t$ is called a CNF \citep{chen2018neural,grathwohl2019ffjord}. The density at time $t$ is the push-forward $p_t=[\phi_t]_\sharp p_0$, given by
$p_t(x)=p_0(\phi_t^{-1}(x))|\det\frac{\partial\phi_t^{-1}(x)}{\partial x}|$.

\textbf{Flow matching.}
Take independent $G\sim\pi_0=N(0,I_d)$ and $Y\sim\pi_1$, write $U=Y-G$, and let $\pi_t$ denote the law of the linear interpolant $X_t=(1-t)G+tY$. We want to find an ODE $\mathrm{d}Z_t=v(Z_t,t)\,\mathrm{d}t$ on $[0,1]$ which ensures that if $Z_0\sim\pi_0$, then $Z_1\sim\pi_1$. \citet{lipman2023flowmatchinggenerativemodeling} show that such a vector field can be found by solving the regression problem
\begin{equation}\label{eq:fm-population}
 v^*\in\arg\min_v\int_0^1\mathbb E\big\|U-v(X_t,t)\big\|^2\,\mathrm{d}t .
\end{equation}
This framework generalizes continuous normalizing flows \citep{chen2018neural,grathwohl2019ffjord,papamakarios2021normalizing,dinh2017density,kingma2018glow} and provides a principled approach to generative modeling \citep{rezende2015variational,kingma2014auto,goodfellow2014generative,lipman2024flowguide}. Unlike diffusion models \citep{sohl2015deep,ho2020denoising,song2021scorebased}, which define a forward noising process and learn its score, flow matching regresses directly on a velocity along a prescribed interpolant. The exact minimum of \eqref{eq:fm-population} is attained by the conditional mean $v^*(x,t)=\mathbb E[U\mid X_t=x]$, which we approximate by neural networks. To avoid the singularity of $v^*$ as $t\uparrow1$, we clip the time interval at a terminal time $T<1$ \citep{zhou2025an}. Fix $0<T<1$ and a deterministic time law $\rho$ on $[0,T]$, which may be normalized Lebesgue measure or a set of discrete collocation weights. For any square-integrable field $v$ we define
\begin{equation}\label{eq:fm-clipped}
 L_\rho(v)=\int\mathbb E\big\|U-v(X_t,t)\big\|^2\,\mathrm{d}\rho(t).
\end{equation}
\begin{lemma}[Excess risk]\label{lem:excess-risk}
The field $v^*$ minimizes $L_\rho$ over all square-integrable vector fields, uniquely up to $\mathrm{d}\rho(t)\,\mathrm{d}\pi_t(x)$-null sets, and
\begin{equation}\label{eq:pop-risk}
 \mathcal E_\rho(v)\coloneqq L_\rho(v)-L_\rho(v^*)
 =\int\mathbb E\big\|v(X_t,t)-v^*(X_t,t)\big\|^2\,\mathrm{d}\rho(t).
\end{equation}
\end{lemma}
\begin{proof}
Fix $t$ and write $v=v(X_t,t)$ and $v^*=v^*(X_t,t)$. Expanding the square and conditioning the cross term on $X_t$ gives
\begin{align*}
 \mathbb E\|U-v\|^2
 &=\mathbb E\|U-v^*\|^2+\mathbb E\|v^*-v\|^2+2\,\mathbb E\big\langle U-v^*,\,v^*-v\big\rangle\\
 &=\mathbb E\|U-v^*\|^2+\mathbb E\|v^*-v\|^2+2\,\mathbb E\big\langle \mathbb E[U\mid X_t]-v^*,\,v^*-v\big\rangle\\
 &=\mathbb E\|U-v^*\|^2+\mathbb E\|v^*-v\|^2 ,
\end{align*}
since $\mathbb E[U\mid X_t]=v^*$. Integrating over $t\sim\rho$ yields \eqref{eq:pop-risk}, and the right-hand side vanishes exactly when $v=v^*$ almost everywhere.
\end{proof}
For a fitted field, the expectation in \eqref{eq:pop-risk} uses fresh endpoints, conditional on the fit. At positive times below one, $U=(Y-X_t)/(1-t)$. If $Y$ is nonconstant, then the Gaussian likelihood is everywhere positive, the posterior of $Y$ given $X_t$ is equivalent to its prior, and the minimal conditional squared loss is positive. Thus a small empirical displacement loss alone does not bound \eqref{eq:pop-risk}. For a law $P$ with finite second moment, we measure sampling accuracy by $W_2(P,\pi_1)$.
\begin{assumption}[Bounded support]\label{ass:bounded-support}
The target distribution $\pi_1$ is supported on $[0,1]^d$.
\end{assumption}
Under Assumption~\ref{ass:bounded-support}, the optimal velocity is Lipschitz in space on every clipped time interval, with a constant that diverges as $t\uparrow1$. This is the regularity that \citet[Lemmas 1.3 and 1.4]{zhou2025an} use for their discretization analysis.
\begin{lemma}[Spatial regularity of $v^*$]\label{lem:vstar-lipschitz}
Suppose Assumption~\ref{ass:bounded-support} holds. Then, for each $0\le t<1$,
\begin{align*}
 \frac{1}{1-t}
 \le\operatorname{Lip}_x\big(v^*(\cdot,t)\big)
 \le\frac{1}{1-t}+\frac{t\,d}{4(1-t)^3}.
\end{align*}
In particular $v^*$ is spatially Lipschitz on $\mathbb R^d\times[0,T]$ with constant at most $(1-T)^{-1}+Td/[4(1-T)^3]$.
\end{lemma}
We prove Lemma~\ref{lem:vstar-lipschitz} in Appendix~\ref{sec:compact-regularity}.

\section{Learning the Velocity Field}\label{sec:learning}
\textbf{Training objective.}
Let $\pi_0=N(0,I_d)$ be the source distribution and let $\pi_1$ be the target distribution. Draw $n$ independent target observations $Y_1,\ldots,Y_n\sim\pi_1$. We discretize the time integral using $N$ deterministic collocation points $t_j=jT/N$ for $j\in[N]$. For every $i\in[n]$ and $j\in[N]$, a training observation and its displacement label are $X_{ij}=(1-t_j)G_{ij}+t_jY_i$ with $U_{ij}=Y_i-G_{ij}$. One may draw all $G_{ij}\sim N(0,I_d)$ independently (the \emph{independent-source} design), or share a single source $G_i$ at every time for target $i$ (the \emph{shared-source} design). In both cases the Gaussians are drawn once before training, and the same frozen observations are reused at every gradient step. For each fixed field, the expected empirical risks of the two designs agree with $L_\rho$ for the uniform weights $\rho=N^{-1}\sum_j\delta_{t_j}$. Pairing all targets with a common bank of random source and time samples also gives the continuous population risk in expectation when times are uniform. Appendix~\ref{sec:empirical-designs} shows how a common deviation bound transfers between designs and gives an example in which their empirical minimizers have different laws. We use the independent-source design and the empirical objective
\begin{equation}\label{eq:all-layers-loss}
 \widehat L(\theta)=\frac{1}{2nN}\sum_{i=1}^n\sum_{j=1}^N\big\|f_\theta(X_{ij},t_j)-U_{ij}\big\|^2 .
\end{equation}
\textbf{Architecture.}
We now describe the neural network. Fix the number of hidden layers $D\ge1$ and the width $m$. Absorbing time into the input by augmenting the dimension, we write $z=(x,t)\in\mathbb R^{d+1}$. Let $W^1\in\mathbb R^{m\times(d+1)}$, $W^\ell\in\mathbb R^{m\times m}$ for $2\le\ell\le D$, $b^\ell\in\mathbb R^m$ for $\ell\in[D]$, and $A\in\mathbb R^{d\times m}$. For $\theta=(A,W^1,b^1,\ldots,W^D,b^D)$, the fully connected ReLU network with biases has activations and output $h^1(z)=\sigma\big(W^1z+b^1\big)$, $h^\ell(z)=\sigma\big(W^\ell h^{\ell-1}(z)/\sqrt m+b^\ell\big)$ for $2\le\ell\le D$, and $f_\theta(z)=Ah^D(z)/\sqrt m$. Here, the $1/\sqrt m$ factors are standard scalings in analyses of wide networks \citep{jacot2018neural,lee2019wide,du2019gradient,allen2019convergence}. The hidden weights and biases are initialized independently of the observed targets, with independent standard Gaussian entries, and the output matrix is initialized at $A=0$. Algorithm~\ref{alg:all-layers} then updates all parameters by gradient descent.\looseness=-1

\begin{algorithm}[tb]
\caption{Flow Matching with Full-Batch Gradient Descent on Every Layer}
\label{alg:all-layers}
\begin{algorithmic}[1]
\REQUIRE Targets $Y_1,\ldots,Y_n$, terminal time $T\in(0,1)$, depth $D$, width $m$, grid size $N$, number of gradient steps $J$
\STATE Set $t_j=jT/N$ and draw independent $G_{ij}\sim N(0,I_d)$ for $i\in[n]$, $j\in[N]$
\STATE Form $X_{ij}=(1-t_j)G_{ij}+t_jY_i$ and $U_{ij}=Y_i-G_{ij}$
\STATE Draw all entries of $W^\ell,b^\ell$ independently from $N(0,1)$, and set $A=0$ and $\eta=1/[4D(d+1)]$
\FOR{$r=0,\ldots,J-1$}
\STATE $\theta_{r+1}\gets\theta_r-\eta\nabla_\theta\widehat L(\theta_r)$ \hfill (with $\sigma'(0)=0$)
\ENDFOR
\RETURN $f_{\theta_J}$
\end{algorithmic}
\end{algorithm}

\subsection{Universal Function Approximation}\label{subsec:kernel-approx}

\textbf{The role of the zero output matrix.}
At $A=0$, the gradient of the prediction with respect to any hidden matrix or bias vanishes, so the first gradient step changes only $A$. Subsequent steps also update the hidden layers. At a prescribed finite horizon $J$ and fixed depth, however, each hidden matrix or bias vector moves by $O_{\mathbb P,J,d,D}(m^{-1/2})$ in Frobenius or Euclidean norm as $m$ grows. The limiting predictor therefore follows kernel gradient descent with the fixed covariance kernel of the last hidden features, also called the neural network Gaussian process (NNGP) kernel \citep{neal1996bayesian,lee2018deep,matthews2018gaussian}. At initialization all hidden-parameter blocks of the neural tangent kernel vanish, which leaves only the output block \citep{jacot2018neural,lee2019wide}. This is the random-feature regime of \citet{rahimi2007random}, with features drawn from a deep ReLU network. On a fixed design, kernel gradient descent stays in the span of the observed kernel sections. The reproducing kernel Hilbert space (RKHS) of this kernel supplies the comparison functions for the analysis, so the analogue of universal function approximation \citep{zhou2025an,yarotsky2017errorboundsapproximationsdeep} is an approximation theorem in that space with a controlled norm.

\textbf{The limiting kernel.}
For $z,z'\in\mathbb R^{p}$ with $p=d+1$ and $g\sim N(0,I_{p+1})$, let $k_1(z,z')=\mathbb E\big[\sigma(g\cdot(z,1))\,\sigma(g\cdot(z',1))\big]$, and $k_\ell(z,z')=\mathbb E\big[\sigma(\xi_z)\,\sigma(\xi_{z'})\big]$ for $2\le\ell\le D$, where $(\xi_z,\xi_{z'})$ is a centered Gaussian pair with covariance $k_{\ell-1}+1$. These are the arc-cosine kernels of \citet{cho2009kernel} with an added bias, which act coordinatewise on the vector output. We write $\mathcal H$ for the RKHS of $k_D$. Appendix~\ref{subsec:all-layers-kernel} shows that $k_D\succeq4^{1-D}k_1$ and $k_D(z,z)\le D(1+\|z\|^2)$, so that $\|h\|_{\mathcal H}\le2^{D-1}\|h\|_{\mathcal H_{k_1}}$ for all $h\in\mathcal H_{k_1}$.
Writing $g=(\rho u,-\rho a)$ with $\rho>0$, $u\in\mathbb S^{p-1}$ and $a\in\mathbb R$ gives $\sigma(g\cdot(z,1))=\rho\,(u\cdot z-a)_+$. Integrating out the radius $\rho$ expresses $k_1$ through ReLU ridge features,\looseness=-1
\begin{equation}\label{eq:k1-features}
 k_1(z,z')=\int_{\mathbb S^{p-1}}\int_{\mathbb R}(u\cdot z-a)_+\,(u\cdot z'-a)_+\,w_p(a)\,\mathrm{d}a\,\mathrm{d}u,
 \qquad w_p(a)=c_p(1+a^2)^{-(p+3)/2},
\end{equation}
where $\mathrm{d}u$ is the normalized surface measure. Consequently, every function of the form $h(z)=\int\!\!\int c(u,a)(u\cdot z-a)_+w_p(a)\,\mathrm{d}a\,\mathrm{d}u$ lies in $\mathcal H_{k_1}$ with $\|h\|_{\mathcal H_{k_1}}\le\|c\|_{L^2(w_p\,\mathrm{d}a\,\mathrm{d}u)}$.

\begin{theorem}[Universal function approximation]\label{prop:kernel-approx}
Fix $0<T<1$ and a probability measure $\nu$ on $[0,1]^d$. Draw $t\sim\operatorname{Unif}[0,T]$, $Y\sim\nu$ and $G\sim N(0,I_d)$ independently, and let $\mu$ be the law of $z=((1-t)G+tY,t)$ and $v(x,t)=\mathbb E[Y-G\mid (1-t)G+tY=x,\,t]$. There exist $C,b,c>0$, depending only on $d$, $D$ and $T$, such that for every $S\ge2$ there is $h_S\in\mathcal H^d$ with
$h_S(x,t)=v(x,t)$, whenever $\|x\|_\infty\le S\text{ and }0\le t\le T$, $\|h_S\|_{\mathcal H^d}\le C(1+S)^b$,
and $\|v-h_S\|_{L^2(\mu)}\le C(1+S)^be^{-cS^2}$.
The constants are uniform over all $\nu$ supported on the cube. In particular, for every $\varepsilon>0$ some $h\in\mathcal H^d$ with $\|h\|_{\mathcal H^d}\le C\,(1+\log(1/\varepsilon))^{b}$ satisfies $\|v-h\|_{L^2(\mu)}\le\varepsilon$.
\end{theorem}

\begin{proof}
We treat one output coordinate. The posterior formula for $v$ shows that every fixed-order derivative of $v$ is bounded by a polynomial in $1+\|x\|$, uniformly in $\nu$. Multiplying by smooth cutoffs equal to one on $[-S,S]^d\times[0,T]$ gives a compactly supported $h$ that agrees with $v$ on the box, and whose $L^1$ derivative norms grow polynomially in $S$. Fourier inversion in polar coordinates writes $h$ as a superposition of ridge functions,
\begin{align*}
 h(z)&=\int_{\mathbb S^{p-1}}F_u(u\cdot z)\,\mathrm{d}u,\qquad
 F_u(s)=c_p\operatorname{Re}\int_0^\infty\widehat h(ru)\,e^{irs}r^{p-1}\,\mathrm{d}r ,
\end{align*}
and $F_u$, $F_u'$ and $F_u''$ are bounded by $C(1+S)^b$. Taylor's formula with integral remainder then expresses each ridge profile through ReLUs on $|s|\le A=1+\sqrt dS+T$,
\begin{align*}
 F_u(s)
 &=F_u(-A)+(s+A)F_u'(-A)+\int_{-A}^{A}F_u''(a)\,(s-a)_+\,\mathrm{d}a\\
 &=\int_{-2A}^{-A}b_u(a)\,(s-a)_+\,\mathrm{d}a+\int_{-A}^{A}F_u''(a)\,(s-a)_+\,\mathrm{d}a,
\end{align*}
where the affine part is matched by a linear density $b_u$ on $[-2A,-A]$, where $(s-a)_+=s-a$. Thus,
\begin{align*}
 h(z)
 &=\int_{\mathbb S^{p-1}}\int_{-2A}^{A}\beta_u(a)\,(u\cdot z-a)_+\,\mathrm{d}a\,\mathrm{d}u=\int_{\mathbb S^{p-1}}\int_{\mathbb R}\frac{\beta_u(a)}{w_p(a)}\,(u\cdot z-a)_+\,w_p(a)\,\mathrm{d}a\,\mathrm{d}u
\end{align*}
with $\beta_u$ bounded by $C(1+S)^b$. Since $1/w_p$ is polynomially bounded on $[-2A,A]$, the coefficient $c=\beta_u/w_p$ has $L^2(w_p\,\mathrm{d}a\,\mathrm{d}u)$ norm at most $C(1+S)^{b}$ after enlarging $b$. By \eqref{eq:k1-features} and this embedding of $\mathcal H_{k_1}$ into $\mathcal H$, the right-hand side defines a function $h_S\in\mathcal H$ that agrees with $v$ on the box, with
\[
 \|h_S\|_{\mathcal H}\le2^{D-1}\|h_S\|_{\mathcal H_{k_1}}\le2^{D-1}\|c\|_{L^2(w_p\,\mathrm{d}a\,\mathrm{d}u)}\le C(1+S)^b .
\]
Outside the box, the reproducing property gives $\|h_S(z)\|\le C(1+S)^b(1+\|z\|)$ and $v$ grows at most linearly. Since $\|X_t\|_\infty\le1+\|G\|_\infty$, a Gaussian tail integral over $\{\|x\|_\infty>S\}$ gives the last bound. Choosing $S$ of order $\sqrt{\log(1/\varepsilon)}$ gives the final claim.
\end{proof}

This plays the role that the universal approximation theorem for sparse ReLU networks plays in the analysis of empirical risk minimization \citep{zhou2025an}. The difference is that the approximant is measured in the RKHS norm, which is exactly the quantity that controls kernel gradient descent in Proposition~\ref{prop:population-gd}. The representation \eqref{eq:k1-features} through ReLU ridge functions goes back to the Fourier arguments of \citet{barron1993universal}, and \citet{liu2025reluintegral} give a related representation of Sobolev functions.

\subsection{Training Approximation}\label{subsec:training-approx}
We now show how the trained network learns the velocity. Let $v_n$ be the field $v$ of Theorem~\ref{prop:kernel-approx} with $\nu=\widehat\pi_{1,n}=\frac1n\sum_i\delta_{Y_i}$, the empirical posterior velocity of Section~\ref{sec:generalization}. We analyze GD in two steps.

\textbf{From the network to kernel gradient descent.} Let $f_s=f_{\theta_s}$ and let $g^M_s$ start at zero and follow kernel gradient descent with $k_D$ on the same $M=nN$ frozen observations. In the weighted norm $\|f\|_*=\sup_z\|f(z)\|/(1+\|z\|^2)^{1/2}$, Appendix~\ref{subsec:all-layers-kernel} shows that
\[
 \max_{s\le J}\|f_s-g^M_s\|_*\le P\,(m^{-1}+\xi_m),
\]
where $\xi_m$ is the weighted uniform distance between the empirical and limiting feature kernels at initialization and $P$ has bounded moments at each fixed horizon. Conditional on the targets, the averages over the independent Gaussian sources converge to conditional expectations as $N\to\infty$. Thus $g^M_J$ approaches the population kernel iterate $g_0=0$, with $g_{s+1}=g_s-\eta\,\mathbb E_\mu\big[k_D(\cdot,z)\big(g_s(z)-v_n(z)\big)\big]$, where $\mu$ uses $\nu=\widehat\pi_{1,n}$ and uniform time on $[0,T]$. This step requires no continuity of the ReLU derivative and uses only the movement bounds on the hidden layers.

\textbf{Population kernel gradient descent.} The population iterates are gradient descent on half the squared raw displacement loss, and by Lemma~\ref{lem:excess-risk} applied to the empirical target they are also gradient descent toward $v_n$ in $L^2(\mu)$. The spectral theorem gives the following rate.

\begin{proposition}[Population kernel GD]\label{prop:population-gd}
Let $0<\eta\le1/\mathbb E_\mu k_D(z,z)$. For all $J\ge1$ and $h\in\mathcal H^d$,
\begin{align*}
 \|g_J-v_n\|_{L^2(\mu)}&\le\frac{\|h\|_{\mathcal H^d}}{\sqrt{\eta(2J+1)}}+\|v_n-h\|_{L^2(\mu)},\\
 \|g_J\|_{\mathcal H^d}&\le\|h\|_{\mathcal H^d}+\sqrt{\eta J}\,\|v_n-h\|_{L^2(\mu)} .
\end{align*}
Thus, there exists a $b'$, depending only on $d$, $D$ and $T$, such that $\|g_J-v_n\|_{L^2(\mu)}\le C\,(1+\log(J+2))^{b'}J^{-1/2}$ and $\|g_J\|_{\mathcal H^d}\le C\,(1+\log(J+2))^{b'}$.
\end{proposition}

The step size of Algorithm~\ref{alg:all-layers} is admissible, since $\mathbb E_\mu k_D(z,z)\le D(2+d)\le 4D(d+1)$. To obtain the rate, we take $h=h_S$ from Theorem~\ref{prop:kernel-approx} with $S=C'\sqrt{\log(J+2)}$ and $C'$ large enough that $C(1+S)^be^{-cS^2}\le C/(J+1)$. Then
\begin{align*}
 \|g_J-v_n\|_{L^2(\mu)}
 &\le\frac{\|h_S\|_{\mathcal H^d}}{\sqrt{\eta(2J+1)}}+\|v_n-h_S\|_{L^2(\mu)}\\
 &\le\frac{C(1+S)^b}{\sqrt{\eta(2J+1)}}+\frac{C}{J+1}\le C\,(1+\log(J+2))^{b'}J^{-1/2}.
\end{align*}
The truncation radius $S$ enters only the comparison function, and the proof is in Appendix~\ref{subsec:all-layers-approximation}.

\begin{remark}[Kernel regime]
Proposition~\ref{prop:population-gd} describes training in the lazy or kernel regime \citep{chizat2019lazy}, in which the hidden layers move by $O(m^{-1/2})$ over a fixed horizon. Related analyses of wide networks under gradient-based training include \citet{du2019gradient,arora2019fine,zou2020gradient,chaudhari2025peer}. Our estimates differ from these in three respects that flow matching requires. They are uniform over unbounded Gaussian inputs, they hold in mean square rather than on a fixed finite design, and they allow an independent Gaussian at each point of a time grid.
\end{remark}

\subsection{Empirical Optimization in a Bias-Free Network}\label{sec:hidden-gd}
We now study a second parameterization, closer to the overparameterized analyses of \citet{allen2019convergence} and \citet{wang2024evaluatingdesignspacediffusionbased}. It is a bias-free network with frozen input and output matrices whose $L$ hidden layers are trained by projected gradient descent. The result in this subsection concerns the empirical loss of this optimizer. Let $z_{ij}=(X_{ij},t_j)$. Here, both source designs use the fixed loss
\begin{equation}\label{eq:hidden-loss}
 \mathcal L_{\rm emp}(\theta)=\frac{1}{nN}\sum_{i=1}^n\sum_{j=1}^N\big\|v_\theta(z_{ij})-U_{ij}\big\|^2.
\end{equation}
The two designs have the same one-observation marginals and different geometry across times.

\textbf{Architecture and initialization.}
For an augmented input $z=(x,t)$, let $q_0=\sigma(W_0z)$, $q_\ell=\sigma(W_\ell q_{\ell-1})$ for $\ell\in[L]$, and $v_\theta(z)=W_{L+1}q_L$. The first matrix has size $m\times(d+1)$, the $L$ trainable matrices have size $m\times m$, and the readout has size $d\times m$. We modify the initialization of \citet{allen2019convergence} as follows. Draw independent $N(0,2/m)$ entries in $W_0,W_1^{(0)},\ldots,W_L^{(0)}$, write $W_0=[A\ a_{\rm time}]$, and condition on the high-probability event 
$\|A\|_{\rm op}\le B_x$, $\|a_{\rm time}\|\le B_t$, and $\max_{\ell\in[L]}\|W_\ell^{(0)}\|_{\rm op}\le R_{\rm hid}-s_{\rm hid}$, where $s_{\rm hid}>0$, $R_{\rm hid}-s_{\rm hid}>2\sqrt2$ and $B_x,B_t>\sqrt2$ are fixed. Independently draw a matrix $G$ with independent $N(0,1/d)$ entries and set $W_{L+1}=a_{\rm out}G/\|G\|_{\rm op}$. Normalizing by a positive scalar preserves the Gaussian directions of the output columns, which our gradient lower bound uses. Freeze both $W_0$ and $W_{L+1}$ and, starting at $\theta^{(0)}=(W_1^{(0)},\ldots,W_L^{(0)})$, run
\[
 \theta^{(k+1)}
 =\Pi_{\Theta_{\rm hid}}\big(\theta^{(k)}-h\nabla\mathcal L_{\rm emp}(\theta^{(k)})\big),
 \qquad
 \Theta_{\rm hid}=\Big\{\theta:\max_{\ell\in[L]}\|W_\ell\|_{\rm op}\le R_{\rm hid}\Big\}.
\]
Here $\sigma'(0)=0$ fixes the backpropagation, and the projection in $\|\cdot\|_F$ clips the singular values at $R_{\rm hid}$. In practice this constraint is enforced by spectral normalization \citep{yoshida2017spectral,miyato2018spectral}. Since ReLU is $1$-Lipschitz and positively homogeneous, throughout the feasible set the spatial and temporal Lipschitz constants of $v_\theta$ are at most $a_{\rm out}R_{\rm hid}^LB_x$ and $a_{\rm out}R_{\rm hid}^LB_t$, respectively.

\begin{theorem}[Exponential convergence of GD]\label{theorem: learning error}
Fix $n,N,L\ge1$, $d\ge8$, $b\in(0,1]$ and $\delta\in(0,1)$. Condition on any target values $Y_i\in[0,1]^d$ with $\|Y_i\|\ge b\sqrt d$. Let $M=nN$,
\[
 g=\begin{cases}
 (1-T)^2/24,&\text{independent sources},\\
 \min\{(1-T)^2/24,\ b^2(T/N)^2/100\},&\text{shared sources},
 \end{cases}
\]
and $k_*=\max\{1,\lceil g^{-1}\log(2M)\rceil\}$. There exist constants $c_0,C>0$ depending only on $b$ and the fixed spectral bounds with the following property. For radius $\rho$, output gain $a_{\rm out}$, width $m$ and step size $h$, every update is feasible before projection, and simultaneously for all $K\ge0$, we have
\[
\Pr\left[\mathcal L_{\rm emp}(\theta^{(K)})
 \le16d\left(1-\frac{c_0}{n^2N(k_*+1)^{3/4}}\right)^K\right] \geq 1-\delta-\min\big\{1,\ 4Me^{-b^2d/8}+4M^2e^{-d/64}\big\}
\]
over the Gaussian sources and the accepted initialization. Importantly, $K\ge Cn^2N(k_*+1)^{3/4}\log(16d/\epsilon)$ suffices for $\mathcal L_{\rm emp}(\theta^{(K)})\le\epsilon$ when $0<\epsilon\le1$. At equality, the sufficient width is polynomial in $n,N,L,d,g^{-1}$ and $\log(1/\delta)$ and is independent of $\epsilon$.
\end{theorem}

For independent sources the iteration count scales as $K=\tilde{O}\big(n^2N(1-T)^{-3/2}\big)$. Now, on a shared path, adjacent observations have angular separation of order at most $(T/N)^2$ in $1-|\cos|$ under the norm bounds, and the second value of $g$ accounts for this dependence. The dimension condition controls the failure of the Gaussian design conditional on the target norms, and $d\ge\max\{8b^{-2}\log(8M/\eta),\,64\log(8M^2/\eta)\}$ makes that failure probability at most $\eta$.  

We prove Theorem~\ref{theorem: learning error}, adapting \citet{allen2019convergence} and \citet{wang2024evaluatingdesignspacediffusionbased}, in Appendix~\ref{section: learning error}. The key step is a lower bound on the gradient. Integrating it into a semi-smoothness property of the network, which we prove by stability arguments, gives the exponential rate. High-degree terms of the Gaussian ReLU covariance yield a lower spectral bound on the frozen feature Gram matrix. Reflecting Gaussian coordinates of the first trainable layer then exposes a gradient contribution from a target block with maximal residual. Bounds on the changes of the ReLU gates control the Jacobian along a parameter segment, and the resulting one-step decrease bounds the total distance moved from initialization. This also shows that the projections are inactive along the trajectory.

\begin{remark}[Optimality]\label{rem:hidden-optimality}
Theorem~\ref{theorem: learning error} guarantees geometric decay of the empirical training loss, with an iteration count that depends logarithmically on $1/\epsilon$. This matches the classical accuracy dependence of constant-step gradient descent on smooth strongly convex objectives, despite the non-convexity and non-smoothness of the neural objective \citep{kawaguchi2016deep}.
\end{remark}

\begin{remark}[Extension to SGD]\label{rem:sgd}
Our analysis can be extended to mini-batch SGD using similar techniques as \citet{allen2019convergence}. For mini-batches drawn from the fixed empirical objective \eqref{eq:hidden-loss}, the gradient lower bound and semi-smoothness estimates can be combined with stochastic-gradient moment bounds and concentration arguments that control the distance of the iterates from initialization.\looseness=-1
\end{remark}

\section{Generalization}\label{sec:generalization}

We now study how the training error propagates through the ODE integration to the generated samples. Following \citet{zhou2025an}, we relate the trained field to a reference velocity.

\textbf{The empirical posterior velocity.}
Condition on the $n$ targets and let $Y$ be uniform on the observed sample, so that $Y\sim\widehat\pi_{1,n}=n^{-1}\sum_i\delta_{Y_i}$. For an independent Gaussian $G$ and $X_t=(1-t)G+tY$, the regression function of the displacement is
\begin{equation}\label{eq:empirical-posterior}
 v_n(x,t)=\mathbb E[Y-G\mid X_t=x]
 =\frac{\mathbb E[Y\mid X_t=x]-x}{1-t}
 =\frac{1}{1-t}\Big(\sum_{i=1}^n\alpha_i(x,t)Y_i-x\Big),
\end{equation}
where $\alpha_i(x,t)\propto\exp\{-\|x-tY_i\|^2/[2(1-t)^2]\}$ are the posterior weights of the observed targets. This is the closed-form empirical flow-matching field studied by \citet{bertrand2025closedform}. Its exact flow at time $T$ has the law of $(1-T)G+TY$. Applying Lemma~\ref{lem:excess-risk} to the empirical target shows that, conditional on the targets, the raw displacement loss is minimized by $v_n$, and that its excess equals the squared $L^2$ distance to $v_n$. Algorithm~\ref{alg:all-layers} uses ordinary squared loss on raw labels. Since the sources in each target row are independent, its gradient approximates the gradient of this conditional regression problem as $N$ grows. Thus, $v_n$ moves the source to the empirical law $\widehat\pi_{1,n}$ rather than to $\pi_1$. The rate at which $\widehat\pi_{1,n}$ approaches $\pi_1$ is hence the statistical error.

\subsection{Total Error Decomposition}\label{subsec:total-error}
Fix the number of gradient steps $J$ and Euler steps $K$, and couple all samplers through the same fresh Gaussian $Z_0\sim N(0,I_d)$. Let $P^{f}$, $P^{g}$ and $P^{v}$ be the laws produced by $K$ uniform Euler steps of Algorithm~\ref{alg:discretized-sampling} with the fields $f_{\theta_J}$, $g_J$ and $v_n$, respectively. Let $Q_T$ be the law of the exact flow of $v_n$ at time $T$. Then $P^{f}=P_T^{J,K}$, and the triangle inequality for $W_2$ gives
{\small
\begin{equation}
 W_2(P_T^{J,K},\pi_1)
 \le\underbrace{W_2(P^{f},P^{g})}_{\text{finite width and training grid}}
 +\underbrace{W_2(P^{g},P^{v})}_{\text{optimization}}
 +\underbrace{W_2(P^{v},Q_T)}_{\text{Euler}}
 +\underbrace{W_2(Q_T,\widehat\pi_{1,n})}_{\text{stopping}}
 +\underbrace{W_2(\widehat\pi_{1,n},\pi_1)}_{\text{estimation}} .
 \label{eq:total-decomposition}
\end{equation}}%
Section~\ref{subsec:training-approx} controls the first two terms. The first term is the finite-width and training-grid error, which includes the Monte Carlo error of the simulated sources. Since the finite network tracks $g_J$ in a weighted supremum norm, it is at most any prescribed tolerance $e>0$ once $N$ and $m$ are large. For the second term, Proposition~\ref{prop:population-gd} bounds the $L^2(\mu)$ distance between $g_J$ and $v_n$. The design density is bounded below on a ball of radius of order $\sqrt{\log(2+J)}$, so this $L^2$ bound becomes a pointwise bound there. Coupling the two Euler schemes then gives $W_2(P^{g},P^{v})\le A_{d,D,T,K}J^{-\beta_{d,T}}$ for some $\beta_{d,T}>0$ (Appendix~\ref{subsec:all-layers-transport}). The empirical posterior velocity is spatially Lipschitz with linear growth, and each Euler step has local error of order $(1+\|Z_0\|)h^2$ with $h=T/K$. This gives $W_2(P^{v},Q_T)\le B_{d,T}/K$. Finally, coupling the interpolant $(1-T)G+TY$ with its own endpoint $Y$ bounds the stopping term,
\begin{align}
 W_2^2(Q_T,\widehat\pi_{1,n})
 &\le\mathbb E\big\|(1-T)G+TY-Y\big\|^2
 =(1-T)^2\,\mathbb E\|G-Y\|^2\notag\\
 &=(1-T)^2\big(\mathbb E\|G\|^2+\mathbb E\|Y\|^2\big)
 \le2d(1-T)^2 ,\label{eq:stopping-term}
\end{align}
where we used independence, $\mathbb E G=0$, $\mathbb E\|G\|^2=d$ and $\|Y\|^2\le d$.

The last term in \eqref{eq:total-decomposition} is the $W_2$-distance between an empirical measure and its population \citep{dudley1969speed,dereich2013constructive,fournier2015empirical,weed2019sharp}. For $d\ge5$ and the statistical scale $s_{n,d}=n^{-1/d}$, Lemma~\ref{lem:sharp-empirical} gives $\sqrt{\mathbb E\,W_2^2(\widehat\pi_{1,n},\pi_1)}\le C_{\rm stat}\,s_{n,d}$ for every target on the cube, with $C_{\rm stat}$ depending only on $d$, and Proposition~\ref{prop:empirical-confidence} gives a high-probability version. The exponent $1/d$ is sharp, even for arbitrary estimators (Appendix~\ref{app:sharp-empirical}).

The five terms in \eqref{eq:total-decomposition} are selected in a fixed order. First we choose the terminal time so that the stopping term \eqref{eq:stopping-term} is at the statistical scale. Then we choose $K$ to make the Euler term small, then $J$ to make the optimization term small at that $K$, and finally $N$ and $m$ to make the first term small at those $J$ and $K$. Every constant is uniform over target arrays on the cube, so the choices are deterministic. Then, taking the RMS and applying Minkowski's inequality gives the main theorem of the next section.\looseness=-1

\section{Sampling}\label{sec:sampling}

We now examine how the learned velocity field translates into accurate generation. Given a trained network $\widehat v$, we draw an initial sample from $\pi_0$ and approximate the corresponding flow up to time $T<1$ using the Euler scheme in Algorithm~\ref{alg:discretized-sampling}. We bound the resulting Wasserstein error through the decomposition \eqref{eq:total-decomposition}, which separates velocity estimation, numerical discretization, terminal-time truncation and target estimation. Combining these bounds with the training guarantees of Section~\ref{sec:learning} yields an end-to-end guarantee for the generated distribution.

\begin{algorithm}[tb]
\caption{Discretized Sampling with the Learned Flow}
\label{alg:discretized-sampling}
\begin{algorithmic}[1]
\REQUIRE Velocity $\widehat v$, source distribution $\pi_0$, grid $0=s_0<s_1<\cdots<s_K=T<1$
\STATE Sample $\widehat Z_{s_0}\sim\pi_0$
\FOR{$k=0,\ldots,K-1$}
\STATE $h_k\gets s_{k+1}-s_k$
\STATE $\widehat Z_{s_{k+1}}\gets\widehat Z_{s_k}+h_k\,\widehat v(\widehat Z_{s_k},s_k)$
\ENDFOR
\RETURN $\widehat Z_T$
\end{algorithmic}
\end{algorithm}

Run Algorithm~\ref{alg:all-layers} and then Algorithm~\ref{alg:discretized-sampling} with $\widehat v=f_{\theta_J}$ on the uniform grid $s_k=kT/K$. The training and Euler grids may have different sizes. Write $P_T^{J,K}$ for the law of the returned point conditional on the training data and initialization. The expectation in the next theorem averages over both.

\begin{theorem}[Terminal error of all-layer GD]\label{thm:all-layers}
Let $Y_1,\ldots,Y_n$ be i.i.d.\ from $\pi_1$ on $[0,1]^d$, with $n\ge2$. Fix $d\ge5$, $D$ and $0<T<1$. There exist $\beta_{d,T}>0$ and $B_{d,T}<\infty$, and for each $K\ge1$ a constant $A_{d,D,T,K}<\infty$, with the following property. For any $J\ge2$ and tolerance $e>0$, Algorithms~\ref{alg:all-layers} and~\ref{alg:discretized-sampling} with sufficiently large finite $N$ and then sufficiently large finite $m$ satisfy
{\small
\begin{equation*}
 \big(\mathbb E\,W_2^2(P_T^{J,K},\pi_1)\big)^{1/2}
 \le\underbrace{A_{d,D,T,K}\,J^{-\beta_{d,T}}}_{\text{optimization}}
 +\underbrace{e}_{\text{finite width and training grid}}
 +\underbrace{C_{\rm stat}\,s_{n,d}}_{\text{estimation}}
 +\underbrace{\sqrt{2d}\,(1-T)}_{\text{stopping}}
 +\underbrace{B_{d,T}/K}_{\text{Euler}} .
\end{equation*}}%
The choices of $N$ and $m$ may be made deterministically and uniformly over targets on the cube.
\end{theorem}

\begin{corollary}[End-to-end target-sample rate]\label{cor:all-layers}
Set $1-T=\min\{1/2,s_{n,d}\}$ and $e=s_{n,d}$. Choose $K$ so that $B_{d,T}/K\le s_{n,d}$, then $J$ so that $A_{d,D,T,K}J^{-\beta_{d,T}}\le s_{n,d}$. Then, the sampler satisfies $\sqrt{\mathbb E\,W_2^2\big(P_T^{J,K},\pi_1\big)}\!\le\! C_\star\,s_{n,d}$, so the bound is $C_dn^{-\frac1d}$ for each target on the cube.
\end{corollary}

We prove Theorem~\ref{thm:all-layers} in Appendix~\ref{app:all-layers-proof}, where Theorem~\ref{thm:all-layers-master} assembles the five comparisons of \eqref{eq:total-decomposition}. For $0<\delta<1$, increasing $N,m$ until the finite-width and training-grid error is at most $e\sqrt{\delta/2}$ gives a confidence bound. With probability at least $1-\delta$, the conditional distance $W_2(P_T^{J,K},\pi_1)$ obeys the same right-hand side with statistical term $C'_{\rm stat}s_{n,d}\sqrt{\log(4/\delta)}$. The width and the number of Gaussian draws depend on the chosen training horizon.

We quantify the four resources at the statistical scale in the Appendix. With $s=\min(1/2,s_{n,d})$, a uniform Euler grid with $K=O_d(s^{-3})$ steps suffices. For ordinary Euler sampling, our bounds on the width, grid size and number of gradient updates are large (Propositions~\ref{prop:all-layer-time-budgets} and~\ref{prop:all-layer-finite-budgets}). If independent $N(0,h^2I_d)$ noise is added at each Euler step and the terminal point is projected onto the cube, all four resources become polynomial in $1/s$ (Proposition~\ref{prop:small-noise-budgets}). The perturbation lets us control the error of one step from velocity estimates on the empirical interpolant. Whether the unmodified sampler attains the same rate with polynomial training resources remains open.

\subsection{Small Training Loss and Large Terminal Error}\label{subsec:small-loss-large-error}

\begin{theorem}[Terminal error of the hidden-layer GD iterate]\label{thm:gd-terminal-counterexample}
Let $d=4n$, $N=n$ and $T=1-1/n$, and fix the network depth. Take independent target coordinates, uniform on $[1/4,3/4]$ in the first $2n$ coordinates and on $[3/8,5/8]$ in the others. Use the width, gain, and step size of Theorem~\ref{theorem: learning error} with $\delta=1/n$, and its iteration count for empirical loss at most $1/n$. For each design, the iterate satisfies
\[
 \Pr\Big[\mathcal L_{\rm emp}\le\frac1n
 \ \text{and}\ W_2(P_T,\pi_1)\ge\frac{\sqrt n}{8\sqrt6}\Big]
 \ge\frac12-o(1),
\]
where $P_T$ is the conditional law of a Gaussian transported by the iterate via the ODE or Euler grid. \looseness=-1
\end{theorem}

The proof (Appendix~\ref{app:rotation-terminal}) swaps two subspaces orthogonal to all observed targets. This exchanges the large and small target variances but leaves the law of the training data, the initialization and the GD run unchanged, so one of the two paired runs has the stated error. A second example points the same way. For a point target with $d=8n$ and $n$ Euler steps, the GD checkpoint has loss at most $1/n$ and squared terminal error at least $3d/8$, while the true velocity gives $5/(4d)$ (Proposition~\ref{prop:point-terminal}). The empirical loss alone therefore cannot separate accurate samplers from inaccurate ones \citep{somepalli2023diffusion,kadkhodaie2024generalization,kamb2025analytic}.

\subsection{KL Guarantees for Smoothed Terminal Laws}\label{subsec:kl}
We establish a KL bound after applying a Gaussian smoothing operator to both the generated and target terminal distributions. For $\sigma>0$ and a probability measure $\mu$ on $\mathbb R^d$, write $\mathcal S_\sigma\mu=\mu*N(0,\sigma^2I_d)$.

\begin{corollary}[End-to-end KL guarantee for smoothed terminal laws]\label{cor:kl}
Let $\pi_T^{\rm Euler}$ be the law of the output of Algorithm~\ref{alg:discretized-sampling} for a fitted field, conditional on the fit. If $B$ bounds $W_2(\pi_T^{\rm Euler},\pi_1)$, then $\mathrm{KL}(\mathcal S_\sigma\pi_T^{\rm Euler}\|\mathcal S_\sigma\pi_1)\le\frac{B^2}{2\sigma^2}$. For the sampler of Corollary~\ref{cor:all-layers}, the same conversion applied to each realization gives $\mathbb E\,\mathrm{KL}(\mathcal S_\sigma P_T^{J,K}\,\|\,\mathcal S_\sigma\pi_1)\le C_\star^2s_{n,d}^2/(2\sigma^2)$.
\end{corollary}

Appendix~\ref{app:sampling} proves this and gives a sampling bound for known population velocity-error estimates.

\begin{remark}[Low-dimensional targets]
When $\pi_1$ is supported on a manifold of intrinsic dimension $d_{\mathcal M}\ll d$, the empirical measure converges at a rate governed by $d_{\mathcal M}$ rather than $d$ \citep{weed2019sharp}, and diffusion models are known to adapt to such structure \citep{chen2023score,oko2023diffusion}. Our statistical term inherits this improvement, but the constants in the optimization and discretization terms depend on the ambient dimension. Adapting to this dimension is an interesting direction.\looseness=-1
\end{remark}

\begin{remark}[Higher-order integrators]
Our discretization analysis uses explicit Euler integration, whose global error is $O(1/K)$ for the smooth field $v_n$. Higher-order Runge--Kutta methods have smaller local truncation error for smooth fields \citep{hairer1993solving}, whereas our trained field $f_{\theta_J}$ is only piecewise linear in space, which presents an avenue for future work.
\end{remark}

\section{Conclusion and Future Works}\label{sec:conclusion}
\textbf{Conclusion.}
We give an end-to-end convergence and error analysis for flow matching with deep ReLU velocity networks trained by gradient descent. Unlike prior analyses that assume access to an accurate velocity field, our results connect the full pipeline, namely neural network approximation, gradient-based learning on raw displacement labels, statistical estimation of the target, and numerical sampling. We show that a biased ReLU network of any fixed depth, trained on all of its parameters from a zero output layer, attains the empirical Wasserstein rate of the target observations.   Our bounds show how the depth, width, number of target observations, training grid, terminal time and number of integration steps affect generation quality, and that a small empirical loss alone does not imply accurate samples.\looseness=-1

\paragraph{Limitations and Future Work.}
We identify several avenues of future work. First, the uniform Euler grid is polynomial in the accuracy, while our sufficient width, training grid and number of gradient updates for the unmodified sampler grow much faster. Obtaining polynomial training resources for this sampler remains open. Secondly, we do not know whether the all-layer algorithm attains the same rate when one Gaussian is reused along each target path. Refining that grid produces more points on the same paths, so the averaging argument in Appendix~\ref{app:all-layers-proof} no longer applies. Finally, our guarantees are worst case over targets on the cube. It would be interesting to study whether a log-concavity assumption can improve the end-to-end rates \citep{chen2023score,oko2023diffusion}.\looseness=-1

\section*{AI Use Statement}
We used generative AI tools for literature searches, coding, and the presentation of our experimental results. We also used AI assistance to edit the manuscript and to check mathematical arguments. The authors take full responsibility for verifying the correctness and originality of all the material in the manuscript, including the theoretical claims, experimental results, code, and figures.


 \section*{Acknowledgements} We are grateful to Jacob Abernethy, Sarah Liaw, Andre Wibisono, Jessie Jiang, and Vaneet Aggarwal for sharing helpful ideas and insightful discussions. Emile Anand is supported by NSF Grant CCF 2338816. Archer Wang is supported by the NSF graduate research fellowship. This research was sponsored by the Department of the Air Force Artificial Intelligence Accelerator and accomplished under Cooperative Agreement Number FA8750-19-2-1000. The views and conclusions in this document are those of the authors and should not be interpreted as representing the official policies, either expressed or implied, of the Department of the Air Force or the U.S. Government. The U.S. Government is authorized to reproduce and distribute reprints for Government purposes notwithstanding any copyright notation herein. This work is supported by the National Science Foundation under Cooperative Agreement PHY-2019786 (The NSF AI Institute for Artificial Intelligence and Fundamental Interactions, {http://iaifi.org/}).\looseness=-1

\bibliographystyle{iclr2027_conference}
\bibliography{main}

\appendix

\section*{Outline of the Appendix}
\begin{itemize}
 \item Appendix~\ref{app:related} discusses related work.
 \item Appendix~\ref{app:background} gives background, velocity regularity and notation.
 \item Appendix~\ref{app:all-layers-proof} proves the all-layer theorem and bounds its resources.
 \item Appendix~\ref{app:statistical} bounds the estimation error of the empirical target.
 \item Appendix~\ref{section: learning error} proves exponential convergence of GD for the bias-free network.
 \item Appendix~\ref{app:sampling} proves the sampling guarantees and the KL bound.
 \item Appendix~\ref{app:gd-terminal} proves lower bounds for the trained sampler.
 \item Appendix~\ref{experiments} reports our numerical simulations to validate the theoretical results.
 \end{itemize}

\section{Related Work}\label{app:related}

\textbf{Flow matching and continuous-time transport.} Flow matching, introduced by \citet{lipman2023flowmatchinggenerativemodeling}, learns the marginal velocity of a probability path from conditional paths. Closely related formulations are rectified flow \citep{liu2022flow}, which uses the linear interpolant studied here, and stochastic interpolants \citep{albergo2023building,albergo2023stochasticinterpolantsunifyingframework}, which allow other choices of path and diffusion. These methods train without simulating the ODE and sample by integrating it, and they extend continuous normalizing flows \citep{chen2018neural,grathwohl2019ffjord,papamakarios2021normalizing}. Flow matching belongs to a broader family of generative models built from different probability paths and couplings, including flows on manifolds \citep{chen2024flow}, Schr\"odinger bridge matching \citep{shi2023diffusion}, and generator matching for general Markov processes \citep{holderrieth2025generator}. At scale, rectified flow transformers are among the strongest image generators \citep{esser2024scaling}, and \citet{lipman2024flowguide} survey the design space. Minibatch transport couplings change the geometry of the paths being fitted \citep{pooladian2023multisample,tong2024improving}. In our setting all Gaussian endpoints are independent of the targets. The empirical posterior velocity \eqref{eq:empirical-posterior} is the closed-form empirical flow-matching field studied by \citet{bertrand2025closedform}. In Algorithm~\ref{alg:all-layers} this field is the conditional regression function of the observed displacement labels, and the algorithm trains on those labels. \looseness=-1

\textbf{Theoretical analyses of flow matching.} \citet{benton2024errorboundsflowmatching} bound how an error in the velocity propagates to the generated distribution, taking the velocity as given. \citet{zhou2025an} combine approximation by an affine ReLU class with empirical risk estimation and numerical integration. Their approximation theorem uses a sparse affine network with layer biases, and their statistical theorem analyzes an empirical risk minimizer over the specified class using a common bank of source and time pairs. \citet{fukumizu2025flow} show that flow matching with suitable estimators attains nearly minimax rates in Wasserstein distance over Besov targets. \citet{gaur2025generative} give sample complexity bounds for flow matching without assuming access to an empirical risk minimizer, and \citet{sahoo2026rectified} sharpen these bounds for rectified flows using localized complexity. \citet{he2026theoryflowmatchingneural} study gradient descent, generalization, and induced samples for a two-layer conditional velocity network. Theorem~\ref{thm:all-layers} instead tracks a finite gradient-descent horizon for a biased ReLU network of any fixed depth and accounts for the Euler integration error. Its target-sample rate in Corollary~\ref{cor:all-layers} permits the width and the number of auxiliary Gaussian draws to depend on that horizon.

\textbf{Statistical guarantees for diffusion and score-based models.} Diffusion models \citep{sohl2015deep,ho2020denoising,song2021scorebased} learn the score of a noising process rather than a velocity, and their samplers have been analyzed extensively. \citet{chen2023sampling} and \citet{lee2023convergence} show that accurate score estimates yield accurate samples under minimal assumptions on the data, and \citet{chen2023probabilityflow} analyze the deterministic probability flow ODE. On the statistical side, \citet{oko2023diffusion} prove that diffusion models are minimax optimal distribution estimators, and \citet{chen2023score} show that they adapt to low-dimensional structure. These results parallel our statistical estimation step but do not follow the iterates of a training algorithm. Diffusion models are also used to learn factorized latent representations whose components can be recombined \citep{wang2026unsupervised}. Empirical and analytical studies of memorization show that a model which fits its training set closely can reproduce training samples \citep{somepalli2023diffusion,kadkhodaie2024generalization,kamb2025analytic}, which is consistent with our examples of small training loss and large terminal error.

\textbf{Optimization theory for generative models.} In score-based diffusion, \citet{wang2024evaluatingdesignspacediffusionbased} establish exponential convergence of gradient descent for overparameterized score networks, and \citet{han2024neural} analyze optimization and generalization of neural score estimation through a neural tangent kernel approximation. Both arguments rely on the score-matching loss and do not directly apply to the displacement regression of flow matching. Our convergence proof for the bias-free network builds on the overparameterization techniques of \citet{allen2019convergence}, while handling the time-integrated loss, the linear interpolant $X_t=(1-t)G+tY$, and the velocity target $Y-G$, all of which differ structurally from score matching.

\textbf{Wide networks and kernels.} In the infinite-width limit, a randomly initialized network is a Gaussian process \citep{neal1996bayesian,lee2018deep,matthews2018gaussian} whose covariance for ReLU activations is given by the arc-cosine kernels of \citet{cho2009kernel}, and finite-width ReLU networks with random weights define structured random functions \citep{chaudhari2025relu}. \citet{jacot2018neural} introduced the neural tangent kernel, and \citet{lee2019wide} showed that wide networks of any depth evolve as linear models under gradient descent. Convergence of gradient descent for overparameterized networks was established by \citet{du2019gradient,du2019deep,allen2019convergence,zou2020gradient,arora2019fine}, and the same kernel description governs the learning dynamics of wide networks trained over peer-to-peer networks \citep{chaudhari2025peer}. \citet{chizat2019lazy} explain when this lazy regime applies, in contrast to the mean-field regime \citep{mei2018mean}. Our zero output initialization leaves only the last-hidden-feature covariance in the limiting training dynamics, so the network behaves as a random-feature model \citep{rahimi2007random}. Appendix~\ref{subsec:all-layers-kernel} tracks this specialization at a prescribed finite horizon, uniformly over unbounded Gaussian inputs.

\textbf{Empirical Measures and Approximation by ReLU networks.} Deep ReLU networks approximate smooth functions efficiently \citep{yarotsky2017errorboundsapproximationsdeep,schmidthieber2020nonparametric}, and they represent continuous piecewise linear finite elements exactly \citep{he2018finiteelements}. Fourier-based ridge representations go back to \citet{barron1993universal}, and \citet{liu2025reluintegral} represent Sobolev functions on a bounded domain using square-integrable mixtures of ReLU ridge functions. Appendix~\ref{app:all-layers-proof} constructs such a representation on each bounded box in space and time and controls its norm as the box grows, which allows the approximation error to be integrated over the Gaussian source. The rate $n^{-1/d}$ for the Wasserstein distance between an empirical measure and its population goes back to \citet{dudley1969speed}. Sharp bounds for all moments and dimensions were obtained by \citet{dereich2013constructive} and \citet{fournier2015empirical}, and \citet{weed2019sharp} show that the rate is governed by an intrinsic dimension of the target. Appendix~\ref{app:statistical} gives self-contained versions of the bounds we use, and \citet{villani2009optimal} and \citet{peyrecuturi2019} give background on optimal transport.

\section{Mathematical Background and Notation}\label{app:background}

We collect the standard inequalities used in the proofs, two properties of the optimal velocity and of the training designs, and tables of the notation used throughout the paper.

\subsection{Standard Inequalities}

\begin{lemma}[Young's inequality]\label{lemma: young's inequality}
For any non-negative real numbers $a$ and $b$, and any conjugate exponents $p,q>1$ with $\frac1p+\frac1q=1$, we have $ab\le\frac{a^p}{p}+\frac{b^q}{q}$.
\end{lemma}

\begin{lemma}[Hoeffding's inequality]\label{lem:hoeffding}
Let $X_1,\ldots,X_n$ be independent random variables with $a\le X_i\le b$ almost surely. Then for every $s\ge0$,
\[
 \Pr\Big\{\Big|\frac1n\sum_{i=1}^n(X_i-\mathbb E X_i)\Big|\ge s\Big\}\le2\exp\Big(-\frac{2ns^2}{(b-a)^2}\Big).
\]
\end{lemma}

\begin{lemma}[Bernstein's inequality, {\citealp[Theorem 2.8.1]{vershynin2018high}}]\label{lem:bernstein}
Let $X_1,\ldots,X_n$ be independent, mean-zero, sub-exponential random variables with $\|X_i\|_{\psi_1}\le\kappa$. There is an absolute constant $c>0$ such that for every $s\ge0$,
\[
 \Pr\Big\{\Big|\sum_{i=1}^nX_i\Big|\ge s\Big\}\le2\exp\Big(-c\min\Big\{\frac{s^2}{n\kappa^2},\frac{s}{\kappa}\Big\}\Big).
\]
\end{lemma}

\begin{lemma}[Gronwall's inequality]\label{lem:gronwall}
Let $f$ be absolutely continuous on $[a,b]$ and let $g$ be integrable, with $f'(t)\le\alpha f(t)+g(t)$ for almost every $t\in[a,b]$ and some $\alpha\ge0$. Then
\[
 f(b)\le e^{\alpha(b-a)}f(a)+\int_a^be^{\alpha(b-t)}g(t)\,\mathrm{d}t .
\]
\end{lemma}
\begin{proof}
The product rule gives, for almost every $t$,
\begin{align*}
 \frac{\mathrm{d}}{\mathrm{d}t}\Big(e^{-\alpha t}f(t)\Big)
 &=e^{-\alpha t}\big(f'(t)-\alpha f(t)\big) \le e^{-\alpha t}g(t).
\end{align*}
Integrating from $a$ to $b$ gives $e^{-\alpha b}f(b)-e^{-\alpha a}f(a)\le\int_a^be^{-\alpha t}g(t)\,\mathrm{d}t$, and we multiply by $e^{\alpha b}$.
\end{proof}

\begin{lemma}[Gaussian smoothing and relative entropy]\label{lem:smoothing-kl}
For probability measures $\mu,\nu$ on $\mathbb R^d$ with finite second moments and $\sigma>0$,
\[
 \mathrm{KL}\big(\mu*N(0,\sigma^2I_d)\,\big\|\,\nu*N(0,\sigma^2I_d)\big)\le\frac{W_2^2(\mu,\nu)}{2\sigma^2}.
\]
\end{lemma}
\begin{proof}
For $x,y\in\mathbb R^d$, the relative entropy between $N(x,\sigma^2I_d)$ and $N(y,\sigma^2I_d)$ equals $\|x-y\|^2/(2\sigma^2)$. Given an optimal coupling $\gamma$ of $\mu$ and $\nu$, both smoothed laws are mixtures over $\gamma$ of these Gaussians, and joint convexity of relative entropy \citep{coverthomas2006} gives
\begin{align*}
 \mathrm{KL}\big(\mu*N(0,\sigma^2I_d)\,\big\|\,\nu*N(0,\sigma^2I_d)\big)
 &\le\int\mathrm{KL}\big(N(x,\sigma^2I_d)\,\big\|\,N(y,\sigma^2I_d)\big)\,\mathrm{d}\gamma(x,y)\\
 &=\frac{1}{2\sigma^2}\int\|x-y\|^2\,\mathrm{d}\gamma(x,y)=\frac{W_2^2(\mu,\nu)}{2\sigma^2}. \qedhere
\end{align*}
\end{proof}

\subsection{Spatial Regularity of the Optimal Velocity}
\label{sec:compact-regularity}
For fixed $0\le t<1$ let $\bar y_t(x)=\mathbb E[Y\mid X_t=x]$. Then
$v^*(x,t)=(\bar y_t(x)-x)/(1-t)$. Differentiating the Gaussian likelihood
under the integral gives
\[
 \nabla_x v^*(x,t)=
 \frac{t}{(1-t)^3}\operatorname{Cov}(Y\mid X_t=x)-\frac{I_d}{1-t}.
\]
Indeed the derivative of a posterior mean is its posterior covariance
with the gradient of the log likelihood,
$-(x-tY)/(1-t)^2$. Every unit-vector projection of the cube has
range of length at most $\sqrt d$, hence the covariance has operator
norm at most $d/4$. Conversely, comparing $v^*(Ru,t)$ with $v^*(0,t)$
along a unit vector $u$, the posterior mean difference is bounded by
$\sqrt d$. Sending $R\to\infty$ gives the two-sided estimate
\[
 \frac{1}{1-t}\le\operatorname{Lip}_x(v^*(\cdot,t))
 \le\frac{1}{1-t}+\frac{td}{4(1-t)^3}.
\]
This yields spatial regularity on every clipped interval and forces the
global spatial Lipschitz constant to diverge as $t\uparrow1$. A finite
$C^2$ potential $V$ on all of $\mathbb R^d$ gives $e^{-V}>0$
everywhere and is incompatible with a density supported on the cube.
Bounds on derivatives of an interior potential do not affect the
large-$\|x\|$ lower bound above.

\subsection{Empirical Objective}
\label{sec:empirical-designs}
Fix targets $y_1,\ldots,y_n$, times $t_j$ and normalized weights
$\beta_j$. Put
\[
 H_f(y,g,t)=\|f((1-t)g+ty,t)-(y-g)\|^2 .
\]
A paired-path design draws one source $G_i$ for each target.
A design with an independent source at each point draws $G_{ij}$.
Both Gaussian arrays can be sampled once and frozen for optimization.
For a fixed field $f$ independent of the source draws, linearity of
expectation gives
\[
 \mathbb E\!\left[\frac1n\sum_{i,j}\beta_j H_f(y_i,G_i,t_j)\right]
 =\frac1n\sum_{i,j}\beta_j\mathbb E_G H_f(y_i,G,t_j)
 =\mathbb E\!\left[\frac1n\sum_{i,j}\beta_j H_f(y_i,G_{ij},t_j)\right].
\]
The two designs give different minimizers even in dimension one. Take
one target $y=1$, two unequal positive times with equal weights, and
$f_b(x,t)=bt$, which a ReLU on the time coordinate realizes.
Writing $D=t_1^2+t_2^2$, the paired fit is
$b=(t_1+t_2)(1-G_1)/D$. The independent-source fit is
$b'=[t_1(1-G_1)+t_2(1-G_2)]/D$. Under this common coupling they differ
almost surely, and their variances are $(t_1+t_2)^2/D^2$ and $1/D$.

A third design takes the Cartesian product of $n$ independent targets and
$m$ independent pairs of sources and times $(G_j,S_j)$, where $S_j\sim\rho$ is
independent of $G_j$. The following comparison applies to all three
designs. Assume now that the targets are i.i.d. from $\pi_1$ and are
independent of the source and time draws. For each gridded design take
$\rho=\sum_j\beta_j\delta_{t_j}$, draw an independent index
$J_i\sim(\beta_j)_j$ for each target, and keep its observation at
$t_{J_i}$. For the Cartesian product take $k=\min(n,m)$, permute the
two samples independently and uniformly, and match their first $k$
entries in order. Write $k=n$ in the gridded designs.
In every case the kept triples have the unconditional joint law of
$k$ independent draws from $\pi_1\otimes\mathcal N(0,I_d)\otimes\rho$.
Conditional on the frozen arrays, the expected kept loss is the
original empirical loss $\widehat L(f)$, since each row has its stipulated
weight (and each Cartesian pair is matched with probability $k/(nm)$).

Let $L_\rho(f)=\mathbb E H_f(Y,G,t)$ for an independent triple, and
let $L_k^{\mathrm{iid}}(f)$ denote the empirical mean for $k$ such
triples. For any fixed class $\mathcal F$ with measurable suprema and
any increasing convex $\Phi$ for which the expectations exist,
conditional Jensen's inequality gives
\begin{equation}
\label{eq:design-jensen}
 \mathbb E\,\Phi\!\left(\sup_{f\in\mathcal F}
             |\widehat L(f)-L_\rho(f)|\right)
 \le
 \mathbb E\,\Phi\!\left(\sup_{f\in\mathcal F}
             |L_k^{\mathrm{iid}}(f)-L_\rho(f)|\right).
\end{equation}
Indeed, the absolute supremum of the conditional means is bounded by
the conditional mean of the absolute supremum. The comparison is for
the time law used by each design.

\subsection{Notation Tables}\label{app:notation}

\begin{table}[ht]
\centering
\caption{General notation.}
\label{tab:notation-general}
\small
\begin{tabular}{@{}ll@{}}
\toprule
Symbol & Description\\
\midrule
$\pi_0=N(0,I_d)$, $\pi_1$ & Source and target distributions\\
$d$ & Ambient dimension\\
$G$, $Y$, $U=Y-G$ & Source, target, and displacement label\\
$X_t=(1-t)G+tY$, $\pi_t$ & Linear interpolant and its law\\
$T<1$, $\tau=1-T$ & Terminal time and its distance to one\\
$\rho$ & Time law on $[0,T]$\\
$L_\rho(v)$, $\mathcal E_\rho(v)$ & Population loss \eqref{eq:fm-clipped} and excess risk \eqref{eq:pop-risk}\\
$v^*(x,t)$ & Optimal velocity $\mathbb E[U\mid X_t=x]$\\
$n$, $Y_1,\ldots,Y_n$ & Number of target observations and the observations\\
$\widehat\pi_{1,n}$ & Empirical target law $n^{-1}\sum_i\delta_{Y_i}$\\
$v_n(x,t)$, $\alpha_i(x,t)$ & Empirical posterior velocity \eqref{eq:empirical-posterior} and its weights\\
$N$, $t_j=jT/N$ & Number of training times and the training grid\\
$G_{ij}$ or $G_i$ & Independent or shared Gaussian sources\\
$X_{ij}$, $U_{ij}$ & Training inputs and displacement labels\\
$K$, $h=T/K$ & Number of Euler steps and the uniform step size\\
$W_2(\cdot,\cdot)$ & Wasserstein-2 distance\\
$\mathrm{KL}(\cdot\,\|\,\cdot)$, $\mathcal S_\sigma$ & Relative entropy and Gaussian smoothing\\
$s_{n,d}=n^{-1/d}$ & Statistical scale (Section~\ref{sec:generalization}), $d\ge5$\\
\bottomrule
\end{tabular}
\end{table}

\begin{table}[ht]
\centering
\caption{Notation for all-layer gradient descent (Sections~\ref{sec:learning} and~\ref{sec:sampling} and Appendix~\ref{app:all-layers-proof}).}
\label{tab:notation-all-layers}
\small
\begin{tabular}{@{}ll@{}}
\toprule
Symbol & Description\\
\midrule
$D$, $m$ & Number of hidden layers and width\\
$z=(x,t)\in\mathbb R^{d+1}$ & Space and time input, with $p=d+1$\\
$W^\ell$, $b^\ell$, $A$ & Hidden weights, hidden biases, and output matrix\\
$h^\ell(z)$, $f_\theta(z)$ & Hidden activations and network output \\
$\widehat L(\theta)$ & Empirical loss \eqref{eq:all-layers-loss}\\
$J$, $\eta$ & Number of gradient steps and step size\\
$k_1$, $k_D$, $\mathcal H$ & Input and last-hidden-layer kernels, and the RKHS of $k_D$\\
$k_m^0$, $\xi_m$ & Empirical feature kernel at initialization and its distance to $k_D$\\
$g_s^M$, $g_s$ & Kernel GD iterates on the frozen design and in population\\
$\mu$ & Law of $z=((1-t)G+tY,t)$ with $Y\sim\widehat\pi_{1,n}$ and $t\sim\operatorname{Unif}[0,T]$\\
$l(z)$, $\|f\|_*$ & Weight $(1+\|z\|^2)^{1/2}$ and the weighted supremum norm\\
$P_T^{J,K}$ & Law of the sampler after $J$ gradient steps and $K$ Euler steps\\
$A_{d,D,T,K}$, $\beta_{d,T}$, $B_{d,T}$ & Constants of the optimization and Euler terms\\
$e$ & Tolerance for the finite-width and training-grid term\\
\bottomrule
\end{tabular}
\end{table}

\begin{table}[ht]
\centering
\caption{Notation for the bias-free network (Section~\ref{sec:hidden-gd} and Appendix~\ref{section: learning error}).}
\label{tab:notation-hidden}
\small
\begin{tabular}{@{}ll@{}}
\toprule
Symbol & Description\\
\midrule
$L$, $m$ & Number of trainable hidden layers and width\\
$W_0=[A\ a_{\rm time}]$, $W_{L+1}$ & Frozen input and output matrices\\
$\theta=(W_1,\ldots,W_L)$ & Trainable hidden layers\\
$q_\ell$, $v_\theta$ & Hidden activations and network output\\
$R_{\rm hid}$, $s_{\rm hid}$ & Spectral radius of the feasible set and the initial slack\\
$B_x$, $B_t$, $a_{\rm out}$ & Bounds on the input matrix and the output gain\\
$\Theta_{\rm hid}$, $\Pi_{\Theta_{\rm hid}}$ & Feasible set and projection onto it\\
$\mathcal L_{\rm emp}(\theta)$ & Empirical loss \eqref{eq:hidden-loss}\\
$h$, $K$ & Step size and number of projected gradient steps\\
$g$, $k_*$ & Separation parameter and the order of the covariance expansion\\
$\mathcal B_\rho$ & Frobenius ball of radius $\rho$ around initialization\\
$\mu_*$, $\bar\mu$ & Lower and upper gradient constants\\
\bottomrule
\end{tabular}
\end{table}

\section{Proof of the All-Layer Gradient Descent Theorem}
\label{app:all-layers-proof}

The wide network trained from a zero output matrix follows kernel gradient descent with the last-hidden-layer kernel. Population kernel gradient descent approaches the empirical posterior velocity at a polylogarithmic rate, and this $L^2$ estimate transfers to the Euler sampler.
\begin{itemize}
 \item Theorem~\ref{thm:all-layers-master}: five comparisons, then the proof of Theorem~\ref{thm:all-layers}.
 \item Appendix~\ref{subsec:all-layers-kernel}: the wide network tracks kernel gradient descent.
 \item Appendix~\ref{subsec:all-layers-approximation}: kernel approximation and the rate of population GD.
 \item Appendix~\ref{subsec:all-layers-transport}: transfer to Euler endpoints, discretization and stopping.
 \item Appendices~\ref{app:all-layer-time-budgets} to~\ref{app:smoothed-budget}: sufficient widths, grids and step counts.
\end{itemize}

\textbf{Notation.} Fix the targets $Y_1,\ldots,Y_n$, let $\widehat\pi_{1,n}=n^{-1}\sum_i\delta_{Y_i}$, and draw $Y\sim\widehat\pi_{1,n}$, $G\sim N(0,I_d)$ and $t\sim\operatorname{Unif}[0,T]$ independently. Let $Z=((1-t)G+tY,t)$, $U=Y-G$ and $p=d+1$, so $v_n(x,t)=\mathbb E[U\mid Z=(x,t)]$. The population kernel iterates $g_j$ use this law, and the network uses the frozen grid of Theorem~\ref{thm:all-layers}. Let $Z^f$, $Z^g$, $Z^v$ be the endpoints of $K$ uniform Euler steps with $f_{\theta_J}$, $g_J$, $v_n$ from a fresh $Z_0\sim N(0,I_d)$, let $Z^\star$ be the exact $v_n$ flow at time $T$, and let $P^f=P_T^{J,K}$, $P^g$, $P^v$, $Q_T$ be their conditional laws.

\begin{theorem}[Terminal error from five comparisons]\label{thm:all-layers-master}
Fix $d$, $D$, $0<T<1$, $J\ge2$ and $K\ge1$. Suppose that for every target array $Y_1,\ldots,Y_n\in[0,1]^d$ the following four bounds hold, and that the fifth holds for the target law.
\begin{enumerate}
 \item Finite width and training grid (Appendix~\ref{subsec:all-layers-kernel}): $\big(\mathbb E\|Z^f-Z^g\|^2\big)^{1/2}\le e$, where the expectation is over the training Gaussians, the initialization and $Z_0$.
 \item Optimization (Appendices~\ref{subsec:all-layers-approximation} and~\ref{subsec:all-layers-transport}): $\big(\mathbb E\|Z^g-Z^v\|^2\big)^{1/2}\le A_{d,D,T,K}\,J^{-\beta_{d,T}}$.
 \item Euler discretization (Appendix~\ref{subsec:all-layers-transport}): $\big(\mathbb E\|Z^v-Z^\star\|^2\big)^{1/2}\le B_{d,T}/K$.
 \item Stopping at $T$ (Appendix~\ref{subsec:all-layers-transport}): $W_2(Q_T,\widehat\pi_{1,n})\le\sqrt{2d}\,(1-T)$.
 \item Target estimation (Appendix~\ref{app:statistical}): $\big(\mathbb E\,W_2^2(\widehat\pi_{1,n},\pi_1)\big)^{1/2}\le C_{\rm stat}\,s_{n,d}$.
\end{enumerate}
Then the sampler satisfies
\[
 \sqrt{\mathbb E\,W_2^2(P_T^{J,K},\pi_1)} \le A_{d,D,T,K}\,J^{-\beta_{d,T}}+e+C_{\rm stat}\,s_{n,d}+\sqrt{2d}\,(1-T)+B_{d,T}/K .
\]
\end{theorem}
\begin{proof}
Let $Q=\mathbb E[\|Z^f-Z^g\|^2\mid\text{training}]$. Coupling through $Z_0$, hypotheses 2 to 4 give
\begin{align*}
 W_2\big(P_T^{J,K},\pi_1\big)
 &\le W_2(P^f,P^g)+W_2(P^g,P^v)+W_2(P^v,Q_T)+W_2(Q_T,\widehat\pi_{1,n})+W_2(\widehat\pi_{1,n},\pi_1)\\
 &\le Q^{1/2}+A_{d,D,T,K}\,J^{-\beta_{d,T}}+B_{d,T}/K+\sqrt{2d}\,(1-T)+W_2(\widehat\pi_{1,n},\pi_1),
\end{align*}
and Minkowski's inequality with $\mathbb EQ\le e^2$ and hypothesis 5 completes the proof.
\end{proof}

\begin{proof}[Proof of Theorem~\ref{thm:all-layers}]
Appendices~\ref{subsec:all-layers-kernel} to~\ref{subsec:all-layers-transport} give hypotheses 1 to 4 uniformly over target arrays (hypothesis 1 for finite $N,m$ depending on $J,K,e$), and Lemma~\ref{lem:sharp-empirical} gives hypothesis 5. Choosing $1-T$, then $K$, then $J$, then $N,m$ as in Corollary~\ref{cor:all-layers} gives the rates. For confidence $1-\delta$, take hypothesis 1 at level $e\sqrt{\delta/2}$, so $Q^{1/2}\le e$ off probability $\delta/2$ by Markov, and use Proposition~\ref{prop:empirical-confidence}.
\end{proof}

\subsection{The finite trained network and its kernel limit}
\label{subsec:all-layers-kernel}

Let $l(z)=(1+\|z\|^2)^{1/2}$ for $z\in\mathbb R^p$, let $\|f\|_*=\sup_z\|f(z)\|/l(z)$, and consider the width-$m$ network with $D$ hidden layers given by 
$h^1(z)=\sigma(W^1z+b^1)$, $f(z)=m^{-1/2}A h^D(z)$, and $h^r(z)=\sigma(m^{-1/2}W^rh^{r-1}(z)+b^r)$, for $2\leq r\leq D$, 
with standard Gaussian hidden weights and biases and $A=0$ at initialization. All parameters follow full-batch GD on $(2M)^{-1}\sum_i\|f(z_i)-u_i\|^2$, with any ReLU subgradient in $[0,1]$ at zero. Since $\sigma(a)=(a+|a|)/2$, the kernels of Section~\ref{subsec:kernel-approx} satisfy $k_r=(k_{r-1}+1)/4+k_{\rm abs}/4$ with $k_{\rm abs}\succeq0$, hence $k_D\succeq4^{1-D}k_1$, which gives the norm comparison stated there. Since $\sigma$ is $1$-Lipschitz, we have
\[ \|k_D(z,\cdot)-k_D(z',\cdot)\|_{\mathcal H_{k_D}}\le\|z-z'\|,
 \qquad k_D(z,z)^{1/2}\le\sqrt D\,l(z).\]

\textbf{The initial feature kernel.}
Let $H_s=h^D_s/\sqrt m$ at iteration $s$ and $k_m^0(z,z')=\langle H_0(z),H_0(z')\rangle$. Then, we have that
\begin{equation}
 \xi_m=\sup_{z,z'}\frac{|k_m^0(z,z')-k_D(z,z')|}{l(z)l(z')}
 \longrightarrow 0
 \label{eq:all-layers-initial-kernel}
\end{equation}
in probability and in every moment. By homogeneity $h^r_0(z)/l(z)$ is a network of $(z,1)/l(z)$, which lies on the upper unit hemisphere. Given the previous layer the rows are iid Gaussian, the ReLU product averages have conditional variance $O(1/m)$, and the ReLU product expectation is continuous in the covariance, so induction gives convergence at each pair. The empirical kernels are Lipschitz on the hemisphere with constants polynomial in
\[
 S_m=1+\|[W^1\ b^1]\|_{\rm op}/\sqrt m+\textstyle\sum_{r=2}^D(\|W^r\|_{\rm op}+\|b^r\|)/\sqrt m,
\]
whose moments are bounded uniformly in $m$, so a finite net and domination finish the proof.

\textbf{GD on all parameters.}
For a design $((z_i,u_i))_{i\le M}$ let $B_M=1+M^{-1}\sum_i\{l(z_i)^2+l(z_i)\|u_i\|\}$, and let $P$ denote a polynomial in $(S_m,B_M)$, depending on $(J,D,\eta)$, that may change from line to line. The backpropagated derivative at layer $r$ is at most $m^{-1/2}\|A_s\|_{\rm F}\|f_s(z)-u\|\prod_{a>r}\|W^a_s/\sqrt m\|_{\rm op}$ times the layer input. Induction from $A_0=0$ bounds $\|A_s\|_{\rm F}$, $\|H_s\|_*$, $\|f_s\|_*$ by $P$ and every hidden displacement by $P/\sqrt m$, so $\|H_s-H_0\|_*\le P/m$ and
\[
 f_{s+1}(z)=f_s(z)-\frac{\eta}{M}\sum_i k_m^0(z,z_i)(f_s(z_i)-u_i)+e_s(z),
 \qquad \|e_s\|_*\le P/m .
\]
The recursion $g^M_s$ with $k_D$, $e_s=0$ and $g^M_0=0$ has operator norm at most $1+\eta DB_M$ in $\|\cdot\|_*$, so $\max_{s\le J}\|f_s-g_s^M\|_*\le P(m^{-1}+\xi_m)\to0$ in mean square, uniformly in $M$.

Now, let $g_s$ follow the kernel update with $M^{-1}\sum_i$ replaced by the expectation under $(Z,U)$, from $g_0=0$. Each single-sample update divided by $l(z)$ is continuous on the hemisphere with supremum and Lipschitz constant $O(l(Z)(\|g_s\|_*l(Z)+\|U\|))$. On the grid of the algorithm, $M=nN$, the net averages have variance $O(1/(nN))$ and their means are Riemann sums in $t$ with bias $O_{J,d,D,T}(1/N)$, since $g_j$ is Lipschitz. Hence $\|f_J-g_J\|_*\to0$ in every moment as $N,m\to\infty$. A $K$-step $f_J$ path has $1+\|x_k\|\le C_{K,T}(1+\|f_J\|_*)^K(1+\|x_0\|)$, and propagating the velocity gap through $\operatorname{Lip}(g_J)$ gives hypothesis 1 of Theorem~\ref{thm:all-layers-master}.

\subsection{Approximating the empirical velocity by the limiting kernel}
\label{subsec:all-layers-approximation}

Fix $0<T<1$ and a law $\nu$ on $[0,1]^d$, with $t,Y,G,z,\mu,v$ as in Theorem~\ref{prop:kernel-approx}. Constants are uniform in $\nu$. The argument applies to any kernel $k$ with RKHS $H$, $k\succeq c_Dk_1$ and $k(z,z)\le C_D(1+\|z\|^2)$.

Theorem~\ref{prop:kernel-approx} gives, for every $S\ge2$, some $h_S\in H^d$ with $h_S(x,t)=v(x,t)$, for $\|x\|_\infty\le S$ and $0\le t\le T$, along with $\|h_S\|_{H^d}\le C(1+S)^b$ and $\|v-h_S\|_{L^2(\mu)}\le C(1+S)^b e^{-cS^2}$.

The posterior of $Y$ has density proportional to $\exp(\ell_{x,t}(y))$ relative to $\nu$, with $\ell_{x,t}(y)=(tx\cdot y-t^2\|y\|^2/2)/(1-t)^2$, and $v=(\mathbb E_{x,t}Y-x)/(1-t)$. Each derivative of $\ell$ is $O(1+\|x\|)$, so the identity
\[
 \partial\mathbb E_{x,t}F=\mathbb E_{x,t}\partial F+\mathbb E_{x,t}(F\partial\ell)-(\mathbb E_{x,t}F)(\mathbb E_{x,t}\partial\ell)
\]
bounds each derivative of $v$ by a polynomial in $1+\|x\|$. The ridge profiles are bounded through $(1+\|\xi\|^2)^m|\widehat h(\xi)|\le\|(1-\Delta)^mh\|_1$ with $2m>p+2$, and the affine term is matched on $[-2A,-A]$ by a linear density with two prescribed moments, bounded by $C(1+S)^b$. The radial integral in \eqref{eq:k1-features} gives $w_p$, and kernel domination embeds $\mathcal H_{k_1}$ into $H$ at cost $1/\sqrt{c_D}$.

\textbf{Population gradient descent.}
Let $I:H^d\to L^2(\mu;\mathbb R^d)$ be the inclusion, $C_0=I^*I$, and $0<\eta\le1/\mathbb E_\mu k(z,z)$, which allows the step of Theorem~\ref{thm:all-layers} since $\mathbb E_\mu k(z,z)\le D(2+d)$. Let $g_0=0$ and $g_{j+1}=g_j-\eta I^*(Ig_j-v)$. For $h\in H^d$ and $e=v-Ih$, we have 
\begin{align*}
 Ig_J-v&=-I(1-\eta C_0)^Jh-(1-\eta II^*)^Je,
 \end{align*}
 with $g_J=(1-(1-\eta C_0)^J)h+\Phi_Je$ and $\|\Phi_J\|\le\sqrt{\eta J}$, and $\lambda(1-\eta\lambda)^{2J}\le1/[\eta(2J+1)]$ gives
\begin{align}
 \|Ig_J-v\|_2 &\le \frac{\|h\|_{H^d}}{\sqrt{\eta(2J+1)}}+\|e\|_2,\nonumber\\
 \|g_J\|_{H^d} &\le \|h\|_{H^d}+\sqrt{\eta J}\,\|e\|_2 .
 \label{eq:all-layers-population-iteration}
\end{align}
With $h=h_S$ and $S=C'\sqrt{\log(J+2)}$, $\|e\|_2\le C/(J+1)$, so $\|Ig_J-v\|_2\le C(1+\log(J+2))^b/\sqrt J$ and $\|g_J\|_{H^d}\le C(1+\log(J+2))^b$.

\subsection{From population gradient descent to Euler samples}\label{subsec:all-layers-transport}
Take $\nu=\widehat\pi_{1,n}$, so $v=v_n$, and let $\tau=1-T$ and $\ell_J=\log(2+J)$. By Appendix~\ref{subsec:all-layers-approximation} and the kernel metric bound, for a fixed $b$,
\[
 \|g_J-v\|_{L^2(\mu)}\le C\ell_J^b J^{-1/2},\qquad
 \operatorname{Lip}(g_J)+\|g_J(0,0)\|\le C\ell_J^b .
\]
Since $v=(m_n-x)/(1-t)$ with $m_n$ a convex combination of the targets, $\|v\|+\|\partial_tv\|\le C_{d,T}(1+\|x\|)$ and $\|\partial_xv\|_{\rm op}\le C_{d,T}$, so every Euler state for $v$ from $G$ has norm at most $B(1+\|G\|)$, $B=B_{d,T}\ge1$.

Let $r_J=\sqrt{a\ell_J}$ and $R_J=B(1+r_J)+3$. For small $a=a_{d,T}>0$ the design density on $\|x\|\le R_J$ is at least
\[
 T^{-1}(2\pi)^{-d/2}
 \exp\!\left(-\frac{(R_J+\sqrt d)^2}{2\tau^2}\right)
 \ge c_{d,T}(2+J)^{-1/4},
\]
and $g_J-v$ is $C\ell_J^{b'}$-Lipschitz there. Averaging over a ball of radius $s=J^{-1/(2(p+2))}$ around a center with $\|x\|\le R_J-1$ and applying Cauchy--Schwarz bounds the gap at the center by
\[
 C\ell_J^{b'}s+C\ell_J^b J^{-3/8}s^{-p/2}\le CJ^{-\gamma},\qquad
 \gamma=1/(4(p+2)),
\]
absorbing logarithms. Couple the $K$-step Euler schemes through $G$ and let $h=T/K$. On $\|G\|\le r_J$, while the schemes differ by at most one they stay in $\|x\|\le R_J-1$, and the difference grows by the factor $1+hC_{d,T}$ plus $hCJ^{-\gamma}$ per step, so it stays below $C_{d,T}CJ^{-\gamma}<1$ for large $J$. Otherwise $1+\|x_K\|\le(1+hC\ell_J^b)^K(1+\|G\|)$ along the $g_J$ path, and
\[
 \big(\mathbb E[(1+\|G\|)^2\mathbf 1_{\{\|G\|>r_J\}}]\big)^{1/2}
 \le C_d e^{-r_J^2/8},
\]
so the terminal root-mean-square gap is at most $C_{d,D,T,K}J^{-\beta_{d,T}}$ with $\beta_{d,T}=\min\{\gamma,a/16\}$.

Each Euler step for $v$ has truncation error $C_{d,T}(1+\|G\|)h^2$, so spatial stability gives terminal error $C_{d,T}/K$. By uniqueness for the continuity equation the exact time-$T$ law is that of $(1-T)G+TY$, which is within $(1-T)\sqrt{2d}$ of $\widehat\pi_{1,n}$.

\begin{table}[ht]
\centering
\caption{Sufficient resources for root-mean-square terminal error $O(s_{n,d})$, with $s=\min(1/2,s_{n,d})$, $E_s=\exp(C_{d,D}s^{-3}\log(2/s))$, a uniform Euler grid and $nN$ Gaussian sources. The second row adds $N(0,h^2I_d)$ noise at each Euler step and projects onto the cube.}
\label{tab:algorithm-resources}
\small
\begin{tabular}{@{}lcccc@{}}
\toprule
Training and sampling rule & Width $m$ & Times $N$ & GD steps $J$ & Euler steps $K$\\
\midrule
All layers, ordinary Euler & $\exp(E_s)$ & $\exp(E_s)$ & $E_s$ & $O_d(s^{-3})$\\
All layers, noisy Euler and projection & $s^{-O_{d,D}(1)}$ & $s^{-O_{d,D}(1)}$ & $s^{-O_{d,D}(1)}$ & $O_d(s^{-3})$\\
\bottomrule
\end{tabular}
\end{table}

\subsection{A sufficient number of gradient and Euler steps}
\label{app:all-layer-time-budgets}

Here $1/2\le T<1$, $\tau=1-T$, the learning rate is that of Algorithm~\ref{alg:all-layers}, Euler meshes are uniform, and constants are uniform over empirical targets on the cube.

\begin{proposition}[Iteration counts for the all-layer sampler]
\label{prop:all-layer-time-budgets}
For $0<\varepsilon\le 1/2$, take
\[
  K=\left\lceil\frac{C_d}{\tau\varepsilon^2}\right\rceil,\qquad
  J=\left\lceil\exp\!\left\{
    C_{d,D}\left[\tau^{-2}
           +(K+1)\log\frac{e(K+2)}{\tau\varepsilon}\right]
             \right\}\right\rceil .
\]
With a finite width and training grid giving finite-width and training-grid error at most $\varepsilon$ in Appendix~\ref{subsec:all-layers-kernel}, the trained sampler has root-mean-square terminal $W_2$ error at most $C_{\rm stat}s_{n,d}+C_d(\tau+\varepsilon)$. In particular, for $s=s_{n,d}\le1/2$ and $\tau=\varepsilon=s$, it suffices that\[K=O_d(s^{-3}),\qquad J\le \exp\!\big(C_{d,D}s^{-3}\log(2/s)\big.\]
\end{proposition}
\begin{proof}
Let $x_J=\log(J+2)$, $V=(1+S)/\tau$ and $p=d+1$. Then, the all-layers comparator bounds hold as $CV^b$ and $CV^be^{-cS^2}$ with $b=b_d$, $c=c_d$ and $C=C_{d,D}$. To see this, extend time to $(-1,T+\tau/2)$ with a cutoff whose $q$th derivatives are $O(\tau^{-q})$, where $q\le d+5$ is the least even integer above $d+3$. By the differentiation identity of Appendix~\ref{subsec:all-layers-approximation}, an $r$th derivative of the posterior mean costs $C_dV^{3r}$, so the cutoff velocity has derivatives through order $q$ of $L^1$ norm $C_dV^{3q+d+2}$, and the kernel norm is at most $C_{d,D}V^{5d+22}$. Choosing $S=C_{d,D}\sqrt{x_J+\log(2/\tau)}$ makes the residual at most $1/J$, and $b=12(d+6)$ is admissible. Then \eqref{eq:all-layers-population-iteration} gives
\begin{align}
 \|g_J-v_n\|_{L^2(\mu)}&\le H_J J^{-1/2}, &
 \operatorname{Lip}(g_J)+\|g_J(0,0)\|&\le H_J, &
 H_J&=C_{d,D}(x_J/\tau)^b .
 \label{eq:resource-polylog-growth}
\end{align}

For $r\ge1$ let $\mathcal T_r=\{(x,t):0\le t\le T,\ \operatorname{dist}(x,t[0,1]^d)\le(1-t)r+1\}$. Every point of a space-time ball of radius $u\le\tau/2$ centered in $\mathcal T_r$ has $\|x'-t'y\|/(1-t')\le 2r+C_d/\tau$ for all $y\in[0,1]^d$, so the design density there is at least $c_d\exp(-C_dr^2-C_d/\tau^2)$. Let $r=\sqrt{a_dx_J}$ with $a_d$ small. For $x_J\ge C_d/\tau^2$ this density is at least $c_d(J+2)^{-1/4}$, and $g_J-v_n$ is $C_{d,D}(x_J/\tau)^b$-Lipschitz on these balls after enlarging $b$. With $u=\exp(-x_J/(2(p+2)))$, averaging as in Appendix~\ref{subsec:all-layers-transport} bounds the error at the center by
\[
 C_{d,D}(x_J/\tau)^b\big(u+(J+2)^{-3/8}u^{-p/2}\big)
 \le C_{d,D}(x_J/\tau)^b\exp(-x_J/[2(p+2)]) .
\]

Let $h=T/K$, $t_k=kh$ and $a_k=h/(1-t_k)\in[0,1]$. The Euler path of $v_n$ from $G$ satisfies $X_{k+1}^v=(1-a_k)X_k^v+a_km_n(X_k^v,t_k)$ with $m_n\in[0,1]^d$, so $X_k^v\in(1-t_k)G+t_k[0,1]^d$. Hence on $\|G\|\le r$ the $g_J$ path stays in $\mathcal T_r$ while it is within one of $X_k^v$. Since $\operatorname{Lip}_x(v_n(\cdot,t))\le(1-t)^{-1}+d(1-t)^{-3}$, the recursion amplifies the velocity error by at most $\exp(C_d/\tau^2)$, and for $x_J\ge C_{d,D}(\tau^{-2}+\log(2/\varepsilon))$ the result is at most $\varepsilon/2$, which closes the bootstrap.

On $\|G\|>r$, we have that \[1+\|X_K^{g_J}\|\le(1+CH_J)^K(1+\|G\|)\] and the teacher path has norm at most $\sqrt d+\|G\|$, so Cauchy--Schwarz bounds this contribution by $C_d(1+CH_J)^K\exp(-a_dx_J/8)$. With $L=\log(e(K+2)/(\tau\varepsilon))$ and $x_J=c[\tau^{-2}+(K+1)L]$, $\log(x_J/\tau)\le\log(2c)+CL$, so a large $c=C_{d,D}$ makes this at most $\varepsilon/2$. Finally, Proposition~\ref{prop:posterior-euler-tv} bounds the exact-posterior Euler sampler by $C_d(\tau+(K\tau)^{-1/2})=C_d(\tau+\varepsilon)$ for $K\ge2/\tau$, and adding the finite-network error and the target rate proves the claim.
\end{proof}

\subsection{Sufficient width and training grids}
\label{subsec:all-layer-finite-budgets}

Let $M=nN$ and let $E_{J,K}$ be the terminal Euclidean-norm separation, over a common new Gaussian, of the Euler schemes for $f_{\theta_J}$ and $g_J$, conditional on the targets, training array and initialization.

\begin{proposition}[Finite-horizon resources]\label{prop:all-layer-finite-budgets}
Fix $J\ge2$, $K\ge1$, $0<e\le1$ and $0<\delta<1$. Let
\[
H_{J,K}=C_{d,D}\big(1+C_{d,D}\sqrt J/K\big)^K,\qquad
 a=e/H_{J,K},\qquad q=\log(8/\delta).
\]
For suitable constants it suffices to take
\begin{align}
 m&\ge C_{d,D}J^4a^{-2}\{q+\log(2J/a)\},\nonumber\\
 N&\ge C_{d,D}\left\{J^2/a+J^4q^3/(na^2)\right\}.\label{eq:all-layer-finite-budgets}
\end{align}
Then $E_{J,K}\le e$ with probability at least $1-\delta$ given any targets. For the root-mean-square term, set
\begin{equation}
 L=(K+1)(4D+12)^{J+2},\qquad
 q=C_{d,D}L\log(C_{d,D}L/e).\label{eq:all-layer-budget-moment}
\end{equation}
Then $(\mathbb E[E_{J,K}^2\mid Y_1,\ldots,Y_n])^{1/2}\le 2e$. Replacing $e$ by $e/2$ realizes the final error term. For $T\ge1/2$, $\sqrt J$ in $H_{J,K}$ may be replaced by $\min\{\sqrt J,C_{d,D}(\log(J+2)/(1-T))^{b_d}\}$, with $b_d$ as in \eqref{eq:resource-polylog-growth}.
\end{proposition}

With $s=s_{n,d}\le1/2$, $1-T=e=s$, $B_s=s^{-3}\log(2/s)$ and $J,K$ from Proposition~\ref{prop:all-layer-time-budgets}, \eqref{eq:resource-polylog-growth} gives $\log H_{J,K}=O_{d,D}(B_s)$. So \eqref{eq:all-layer-finite-budgets} allows $m,N\le\exp(C_{d,D}B_s)$ at fixed confidence, and \eqref{eq:all-layer-budget-moment} gives $m,N\le\exp(\exp(C_{d,D}B_s))$ in mean square.

\begin{proof}
\textbf{The initial kernel.} For $0<u\le1/4$ and $m\ge C_{d,D}u^{-2}\{q+\log(2/u)\}$, we have $\xi_m\le u$ and $S_m\le C_{d,D}$ off probability $\delta/4$. Take a $c_{d,D}u$-net of the input hemisphere of size $(C_{d,D}/u)^{d+2}$. Post-activation variances at layer $r$ lie in $[2^{-r},D+1]$, and the ReLU product expectation for variances $b,c$ and covariance $v$ is $\sqrt{bc}\,h(v/\sqrt{bc})$ with
\[
 h(s)=\big(\sqrt{1-s^2}+(\pi-\arccos s)s\big)/(2\pi),
\]
which is Lipschitz in the covariance since $|h'|\le1/2$ and $|h-sh'|\le1/(2\pi)$. Bernstein's inequality for the subexponential ReLU products gives failure probability $2\exp(-c_Dmu^2)$ per net pair, and induction, a union bound and the Lipschitz bound from $S_m$ extend this to all inputs.

\textbf{Concentration of the grid.} Let $\phi(z)=k_D(z,\cdot)$, $C=\mathbb E[\phi\otimes\phi]$ and $b=\mathbb E[U\otimes\phi]$, with grid averages $\widehat C,\widehat b$. Off probability $\delta/4$,
\begin{equation}
 \|\widehat C-C\|_{\rm HS}+\|\widehat b-b\|_{\rm HS}
 \le C_{d,D}\big(N^{-1}+q^{3/2}M^{-1/2}\big).
 \label{eq:all-layer-grid-moments}
\end{equation}
The deviation term follows from Markov's inequality with $r=\max(2,q)$ and the symmetrization bound
\[
 \Big\|M^{-1}\sum_i(V_i-\mathbb EV_i)\Big\|_{L^r}\le C\sqrt{r/M}\max_i\|V_i\|_{L^r},
\]
where each summand has $L^r$ norm $C_{d,D}r$. The bias is a Riemann-sum error since $\phi$ is $1$-Lipschitz. Similarly $\overline{l^2}\le2(d+2)$ and $\overline{\|u\|^2}\le4(d+1)$ off probability $\delta/4$ when $M\ge C_{d,D}q^3$.

\textbf{Stability of training.} Let $\|r\|_M^2=M^{-1}\sum_i\|r_i\|^2$. The empirical operators for $k_m^0$ and $k_D$ have norm at most $(D+1/4)\overline{l^2}$, so $I-\eta\widehat K$ contracts in $\|\cdot\|_M$ and $I-\eta\widehat C$ in the kernel space. While the residual is $O_d(1)$ in $\|\cdot\|_M$ and the hidden parameters have moved by at most one, $\|h^r(z)\|/\sqrt m\le C_{d,D}l(z)$, $\|A_s\|_{\rm F}\le C_{d,D}J$, each hidden update is $C_{d,D}J/\sqrt m$, and $\|H_s-H_0\|_*\le C_{d,D}J^2/m$. The exact output update is the kernel step with $\langle H_s,H_s'\rangle$ plus $A_{s+1}(H_{s+1}-H_s)$, and replacing the kernel by $k_m^0$ and dropping the second term each cost $C_{d,D}J^2/m$ per step. Contraction then bounds the residual by $\|u\|_M+C_{d,D}(s+1)J^2/m$, which closes the induction for $m\ge C_{d,D}J^3$. Replacing $k_m^0$ by $k_D$ costs $C_{d,D}u$ per step, so with $|k_D(z,z_i)|\le Dl(z)l(z_i)$,
\[
 \|(f_{\theta_s}-g_s^M)|_{\rm grid}\|_M
 \le C_{d,D}J(J^2/m+u),\qquad
 \|f_{\theta_J}-g_J^M\|_*\le C_{d,D}(J^4/m+J^2u).
\]
Since $\|g_s\|_{\mathcal H_{k_D}^d}\le\sqrt{\eta s}\,\|v_n\|_{L^2}\le C_d\sqrt s$, the empirical and population recursions differ per step by $\eta(\|\widehat C-C\|\,\|g_s\|+\|\widehat b-b\|)$, and \eqref{eq:all-layer-grid-moments} gives
\[
 \|f_{\theta_J}-g_J\|_*\le C_{d,D}
 \big[J^4/m+J^2u+J^2/N+J^2q^{3/2}/\sqrt{nN}\big]\le a
\]
for $u=c_{d,D}a/J^2$ and \eqref{eq:all-layer-finite-budgets}.

\textbf{Transfer to the sampler.} Since $\operatorname{Lip}(g_J)+\|g_J\|_*\le C_{d,D}\sqrt J$, each trained Euler step multiplies $1+\|z_k\|$ by at most $1+C_{d,D}\sqrt J/K$, and the velocity gap is at most $al(z_k)$. Hence the terminal separation is at most $C_{d,D}a(1+C_{d,D}\sqrt J/K)^K(1+\|Z_0\|)$, which proves the confidence bound, and \eqref{eq:resource-polylog-growth} gives the alternative $H_{J,K}$.

\textbf{The exceptional event.} Let $X=2+\overline{l^2+\|u\|^2}+S_m$, so $\|X\|_{L^r}\le C_{d,D}(1+r)$ uniformly. If $Q_s\ge2$ bounds $X$, the output Frobenius norm and all normalized hidden norms at step $s$, then $\|f_{\theta_s}\|_*\le(2Q_s)^{D+1}$ and $Q_{s+1}\le(C_DQ_s)^{2D+4}$, so $Q_J\le(C_DX)^{(2D+5)^{J+1}}$. Composing $K$ Euler steps gives $\|E_{J,K}\|_{L^4}\le(C_{d,D}L)^L$, so the exceptional event contributes at most $\delta^{1/4}(C_{d,D}L)^L\le e$ for the $q$ of \eqref{eq:all-layer-budget-moment}.
\end{proof}

\subsection{Polynomial resources with Gaussian noise in the Euler updates}
\label{app:smoothed-budget}

A variant of the sampler has all four resources polynomial in the accuracy at fixed $d$ and $D$. Training is unchanged. Let $Q=[0,1]^d$ with Euclidean projection $P_Q$, draw independent $\xi_k\sim N(0,I_d)$, let $h=T/K$, and return $P_Q(Z_K)$ after
\begin{equation}
 Z_0\sim N(0,I_d),\qquad
 Z_{k+1}=Z_k+h f_{\theta_J}(Z_k,kh)+h\xi_k.
 \label{eq:small-noise-sampler}
\end{equation}
The accumulated noise variance is $Kh^2=T^2/K$.

\begin{proposition}[Polynomial training and sampling resources for \eqref{eq:small-noise-sampler}]
\label{prop:small-noise-budgets}
At fixed $d,D$, let $s=\min(1/2,s_{n,d})$, $T=1-s$, and $b=12(d+6)$. With large constants depending on $d,D$, it suffices that $K=\lceil C_ds^{-3}\rceil$, $J=\big\lceil C_{d,D}s^{-3(b+5)}\log^{3b}(2/s)\big\rceil$, $m=\big\lceil C_{d,D} J^4s^{-10}\log(2J/s)\big\rceil$, and 
 $N=\big\lceil C_{d,D}\{J^2s^{-5}+J^4s^{-10}\log^3(2/s)/n\}\big\rceil$.
Then the law of the returned sample given the training run has root-mean-square $W_2$ distance at most $C_{\rm stat}'s_{n,d}$ from $\pi_1$.
\end{proposition}

\begin{proof}
Condition on the targets, let $p_t$ be the empirical interpolant density, $\tau=s$, and $a(t)=\mathbb E_{p_t}\|g_J(X,t)-v_n(X,t)\|$. By \eqref{eq:resource-polylog-growth}, $\|a\|_{L^2(\mathrm{d}t/T)}\le H_J/\sqrt J$. Coupling the interpolants at two times through their endpoints, with $\|D_xv_n\|\le C_d\tau^{-3}$ and $\|\partial_tv_n\|\le C_d\tau^{-4}(1+\|x\|)$, shows that $a$ is $C_{d,D}H_J$-Lipschitz. Averaging over intervals of length $\min(T,J^{-1/3})$ gives $\sup_{t\le T}a(t)\le C_{d,D}H_JJ^{-1/3}\le C_ds^5$ for the given $J$. The training part of the proof of Proposition~\ref{prop:all-layer-finite-budgets}, with tolerance $c_ds^5$ and failure probability $s^2$, then gives
\[
 \sup_{t\le T}\mathbb E_{p_t}\|f_{\theta_J}(X,t)-v_n(X,t)\|\le C_{d,D}s^5 .
\]

Let $\gamma_h=N(0,h^2I_d)$. Three one-step comparisons in total variation hold.
\begin{itemize}
 \item The learned and teacher updates differ only in mean, by $h(f_{\theta_J}-v_n)$, so by Pinsker's inequality we have that $C_{d,D}s^5$ on $p_t$.
 \item The teacher update is within $C_d(h/(1-t))^2$ of $p_{t+h}*\gamma_h$ by Proposition~\ref{prop:posterior-euler-tv}.
 \item Convolving with $\gamma_h$ raises each component variance $r'^2$ of $p_{t+h}$ by $h^2$, which costs $C_dh^2/r'^2$ with $r'\ge(1-t)/2$.
\end{itemize}
The learned noisy transitions contract total variation, so telescoping gives total variation $C_{d,D}(Ks^5+1/(K\tau))=O_{d,D}(s^2)$ from $p_T$, and projection preserves it. On $Q$, $W_2^2\le d\,\operatorname{TV}$, the projected interpolant is within $\sqrt{2d}\,\tau$ of the empirical law, and on the exceptional training event the transport cost is at most $d$. Integrating over the runs and adding the empirical target bound proves the claim.
\end{proof}

\section{Statistical estimation of the target}\label{app:statistical}
This appendix bounds the estimation term in \eqref{eq:total-decomposition}, in expectation and with confidence for $d\ge5$, and then controls the flow and the Euler scheme of the empirical posterior velocity.

\subsection{Empirical transport on the cube}
\label{app:sharp-empirical}

The following special case of \citet{fournier2015empirical} gives the rate $s_{n,d}=n^{-1/d}$.

\begin{lemma}[Empirical transport estimate]\label{lem:sharp-empirical}
For independent observations from any law $\mu$ on $[0,1]^d$, let
$\widehat\mu_n$ be their empirical law. For $d\ge5$ there exists $C_d<\infty$,
depending only on $d$, such that
$\mathbb E W_2^2(\widehat\mu_n,\mu)\le C_d n^{-2/d}$. Moreover, with probability at least $1-\delta$, for $0<\delta<1$, we have
\[W_2^2(\widehat\mu_n,\mu)\le C_d n^{-2/d}+d\sqrt{\frac{\log(1/\delta)}{2n}} .\]
\end{lemma}
\begin{proof}
At level $j$ partition the cube into $2^{dj}$ dyadic cells of side
$2^{-j}$, assigning boundary points consistently. Let
$V_j=\tfrac12\sum_C|\widehat\mu_n(C)-\mu(C)|$ at this level.
Matching mass within each leaf at depth $J$, then residuals among siblings level by level up to the root, gives a coupling with
\[
 W_2^2(\widehat\mu_n,\mu)\le d4^{-J}
   +d\sum_{j=1}^J4^{-(j-1)}V_j.
\]
Summing the binomial standard deviations over the cells gives
$\mathbb E V_j\le \tfrac12\sqrt{2^{dj}/n}$.
Taking $J=\lceil(\log_2 n)/d\rceil$ yields
\[
 \mathbb E W_2^2(\widehat\mu_n,\mu)\le d n^{-2/d}
 +2d\,n^{-1/2}\sum_{j=1}^J 2^{(d/2-2)j}.
\]
Since $d>4$ the geometric sum is at most $C_d2^{(d/2-2)J}\le C_dn^{1/2-2/d}$, which gives the claim.

Changing one observation changes $W_2^2(\widehat\mu_n,\mu)$ by at most $d/n$ (redirect its mass $1/n$ in an optimal coupling), so the concentration bound follows from bounded differences.
\end{proof}

\textbf{Lower bounds.}
For the uniform law on the cube, let $v_d$ be the volume of the Euclidean
unit ball. The union of $n$ balls of radius $(2nv_d)^{-1/d}$ contains
at most half the cube's mass, so every coupling to a measure on their $n$
centers has root-mean-square cost at least $(2nv_d)^{-1/d}/\sqrt2$, and the exponent $1/d$ is sharp. For arbitrary estimators, split $4n$ points of $[1/2,1]^d$ at separation $r=1/(2(4n)^{1/d})$ into $2n$ pairs and put mass $1/(2n)$ on one point of each pair, chosen by a fair coin. After $n$ observations at least $n$ pairs are unseen and their coins stay fair, so two independent draws from the posterior are at $W_2$-distance at least $r/2$ with probability at least $1/2$. By the triangle inequality every estimator then has error at least $r/4$ with probability at least $1/4$ for some target, so the exponent $1/d$ is minimax.

\begin{proposition}[Empirical Wasserstein confidence bound]
\label{prop:empirical-confidence}
Let $\widehat\mu_n$ be the empirical law of $n\ge2$ independent
observations from $\mu$ on $[0,1]^d$. Fix $0<\delta<1$, and let
$J=\lceil(\log_2 n)/d\rceil$. With probability at least $1-\delta$,
$W_2(\widehat\mu_n,\mu)\le B_{\rm all}$, where
\begin{equation}
\label{eq:empirical-confidence-all}
 B_{\rm all}^2 =
 d4^{-J}+d\sum_{j=1}^J4^{1-j}
  \min\!\left\{1,\frac12\sqrt{2^{dj}/n}\right\}
 +d\sqrt{\frac{\log(1/\delta)}{2n}} .
\end{equation}
At each fixed confidence level, $B_{\rm all}=O_d(s_{n,d})$ for $d\ge5$.
\end{proposition}
\begin{proof}
In the dyadic proof of Lemma~\ref{lem:sharp-empirical} the expected TV at level $j$ is at most
$\min\{1,\tfrac12\sqrt{2^{dj}/n}\}$, and one observation moves
$W_2^2(\widehat\mu_n,\mu)$ by at most $d/n$, so McDiarmid's inequality gives \eqref{eq:empirical-confidence-all}.
\end{proof}

\subsection{A polynomial number of Euler steps for the empirical posterior}
\label{app:efficient-posterior-euler}
Let $\nu$ be any probability law on $Q=[0,1]^d$, including the empirical law of
the targets. Write $p_t$ for the density of $X_t=tY+(1-t)G$ and
$v_t(x)=\mathbb E[Y-G\mid X_t=x]$, with $Y\sim\nu$ independent of the
standard Gaussian $G$. The constants below do not depend on the atoms
of an empirical $\nu$.

\begin{proposition}[Euler approximation in total variation]\label{prop:posterior-euler-tv}
For $0=t_0<\cdots<t_K=T<1$, let $h_k=t_{k+1}-t_k$, $r_k=1-t_k$,
$H=\sum_{k=0}^{K-1}(h_k/r_k)^2$, and $\tau=1-T$.
If $h_k/r_k\le1/2$ for all $k$, the Euler field $v_{t_k}$ started from $G$
has final law $P^{v,K}_T$ satisfying
\begin{equation}
 \label{eq:posterior-euler-tv}
 \operatorname{TV}(P^{v,K}_T,p_T)\le C_d H,\qquad
 W_2(P^{v,K}_T,\nu)\le(1+\sqrt2)\sqrt d\,\tau+C_d\sqrt H .
\end{equation}
Here a density in a probability distance denotes its associated law.
On the uniform grid $H\le 1/(K\tau)$, and $K\ge1/\tau$ suffices for the
step condition. The grid $r_k=\tau^{k/K}$ has
$H\le \log^2(1/\tau)/K$ whenever $K\ge\log_2(1/\tau)$.
Taking $\tau=\varepsilon\le1/2$ thus gives $O_d(\varepsilon)$ terminal
error relative to $\nu$ with $O_d(\varepsilon^{-3})$ uniform steps or
$O_d(\varepsilon^{-2}\log^2(1/\varepsilon))$ geometric steps.
\end{proposition}

\begin{proof}
Fix $t$, set $r=1-t$ and $m(x)=\mathbb E[Y\mid X_t=x]$, and use
$\|\cdot\|_{a,t}$ for an $L^a(p_t)$ tensor norm. For any fixed
$1\le a<\infty$ the following bounds hold with constants depending on $d,a$: specifically, we have $\|v_t\|_{a,t}\le C_{d,a}$, $\|D^j v_t\|_{a,t}\le C_{d,a}r^{-j}$ for $1\le j\le3$, and  for $1\leq j\leq 2$, $\|(D^j p_t)/p_t\|_{a,t}$.

The first bound is conditional Jensen. For the last, the two ratios are
conditional expectations of $-G/r$ and $(GG^\top-I)/r^2$ given $X_t$.
For the middle bound the posterior is an exponential tilt in $x$
with sufficient statistic $Y$ and parameter $tx/r^2$. Thus
$D^jm(x)=(t/r^2)^j\kappa_{j+1}(Y| X_t=x)$, where $\kappa$
is the conditional cumulant tensor (differentiate the log normalizing
integral $j+1$ times in the tilt). A cumulant of order $b\ge2$ is
translation invariant, and by the moment-cumulant formula and
H\"older's inequality its norm is at most $C_{d,b}\mathbb E[\|Y-z\|^b
\mid X_t=x]$ for any $z$. For $t\ge1/2$ choose $z=x/t$.
Since $Y-X_t/t=-(r/t)G$, conditional Jensen bounds the cumulant in
$L^a(p_t)$ by $C_{d,a,b}r^b$. For $t<1/2$ use $z=0$ and $r\ge1/2$.
Combining these bounds with $v_t=(m-x)/r$ proves the posterior Euler derivative.

For $0\le u\le h\le r/2$ define $F_u(x)=x+u v_t(x)$.
Since $Dm=t\operatorname{Cov}(Y\mid X_t=x)/r^2$ is positive semidefinite,
$DF_u\succeq(1-u/r)I$, so $B=(DF_u)^{-1}$ has norm at most two, and
\[
 \|DB\|\le C_d u\|D^2v_t\|,\qquad
 \|D^2B\|\le C_d\big(u\|D^3v_t\|+u^2\|D^2v_t\|^2\big).
\]
Then, $\|D^jB\|_{a,t}\le C_{d,a}r^{-j}$
for $j=1,2$. Write $b_i=Be_i$, where $e_i$ is a coordinate vector, and
let $w_{ij}=(v_t)_i(v_t)_j$. The product rule and H\"older's inequality give
$\|D^j w_{ij}\|_{a,t}\le C_{d,a}r^{-j}$ for $0\le j\le2$.
Using $b_i\cdot\nabla(\phi\circ F_u)=(\partial_i\phi)\circ F_u$ twice,
integration by parts for $\phi\in C_c^\infty(\mathbb R^d)$ gives
\[
 \int p_t w_{ij}(\partial_{ij}\phi)(F_u)\,\mathrm{d}x
 =\int \phi(F_u)\,\nabla\!\cdot
       \big[b_j\,\nabla\!\cdot(p_t w_{ij}b_i)\big]\,\mathrm{d}x .
\]
Expanding the divergences gives contractions of derivatives of
$p_t,w_{ij},b_i,b_j$ of total order two. Dividing by $p_t$ and applying
H\"older's inequality with the $L^4(p_t)$ bounds bounds the right side by
$C_d\|\phi\|_\infty r^{-2}$. (A spatial cutoff and dominated convergence
justify the integration by parts.) Thus $u\mapsto\int\phi(F_u(x))p_t(x)\,\mathrm{d}x$ has second derivative bounded by
$C_d\|\phi\|_\infty r^{-2}$.

The curve $u\mapsto\int\phi\,p_{t+u}$ has the same value and first
derivative at zero, since the derivative there is
$\mathbb E[\nabla\phi(X_t)\cdot(Y-G)]=\int\nabla\phi\cdot v_t p_t$.
Its second derivative has the same bound, because the second time
derivative of each Gaussian component density, divided by the density,
is $(1-s)^{-2}$ times a degree-four polynomial in $(x-sy)/(1-s)$ with
coefficients bounded over $y\in Q$, and $1-s\ge r/2$.
Taylor's formula now gives
$\operatorname{TV}((F_h)_\#p_t,p_{t+h})\le C_d(h/r)^2$ by duality
and approximation of bounded tests by smooth ones. Pushforward by each
subsequent Euler map contracts total variation, hence the local errors
sum to the bound in \eqref{eq:posterior-euler-tv}.

Each Euler update is a convex combination, with weights $1-h_k/r_k$ and
$h_k/r_k$, of the current state and a point of $Q$, so the endpoint is
$\tau G+(1-\tau)V$ with $V\in Q$ since $\prod_k(1-h_k/r_k)=\tau$.
Its projection onto $Q$ is within $\tau\sqrt d$ in root-mean-square,
and the projection of a true interpolant is within $\tau\sqrt{2d}$ of
its target. The two projected laws live on a set of diameter $\sqrt d$
and have total variation at most $C_dH$, so a maximal coupling bounds
their $W_2$ by $\sqrt{dC_dH}$. Finally on a uniform grid with step $h$,
$H\le h\int_0^T(1-t)^{-2}\mathrm{d}t\le1/(K\tau)$ by monotonicity. On the geometric
grid the ratio $h_k/r_k=1-\tau^{1/K}\le\log(1/\tau)/K$ is constant.
\end{proof}

\section{Proof of the hidden-layer optimization theorem}
\label{section: learning error}
The argument for Theorem~\ref{theorem: learning error} conditions on a finite
input batch and its labels. A lower frame bound for frozen ReLU features
permits a Gaussian reflection at the first trained layer. Comparing both
runs at their current residuals yields a gradient lower bound along the
entire trajectory. Local control of the Jacobian then gives descent and
bounded path length.
\begin{itemize}
 \item Theorem~\ref{theorem: master theorem}: reduction to local bounds along the trajectory.
 \item Appendix~\ref{subsection: random initialization lemmas}: initialization events and the frozen feature frame.
 \item Appendix~\ref{subsection: perturbation lemmas}: forward and backward perturbation bounds.
 \item Appendix~\ref{subsection: establishing semismoothness property}: semi-smoothness of the loss.
 \item Appendix~\ref{subsection: gradient upper bound}: the gradient upper bound.
 \item Appendix~\ref{subsection: inactive projection}: the projection onto $\mathcal B_\rho$ is inactive.
 \item Appendix~\ref{subsection: gradient lower bound}: the gradient lower bound.
\end{itemize}

\textbf{Notation.} For $p=(i,j)$ write $\bar X_p=\bar X_{ij}=(X_{ij},t_j)$ and $U_p=U_{ij}=X_{1,i}-X_{0,ij}$, where $X_{1,i}=Y_i$ and the source $X_{0,ij}$ is $G_{ij}$ or $G_i$ in the two designs. After Lemma~\ref{lem:isa-geometry} the proof uses only the deterministic geometry of this batch. The input layer is $\mathbf W_0=[\mathbf A\ a_{\rm time}]$, the frozen output is $\mathbf W_{L+1}=a_{\rm out}\mathbf G/\|\mathbf G\|_{\rm op}$, the full spectral gain is $c=a_{\rm out}R_{\rm hid}^{L}$, and only $\theta=(\mathbf W_1,\ldots,\mathbf W_L)$ is trained. At initialization the entries of $\mathbf W_0,\mathbf W_1^{(0)},\ldots,\mathbf W_L^{(0)}$ are independent $\mathcal N(0,2/m)$ and, independently, $\mathbf G_{ab}\sim\mathcal N(0,1/d)$. Hidden parameter tuples carry the product Frobenius norm. We set $F(\theta)=((nN)^{-1/2}\mathbf W_{L+1}q_{ij,L})_{i,j}$, $y=((nN)^{-1/2}U_{ij})_{i,j}$, $\mathcal L(\theta)=\|F(\theta)-y\|^2$, $\ell_i(\theta)=N^{-1}\sum_j\|\mathbf W_{L+1}q_{ij,L}-U_{ij}\|^2$, $\mathcal B_\rho=\{\theta:\|\theta-\theta^{(0)}\|_F\le\rho\}$ and $\Theta_{\rm hid}=\{\theta:\max_\ell\|\mathbf W_\ell\|_{\rm op}\le R_{\rm hid}\}$. The selected ReLU derivative is $\sigma'(0)=0$, and with the selected Jacobian $\mathbf J_\theta$ of $F$ we have $g(\theta)=\nabla\mathcal L(\theta)=2\mathbf J_\theta^\top(F(\theta)-y)$.

\begin{theorem}[Descent from local bounds]\label{theorem: master theorem}
    Let $\mathcal{L}(\theta) = \mathcal{L}_{emp}(\theta) = \frac1n \sum_{i=1}^n \sum_{j=1}^N \beta_j \|v_\theta(X_{ij}, t_j) - U_{ij}\|^2$ where $U_{ij} = X_{1,i} - X_{0,ij}$ and $\beta_j=1/N$. Let the projected gradient descent update over the trainable hidden layers be given by $\theta^{(k+1)} = \Pi_{\Theta_{\rm hid}}(\theta^{(k)} -h \nabla \mathcal{L}(\theta^{(k)}))$, and define the projected-gradient mapping $G_h(\theta) \coloneqq \frac1h (\theta - \Pi_{\Theta_{\rm hid}}(\theta - h\nabla\mathcal{L}(\theta)))$.  Suppose $\theta^{(0)}\in\Theta_{\rm hid}$ and fix $\rho>0$. Assume the semi-smoothness estimate below holds
for every $\theta,\theta'\in\mathcal B_\rho$, and the two gradient-mapping
bounds hold at the actual iterates under consideration:
    \begin{enumerate}
        \item Projected-gradient lower bound along the iterates (\cref{thm: gradient lower bound appendix}): there is a constant $\mu_*>0$ such that $\|G_h(\theta)\|_F^2 \geq \mu_*\mathcal{L}(\theta)$, \item A gradient-mapping upper bound (\cref{lemma: gradient-upper-bound}): $\|G_h(\theta)\|^2 \leq \bar{\mu} \mathcal{L}(\theta)$,
        \item Semi-smoothness (\cref{cor:depth35-local-semismoothness}): there exist constants $\alpha_\rho, b_\rho, c_\rho \geq 0$ such that
        \begin{align*}
 \mathcal{L}(\theta')&\leq\mathcal{L}(\theta)+\langle\nabla\mathcal{L}(\theta),\theta'-\theta\rangle
       +\alpha_\rho\sqrt{\mathcal{L}(\theta)}\|\theta'-\theta\|_F\\
 &\quad+b_\rho\sqrt{\mathcal{L}(\theta)}\|\theta'-\theta\|_F^2
       +c_\rho\|\theta'-\theta\|_F^2.
\end{align*}
    \end{enumerate}
    If $\alpha_\rho^2 \leq \frac{\mu_*}{4}, c_\rho \leq \frac{1}{8h}$, and $b_\rho \sqrt{\mathcal{L}(\theta^{(0)})}\leq \frac{1}{8h}$, then every iterate $\theta^{(0)},\ldots,\theta^{(K)}\in\mathcal B_\rho$ satisfies, for $0\le k<K$, the contraction \begin{align*}\mathcal{L}(\theta^{(k+1)}) \leq \left(1-\frac{h\mu_*}{4}\right)\mathcal{L}(\theta^{(k)}),\end{align*}
    and hence, we have that $\mathcal{L}(\theta^{(K)}) \leq \epsilon_{\text{train}}$ whenever $K\geq \frac{4}{h \mu_*} \log \frac{\mathcal{L}(\theta^{(0)})}{\epsilon_{\text{train}}}$.
\end{theorem}
\begin{proof}
Let $L_k=\mathcal L(\theta^{(k)})$ and $\Delta_k=\theta^{(k+1)}-\theta^{(k)}=-hG_h(\theta^{(k)})$. The optimality condition of the projection gives $\langle\nabla\mathcal L(\theta^{(k)}),\Delta_k\rangle\le-\|\Delta_k\|_F^2/h$ (Lemma~\ref{lemma: pythagorean projection inequality}). Semi-smoothness and Young's inequality (Lemma~\ref{lemma: young's inequality}) applied to $\alpha_\rho\sqrt{2hL_k}\cdot\|\Delta_k\|_F/\sqrt{2h}$ then give
\begin{align*}
L_{k+1}&\le L_k+\langle\nabla\mathcal L(\theta^{(k)}),\Delta_k\rangle+\alpha_\rho\sqrt{L_k}\|\Delta_k\|_F+\big(b_\rho\sqrt{L_k}+c_\rho\big)\|\Delta_k\|_F^2\\
&\le L_k-\Big(\frac1h-c_\rho-b_\rho\sqrt{L_k}\Big)\|\Delta_k\|_F^2+\frac1{4h}\|\Delta_k\|_F^2+\alpha_\rho^2hL_k\\
&\le L_k-\frac1{2h}\|\Delta_k\|_F^2+\alpha_\rho^2hL_k
=L_k-\frac h2\|G_h(\theta^{(k)})\|_F^2+\alpha_\rho^2hL_k\\
&\le\Big(1-\frac{h\mu_*}2+\alpha_\rho^2h\Big)L_k\le\Big(1-\frac{h\mu_*}4\Big)L_k.
\end{align*}
The third line uses $c_\rho\le1/(8h)$ and, inductively, $b_\rho\sqrt{L_k}\le b_\rho\sqrt{L_0}\le1/(8h)$. The fourth uses the gradient-mapping lower bound and $\alpha_\rho^2\le\mu_*/4$. Section~\ref{subsection: inactive projection} shows that the unprojected proposals are feasible and local, so $G_h(\theta^{(k)})=g(\theta^{(k)})$ and Section~\ref{subsection: gradient lower bound} gives the lower bound. Unrolling,
\begin{align*}
L_K\le\Big(1-\frac{h\mu_*}4\Big)^KL_0\le e^{-h\mu_*K/4}L_0\le\epsilon_{\rm train}
\qquad\text{when }K\ge\frac4{h\mu_*}\log\frac{L_0}{\epsilon_{\rm train}}.
\end{align*}
\end{proof}

\begin{lemma}[Projection Inequality]  \label{lemma: pythagorean projection inequality} Let $\theta^+ = \Pi_{\Theta_{\rm hid}}(\theta - h\nabla \mathcal{L}(\theta))$. Then, for all $\theta\in\Theta_{\rm hid}$, we have
    \begin{equation}\langle \nabla  \mathcal{L}(\theta), \theta^+ - \theta\rangle \leq -\frac{1}{h}\|\theta^+ - \theta\|_F^2\label{eqn: projection inequality}\end{equation} and 
    \begin{equation}\|\theta^+ - \theta\|_F \leq h\|\nabla \mathcal{L}(\theta)\|_F.\label{eqn: projection inequality v2}
    \end{equation}
\end{lemma}
\begin{proof}
Convexity of $\Theta_{\rm hid}$ gives $\langle\theta-h\nabla\mathcal L(\theta)-\theta^+,Z-\theta^+\rangle\le0$ for all $Z\in\Theta_{\rm hid}$. Taking $Z=\theta$,
\begin{align*}
0&\ge\langle\theta-h\nabla\mathcal L(\theta)-\theta^+,\theta-\theta^+\rangle
=\|\theta-\theta^+\|_F^2-h\langle\nabla\mathcal L(\theta),\theta-\theta^+\rangle,
\end{align*}
which is \eqref{eqn: projection inequality}. Since $\theta=\Pi_{\Theta_{\rm hid}}(\theta)$ and the projection is nonexpansive, $\|\theta^+-\theta\|_F\le h\|\nabla\mathcal L(\theta)\|_F$.
\end{proof}

\subsection{Random Initialization Lemmas}
\label{subsection: random initialization lemmas}
Let $\mathcal{I}=[n]\times[N]$. For $p=(i,j)\in\mathcal{I}$, write
$\bar{X}_p\coloneqq\bar{X}_{ij}=[X_{ij}^{\top},t_j]^{\top}\in\mathbb R^{d+1}$.
At initialization, we have $q_{p,-1}^{(0)}\coloneqq \bar{X}_p$,
$r_{p,\ell}^{(0)}=\mathbf{W}_\ell^{(0)}q_{p,\ell-1}^{(0)}$, and
$q_{p,\ell}^{(0)}=\sigma(r_{p,\ell}^{(0)})$ for $0\le\ell\le L$.
The input and output layers are frozen, and we write
$a_{\rm out}=cR_{\rm hid}^{-L}$ and $\mathbf{W}_{L+1}=a_{\rm out}\mathbf{G}/\|\mathbf{G}\|_{\rm op}$.

The main output is the joint initialization event of Corollary~\ref{corollary: joint initialization} and its consequences in Remark~\ref{remark: consequences of initialization}.

In what follows $p=(i,j)$, $z_p=\bar X_{ij}$ and $u_p=z_p/\|z_p\|$.
\begin{lemma}[Interpolant norms and angular separation]\label{lem:isa-geometry}
Under the target conditions of Theorem~\ref{theorem: learning error},
let $c_z=b/4$, $C_z=\sqrt5$, and let $g$ have the value appropriate
to the source experiment. Conditional on the targets, with failure
probability at most
\[
 \delta_{\rm data}=\min\{1,4nN e^{-b^2d/8}+4(nN)^2 e^{-d/64}\},
\]
one has simultaneously
\[
 c_z\sqrt d\le\|z_p\|\le C_z\sqrt d,\quad
 \|U_p\|\le3\sqrt d,\quad
 |\langle u_p,u_q\rangle|\le1-g\quad(p\ne q).
\]
Write $\mathcal E_{\rm data}^{\rm norm}$ for the two norm conditions.
\end{lemma}
\begin{proof}
Write $B$ for the source Gaussian at $p$, $Y=Y_i$, and
$X_p=(1-t_j)B+t_jY$. With failure probability at most $e^{-d/2}$,
$\|B\|\le2\sqrt d$ by Gaussian norm concentration. This gives
$\|z_p\|^2\le4d+1\le5d$ and $\|U_p\|\le3\sqrt d$.
If $P$ is an orthogonal projection of rank $r\ge d-2$ independent
of $B$, then $\|PB\|^2\sim\chi_r^2$ conditional on $P$. For $d\ge8$,
$\Pr(\|PB\|^2<d/2\mid P)\le\exp[-(r-d/2)^2/(4r)]\le e^{-d/64}$.
Use this inequality first with $P=P_{Y^\perp}$. When $t_j\le1/2$,
$\|X_p\|\ge(1-t_j)\|PB\|\ge\sqrt{d/8}$. For $t_j>1/2$,
$|\langle B,Y/\|Y\|\rangle|\le b\sqrt d/2$ except with
probability $2e^{-b^2d/8}$, giving
$\|X_p\|\ge t_jb\sqrt d-(1-t_j)b\sqrt d/2\ge b\sqrt d/4$.

For $p\ne q$ whose sources are independent, condition also on $z_q$.
Project in the spatial coordinates orthogonally to
$\operatorname{span}(Y,X_q)$ and set the time coordinate to zero.
The resulting vector is perpendicular to $z_q$, and its length is
$(1-t_j)\|PB\|$. Thus
$1-\langle u_p,u_q\rangle^2\ge (1-T)^2/10$ except on the norm and
projection failures above. Since $1-|a|\ge(1-a^2)/2$ for $|a|\le1$,
the stated gap $(1-T)^2/24$ follows.

For two times on a shared path let $z(t)\!=\!(B+t(Y-B),t)$. The squared
area of their parallelogram is\looseness=-1
\[
 \|z(t)\wedge z(s)\|^2=(t-s)^2\big(\|B\|^2+\|Y\|^2\|P_{Y^\perp}B\|^2\big).
\]
The area identity follows by bilinearity of the exterior product.
Dividing by $\|z(t)\|^2\|z(s)\|^2\le25d^2$ gives a squared sine
at least $b^2(t-s)^2/50$. Distinct grid points are at least $T/N$ apart.
A union bound over the source norm and one-dimensional tests, the
single-index projections, and at most $(nN)^2$ ordered distinct-source
pairs yields the asserted failure probability.
\end{proof}

Let $H_p=\|q_{p,0}^{(0)}\|$ and consider the filtration 
$\mathcal F_\ell=\sigma(\mathbf{W}_0,\mathbf{W}_1^{(0)},\ldots,\mathbf{W}_\ell^{(0)})$,
where $\mathcal F_{-1}$ is the trivial filtration after conditioning on the data.
\begin{lemma}[First-layer feature norm preservation]
\label{lem:e1-first-features}
Fix any nonzero inputs $\bar{X}_1,\ldots,\bar{X}_{nN}$, independently of initialization.
Then, if $m\geq \Omega(\log \frac{nN}{\delta_{\rm init}})$, with probability at least $1-\delta_{\rm init}$, for all $(i,j)\in \mathcal{I}$, 
\[\frac12\|\bar{X}_p\|_2^2\le H_p^2
\le\frac32\|\bar{X}_p\|_2^2,\]
and therefore $H_p=\Theta(\sqrt{d})$ for all $(i,j)\in \mathcal{I}$, and we denote this event by $\mathcal E_0$.
\end{lemma}
\begin{proof}
Conditional on $\bar X_p$ the coordinates of $r_{p,0}^{(0)}$ are independent $N(0,2\|\bar X_p\|^2/m)$, so
\begin{align*}
H_p^2=\sum_{k=1}^m\big((r_{p,0}^{(0)})_k\big)_+^2=\frac{\|\bar X_p\|^2}m\sum_{k=1}^mY_k,\qquad Y_k=2g_k^2\mathbf 1\{g_k>0\},
\end{align*}
with $g_k$ standard normal. The $Y_k$ are independent sub-exponential with mean one, so Bernstein's inequality gives $|m^{-1}\sum_kY_k-1|\le1/2$ except with probability $2e^{-\Omega(m)}$. A union bound over $p\in\mathcal I$ completes the proof.
\end{proof}

\begin{lemma}[Hidden spectral slack and acceptance]
\label{lem:e1-spectral-acceptance}
Let $\Delta_h=R_{\rm hid}-s_{\rm hid}-2\sqrt2>0$,
$\Delta_x=B_x-\sqrt2>0$, and $\Delta_t=B_t-\sqrt2>0$.
Define the spectral-slack and acceptance events by
$\mathcal E_{\rm hid,op}=\{\max_{\ell\in[L]}\|\mathbf{W}_\ell^{(0)}\|_{\rm op}
\le R_{\rm hid}-s_{\rm hid}\}$ and $\mathcal E_{\rm acc}
 =\mathcal E_{\rm hid,op}\cap\{\|\mathbf{A}\|_{\rm op}\le B_x,\ \|a_{\rm time}\|_2\le B_t\}$ with $p_{\rm acc}=\Pr[\mathcal E_{\rm acc}]$. Then, we have that
$\Pr[\mathcal E_{\rm hid,op}^c]\le L e^{-m\Delta_h^2/4}$.
\end{lemma}
\begin{proof}
For a standard Gaussian $a\times b$ matrix $\mathbf M$, $\Pr[\|\mathbf M\|_{\rm op}>\sqrt a+\sqrt b+t]\le e^{-t^2/2}$ \citep{vershynin2018high}. With $\mathbf W_\ell^{(0)}=\sqrt{2/m}\,\mathbf M_\ell$ and $t=\sqrt{m/2}\,\Delta_h$, a union bound over $\ell$ gives
\begin{align*}
\Pr(\mathcal E_{\rm hid,op}^c)\le\sum_{\ell=1}^L\Pr\big[\|\mathbf W_\ell^{(0)}\|_{\rm op}>R_{\rm hid}-s_{\rm hid}\big]\le Le^{-m\Delta_h^2/4}.
\end{align*}
For $m\ge 8d/\Delta_x^2$ the rectangular Gaussian norm estimate gives
$\Pr(\|\mathbf A\|_{\rm op}>B_x)\le e^{-m\Delta_x^2/16}$:
the term $\sqrt{2d/m}$ consumes at most half the slack. Gaussian
norm concentration gives
$\Pr(\|a_{\rm time}\|>B_t)\le e^{-m\Delta_t^2/4}$.
In particular the intersection of the three acceptance events has
$p_{\rm acc}\ge1/2$ provided
\begin{equation}\label{eq:e1-acceptance-width}
m\ \ge\ \max\left\{\frac{8d}{\Delta_x^2},
\frac{4\log(6L)}{\Delta_h^2},\frac{16\log 6}{\Delta_x^2},
\frac{4\log 6}{\Delta_t^2}\right\}.
\end{equation}

Finally, if $\|\theta-\theta^{(0)}\|_F\le s_{\rm hid}$ then $\|\mathbf W_\ell\|_{\rm op}\le\|\mathbf W_\ell^{(0)}\|_{\rm op}+\|\mathbf W_\ell-\mathbf W_\ell^{(0)}\|_F\le R_{\rm hid}$.
\end{proof}

\begin{lemma}[Hidden feature norm preservation]
\label{lem:e1-hidden-features}For every $p$ and for all $0\leq\ell\leq L$, we have that 
\begin{align*}
 \Pr\left[e^{-1/4}H_p^2\le\|q_{p,\ell}^{(0)}\|_2^2
           \le e^{1/4}H_p^2\right] \geq 1-2nNL e^{-\frac{m}{17408L^2}},
\end{align*}and we denote this event by $\mathcal E_{\rm feat}$.
\end{lemma}
\begin{proof}
Let $\varepsilon=\frac{1}{8L}$. For a nonzero predecessor, define
$R_{p,\ell}=\|q_{p,\ell}^{(0)}\|_2^2/
\|q_{p,\ell-1}^{(0)}\|_2^2$.
Conditional on $\mathcal F_{\ell-1}$, this ratio is an average of $m$ independent copies of $2Z_+^2$. So, by
Lemma~\ref{lem:e1-relu-concentration}, we have that
\begin{align*}
 \Pr\{|R_{p,\ell}-1|>\varepsilon\mid\mathcal F_{\ell-1}\}
 &\le2e^{-\frac{m\varepsilon^2}{272}}=2e^{-\frac{m}{17408L^2}}.
\end{align*}
Let $\mathcal H_{\ell-1}$ be the event that every ratio through
layer $\ell-1$ lies in $[1-\varepsilon,1+\varepsilon]$.
For an input with $H_p=0$, all subsequent features remain zero and the claimed norm bounds hold identically. Set each unused ratio equal to one after a zero feature. For inputs with $H_p>0$, all predecessors are nonzero until the first failed ratio. Integrating the
conditional estimate at the first failed layer gives
\begin{align*}
 \Pr[\text{some ratio fails}| \mathbf{W}_0]
 &\le\sum_{\ell=1}^L\sum_{p=1}^{nN}
   \mathbb E\left[\mathbf1_{\mathcal H_{\ell-1}}
    \Pr\{|R_{p,\ell}-1|>\varepsilon|\mathcal F_{\ell-1}\}
                     \,\middle|\,\mathbf{W}_0\right]\\
 &\le2nNLe^{-\frac{m}{17408L^2}}.
\end{align*}
On the complementary event, we have that
\begin{align*}
 \frac{\|q_{p,\ell}^{(0)}\|_2^2}{H_p^2}
 &=\prod_{a=1}^{\ell}R_{p,a}
 \in[(1-\varepsilon)^{\ell},(1+\varepsilon)^{\ell}],\end{align*} so $L\log(1-\varepsilon)\ge-2L\varepsilon=-1/4$ and $L\log(1+\varepsilon)\le L\varepsilon\le1/4$.\qedhere
\end{proof}

\begin{lemma}[Small margins at initialization]
\label{lem:e1-small-margins}
For $p\in[nN]$, $0\le\ell\le L$, and $u\ge0$, define
$s_{p,\ell}^{(0)}(u)=|\{k:|(r_{p,\ell}^{(0)})_k|\le u\}|$.
For $\Lambda\ge1$, there is an event $\mathcal E_{\rm sm}$
of failure probability at most $2nN(L+1)e^{-\Lambda}$ such that,
whenever $q_{p,\ell-1}^{(0)}\ne0$, simultaneously for all $u\ge0$, we have
\begin{align}
 s_{p,\ell}^{(0)}(u)
 \le\frac{8m^{3/2}u}{\sqrt\pi\,\|q_{p,\ell-1}^{(0)}\|_2}
                  +24\Lambda.
 \label{eq:e1-raw-margin}
\end{align}
On $\mathcal E_0\cap\mathcal E_{\rm feat}\cap
\mathcal E_{\rm sm}$, this implies, for every $p,\ell,u$,
$s_{p,\ell}^{(0)}(u)\le8m^{3/2}u/H_p+24\Lambda$.
\end{lemma}
\begin{proof}
Conditional on $\mathcal F_{\ell-1}$ the coordinates of $r_{p,\ell}^{(0)}$ are independent $N(0,\sigma_{p,\ell}^2)$ with $\sigma_{p,\ell}^2=2\|q_{p,\ell-1}^{(0)}\|^2/m$, so their absolute values have distribution function $F_{p,\ell}(u)\le\sqrt{2/\pi}\,u/\sigma_{p,\ell}=\sqrt{m/\pi}\,u/\|q_{p,\ell-1}^{(0)}\|$. Lemma~\ref{lemma: empirical small ball bound} holds uniformly over thresholds. Let $\mathcal B_{p,\ell}$ be its failure event at $(p,\ell)$, taken empty when the predecessor is zero. Then
\begin{align*}
\Pr[\mathcal E_{\rm sm}^c]\le\sum_{p=1}^{nN}\sum_{\ell=0}^L\mathbb E\big[\mathbf 1_{\{q_{p,\ell-1}^{(0)}\ne0\}}\Pr(\mathcal B_{p,\ell}\mid\mathcal F_{\ell-1})\big]\le2nN(L+1)e^{-\Lambda},
\end{align*}
which proves~\eqref{eq:e1-raw-margin}. On $\mathcal E_{\rm feat}$ the denominator is at least $e^{-1/8}H_p$ for $\ell\ge1$, and at $\ell=0$ it is $\|\bar X_p\|\ge\sqrt{2/3}\,H_p$. Both $8e^{1/8}/\sqrt\pi$ and $8\sqrt{3/(2\pi)}$ are at most $8$.
\end{proof}

\begin{lemma}[Gate balance at initialization]
\label{lem:e1-gate-balance} Suppose $q_{p,\ell-1}^{(0)}\ne0$. Then, for all $0\leq\ell\leq L$, we have
\begin{align*}
 \Pr\left[\frac m4\le|\{k:(r_{p,\ell}^{(0)})_k>0\}|\le\frac{3m}4\right]\geq 1-2nN(L+1)e^{-\frac{m}{8}}
\end{align*}and we denote this event by $\mathcal E_{\rm gate}$.
Moreover, on $\mathcal E_0\cap\mathcal E_{\rm feat}\cap
\mathcal E_{\rm gate}$,
it holds for every input and layer.
\end{lemma}
\begin{proof}
Conditional on $\mathcal F_{\ell-1}$ the active-gate count $A_{p,\ell}$ is $\operatorname{Bin}(m,1/2)$, so Hoeffding's inequality gives $\Pr[|A_{p,\ell}-m/2|>m/4\mid\mathcal F_{\ell-1}]\le2e^{-m/8}$. Summing over the $nN(L+1)$ pairs with nonzero predecessor, as in Lemma~\ref{lem:e1-small-margins}, proves the bound. On $\mathcal E_0\cap\mathcal E_{\rm feat}$ no predecessor vanishes.
\end{proof}

\begin{lemma}[Gaussian row bounds for independent test vectors]
\label{lem:e1-finite-row-bound}
For each $\ell\in[L]$, let $\mathcal Z_\ell=\{z_{\ell,a}:a\in\mathcal A_\ell\}$
be a finite set of random vectors independent of $\mathbf{W}_\ell^{(0)}$.
Set $S=\sum_\ell|\mathcal A_\ell|\ge1$ and
$\Lambda_{\rm row}=\log(2mS/\eta)$. Then, with probability at least $1-\eta$, we have that for all $\ell\in[L]$ and $a\in\mathcal A_\ell$,
\begin{align*}
 \|\mathbf{W}_\ell^{(0)}z_{\ell,a}\|_\infty
 &\le2\sqrt{\Lambda_{\rm row}/m}\,\|z_{\ell,a}\|_2
\end{align*}
On this event, for every $\mathbf{E}_\ell$ with
$\|\mathbf{E}_\ell\|_{2,\infty}:=\max_k\|e_k^\top \mathbf{E}_\ell\|_2
\le R_{\rm row}/\sqrt m$, we have that
\begin{align*}
 \|(\mathbf{W}_\ell^{(0)}+\mathbf{E}_\ell)z_{\ell,a}\|_\infty
 &\le\frac{2\sqrt{\Lambda_{\rm row}}+R_{\rm row}}{\sqrt m}
                  \|z_{\ell,a}\|_2.
\end{align*}
\end{lemma}
\begin{proof}
Conditional on $z_{\ell,a}\ne0$, each coordinate $e_k^\top\mathbf W_\ell^{(0)}z_{\ell,a}$ is $N(0,2\|z_{\ell,a}\|^2/m)$, so it exceeds $2\sqrt{\Lambda_{\rm row}/m}\,\|z_{\ell,a}\|$ with probability $\Pr\{|Z|>\sqrt{2\Lambda_{\rm row}}\}\le2e^{-\Lambda_{\rm row}}$. A union bound over the $mS$ triples $(\ell,a,k)$ gives failure at most $\eta$. On the complement,
\begin{align*}
\|(\mathbf W_\ell^{(0)}+\mathbf E_\ell)z_{\ell,a}\|_\infty
&\le\|\mathbf W_\ell^{(0)}z_{\ell,a}\|_\infty+\|\mathbf E_\ell\|_{2,\infty}\|z_{\ell,a}\|_2
\le\frac{2\sqrt{\Lambda_{\rm row}}+R_{\rm row}}{\sqrt m}\|z_{\ell,a}\|_2.\qedhere
\end{align*}
\end{proof}

\begin{lemma}[Output normalization and effective output width]
\label{lem:e1-output-normalization}
Let $\mathbf{G}\in\mathbb R^{d\times m}$ have independent
$\mathcal N(0,1/d)$ entries, and suppose $m\ge d$. Define $m_{\rm eff}=m/\|\mathbf G\|_{\rm op}^2$. For $\eta\in(0,1)$, if
$m\ge\max\{d,2\log \frac2\eta, \frac{16}d \log \frac2\eta\}$, then we have that with probability at least $1-\eta$,
\begin{align*}
 \sqrt{\frac m{2d}}\le\|\mathbf{G}\|_{\rm op}\le3\sqrt{\frac md},
\end{align*} and $\frac d9\le m_{\rm eff} \le2d$. Finally, the column directions of $\mathbf{G}$ are i.i.d. uniform on  $\mathbb S^{d-1}$, independent of their own column norms and hidden-layer initialization. We denote this event by $\mathcal E_{G}$.
\end{lemma}
\begin{proof}
Let $\mathbf M=\sqrt d\,\mathbf G$, a standard Gaussian matrix. The operator-norm bound with $t=\sqrt m$ and $m\ge d$, and the chi-square lower tail for $\|\mathbf M\|_F^2\sim\chi^2_{dm}$ together with $\|\mathbf G\|_{\rm op}\ge\|\mathbf G\|_F/\sqrt d$, give
\begin{align*}
\Pr\{\|\mathbf G\|_{\rm op}>3\sqrt{m/d}\}&\le\Pr\{\|\mathbf M\|_{\rm op}>\sqrt d+2\sqrt m\}\le e^{-m/2},\\
\Pr\{\|\mathbf G\|_{\rm op}<\sqrt{m/(2d)}\}&\le\Pr\{\chi^2_{dm}<dm/2\}\le e^{-dm/16}.
\end{align*}
Each term is at most $\eta/2$ under the stated width, and $\|\mathbf G\|_{\rm op}^2\in[m/(2d),9m/d]$ gives $m_{\rm eff}\in[d/9,2d]$. In polar coordinates a raw column has density proportional to $e^{-d\varrho^2/2}\varrho^{d-1}\,\mathrm{d}\varrho\,\mathrm{d}\sigma(u)$, so its direction is uniform and independent of its length. Independence across columns follows from the product law, and spectral acceptance does not involve $\mathbf G$.
\end{proof}

\begin{lemma}[Initialized predictions]
\label{lem:e1-initialized-predictions}
Set $\kappa_\eta=1+\sqrt{2\log(nN/\eta)/d}$. Conditional on all
input and hidden weights, an event $\mathcal E_{\rm pred}$ of
probability at least $1-\eta$ satisfies
$\|\mathbf{G}q_{p,L}^{(0)}\|_2\le\kappa_\eta\|q_{p,L}^{(0)}\|_2$
for every $p$. On its intersection with $\mathcal E_G$, whenever
$\|q_{p,L}^{(0)}\|_2\le C_{\rm feat}\sqrt d$ for all $p$ and
$m\ge2C_{\rm feat}^2 a_{\rm out}^2d\kappa_\eta^2$, we have
$\|v_{\theta^{(0)}}(\bar{X}_p)\|_2\le\sqrt d$ for every $p$.
Consequently $\mathcal L(\theta^{(0)})\le16d$ on
$\mathcal E_{\rm data}^{\rm norm}$. On
$\mathcal E_{\rm data}^{\rm norm}\cap\mathcal E_0\cap
\mathcal E_{\rm feat}$ one may use $C_{\rm feat}=4$.
\end{lemma}
\begin{proof}
Conditional on $\mathcal F_L$, the vector $\mathbf Gq_{p,L}^{(0)}$ has law $(\|q_{p,L}^{(0)}\|/\sqrt d)Z$ with $Z\sim N(0,I_d)$, and $\Pr\{\|Z\|>\sqrt d+\sqrt{2\log(nN/\eta)}\}\le\eta/(nN)$. A union bound over $p$ gives $\mathcal E_{\rm pred}$. On $\mathcal E_G\cap\mathcal E_{\rm pred}$ and $\mathcal E^{\rm norm}_{\rm data}$,
\begin{align*}
\|v_{\theta^{(0)}}(\bar X_p)\|&=\frac{a_{\rm out}}{\|\mathbf G\|_{\rm op}}\|\mathbf Gq_{p,L}^{(0)}\|\le a_{\rm out}\sqrt{2d/m}\,\kappa_\eta C_{\rm feat}\sqrt d\le\sqrt d,\\
\mathcal L(\theta^{(0)})&=\frac1{nN}\sum_{p}\|v_{\theta^{(0)}}(\bar X_p)-U_p\|^2\le(\sqrt d+3\sqrt d)^2=16d.
\end{align*}
On the feature events $\|q_{p,L}^{(0)}\|^2\le e^{1/4}(3/2)(5d)<16d$, so $C_{\rm feat}=4$ suffices.
\end{proof}

\begin{corollary}[Joint initialization event]
\label{corollary: joint initialization}
Fix data in $\mathcal E_{\rm data}^{\rm norm}$ and
$\eta\in(0,1/4)$, and set $Q=nN(L+1)$ and
$\Lambda_{\rm aux}=\log(8Q/\eta)$. Suppose $m\ge17408(L+1)^2\Lambda_{\rm aux}$. There is a raw event $\mathcal E_{\rm aux}$ of failure probability
at most $\eta$ which implies simultaneously
$\mathcal E_0$, $\mathcal E_{\rm feat}$,
$\mathcal E_{\rm sm}$, and
$\mathcal E_{\rm gate}$, with
$\Lambda=\Lambda_{\rm aux}$ in the margin bound.
Assume in addition~\eqref{eq:e1-acceptance-width}, the width condition of
Lemma~\ref{lem:e1-output-normalization}, and
$m\ge32a_{\rm out}^2d\kappa_\eta^2$. Then
\begin{align*}
 \mathcal E_{\rm init}
 :=\mathcal E_{\rm acc}\cap\mathcal E_{\rm aux}
              \cap\mathcal E_G\cap\mathcal E_{\rm pred}
\end{align*}
has raw probability at least $p_{\rm acc}-3\eta$, and under accepted
initialization has probability at least
$1-3\eta/p_{\rm acc}\ge1-6\eta$.
All the norm, margin, gate, spectral-slack, and output bounds above
hold simultaneously on this event, including
$\mathcal L(\theta^{(0)})\le16d$.
\end{corollary}
\begin{proof}
Let $\varepsilon=1/[8(L+1)]$. Apply
Lemma~\ref{lem:e1-relu-concentration} to each layerwise norm ratio
$R_{p,\ell}$ for $0\le\ell\le L$.
As in Lemma~\ref{lem:e1-hidden-features}, the event that all earlier
ratios are good implies that the predecessor is nonzero. Thus the
first-failure calculation is valid conditionally at each layer and gives
\begin{align*}
 \Pr\{\exists p,\ell:\ |R_{p,\ell}-1|>\varepsilon\}
 &\le\sum_{p=1}^{nN}\sum_{\ell=0}^L
        2\exp[-m\varepsilon^2/272]\\
 &=2Q\exp[-m/(17408(L+1)^2)]
 \le2Qe^{-\Lambda_{\rm aux}}=\eta/4,\end{align*} as well as\begin{align*}
 \Pr\{(\mathcal E_{\rm sm})^c\}
 &\le2Qe^{-\Lambda_{\rm aux}}=\eta/4,\\
 \Pr\{(\mathcal E_{\rm gate})^c\}
 &\le2Qe^{-m/8}\le2Qe^{-\Lambda_{\rm aux}}=\eta/4.
\end{align*}
Multiplying ratios as in Lemma~\ref{lem:e1-hidden-features}, the good-ratio event implies $\mathcal E_0$ and $\mathcal E_{\rm feat}$. Let $\mathcal E_{\rm aux}$ be its intersection with $\mathcal E_{\rm sm}$ and $\mathcal E_{\rm gate}$, so $\Pr(\mathcal E_{\rm aux}^c)\le3\eta/4$. Under the raw law, we have
\begin{align*}
\Pr\{\mathcal E_{\rm acc}\setminus\mathcal E_{\rm init}\}
&\le\Pr(\mathcal E_{\rm aux}^c)+\Pr(\mathcal E_G^c)+\Pr(\mathcal E_{\rm pred}^c)\le3\eta,\\
\Pr(\mathcal E_{\rm init}^c\mid\mathcal E_{\rm acc})&\le3\eta/p_{\rm acc}\le6\eta.
\end{align*}
The loss bound is Lemma~\ref{lem:e1-initialized-predictions} with $C_{\rm feat}=4$.
\end{proof}

\begin{remark}[Consequences of initialization]
\label{remark: consequences of initialization}
On the event of Corollary~\ref{corollary: joint initialization},
all $p\in[nN]$ and $0\le\ell\le L$ satisfy the joint initialization events that
\begin{itemize} 
\item $\tfrac12c_z^2d\le H_p^2\le\tfrac32 C_z^2d$ and $e^{-1/4}H_p^2\le\|q_{p,\ell}^{(0)}\|_2^2\le e^{1/4}H_p^2$ \item $\max_{\ell\in[L]}\|\mathbf{W}_\ell^{(0)}\|_{\rm op}\le R_{\rm hid}-s_{\rm hid}$,
\item $s_{p,\ell}^{(0)}(u)\le8m^{3/2}u/H_p+24\Lambda_{\rm aux}$,
\item $\tfrac14m \le|\{k:(r_{p,\ell}^{(0)})_k>0\}|\le\tfrac34m$,
\item $\|\mathbf{W}_{L+1}\|_{\rm op}=a_{\rm out}=cR_{\rm hid}^{-L}$,
\item $d/9\le m_{\rm eff}\le2d$ and $\mathcal L(\theta^{(0)})\le16d$.
\end{itemize}
In particular, for $\bar H_2^2=(nN)^{-1}\sum_pH_p^2$,
$\tfrac12c_z^2d\le\bar H_2^2\le\tfrac32C_z^2d$.
\end{remark}

\subsubsection{High-Dimensional Probability Lemmas}

\begin{lemma}[Concentration of a Gaussian ReLU norm]
\label{lem:e1-relu-concentration}
For independent $Z_1,\ldots,Z_m\sim\mathcal N(0,1)$ and
$0<\varepsilon\le1$,
\begin{align*}
 \Pr\left[\left|\frac1m\sum_{k=1}^m2(Z_k)_+^2-1\right|>\varepsilon\right]
 \le2\exp\left(-\frac{m\varepsilon^2}{272}\right).
\end{align*}
\end{lemma}
\begin{proof}
Let $Y=2Z_+^2$. By Gaussian symmetry and even moments, we have that $
 \mathbb EY=1$, and for $k\geq 2$, $\mathbb EY^k
 =2^{k-1}\mathbb EZ^{2k}
 =\frac{(2k)!}{2\,k!}\le\frac{4^kk!}{2}$, and finally $ \mathbb E|Y-1|^k
 \le2^{k-1}(\mathbb EY^k+1)\le8^kk!$.
 
For $|\lambda|<1/8$, centering removes the linear term in the
exponential series, so
\begin{align*}
 \mathbb E e^{\lambda(Y-1)}
 &\le1+\sum_{k=2}^\infty
              \frac{|\lambda|^k\mathbb E|Y-1|^k}{k!}\\
 &\le1+\sum_{k=2}^\infty(8|\lambda|)^k
 =1+\frac{64\lambda^2}{1-8|\lambda|}
 \le\exp\!\left(\frac{64\lambda^2}{1-8|\lambda|}\right).
\end{align*}
For either sign $\epsilon_0\in\{-1,1\}$ choose
$\lambda=\varepsilon/(128+8\varepsilon)\in(0,1/8)$. Independence
and exponential Markov's inequality imply
\begin{align*}
 \Pr\!\left\{\epsilon_0\sum_{k=1}^m(Y_k-1)>m\varepsilon\right\}
 &\le\exp\!\left[-m\lambda\varepsilon
                       +\frac{64m\lambda^2}{1-8\lambda}\right]\\
 &=\exp[-m\varepsilon^2/(256+16\varepsilon)]
 \le\exp[-m\varepsilon^2/272].
\end{align*}
Adding the upper- and lower-tail probabilities proves the result.
\end{proof}

\begin{lemma}
    [Empirical small-ball bound] \label{lemma: empirical small ball bound} Let $Z_1,\dots,Z_m$ be i.i.d. non-negative random variables with continuous CDF $F$. Define $N(u) = |\{k: Z_k\leq u\}|$. Then, for every $\Lambda \geq 1$, with probability at least $1 - 2e^{-\Lambda}$, we have that $N(u) \leq 8m F(u) + 24\Lambda$, for all $u\geq 0$.
\end{lemma}
\begin{proof}
If the bound fails at some $u$, then $k=N(u)>24\Lambda$ and $F(u)<k/(8m)$. With $v_k=F^{-1}(k/(8m))$, continuity gives $u<v_k$, so at least $k$ of the $Z_r$ are at most $v_k$. The count $|\{r:Z_r\le v_k\}|$ is $\operatorname{Bin}(m,k/(8m))$, with mean $k/8$. A union bound over $k$ gives failure probability at most
\begin{align*}
\sum_{k\ge24\Lambda}\Pr\Big[\operatorname{Bin}\Big(m,\frac k{8m}\Big)\ge k\Big]\le\sum_{k\ge24\Lambda}\Big(\frac e8\Big)^k\le2e^{-\Lambda}.\qedhere
\end{align*}
\end{proof}

\subsubsection{Frozen First-Layer Feature Geometry}
\begin{lemma}[Gaussian directions and ReLU covariances]
\label{lem:e1-gaussian-angle}
Let $g\sim\mathcal N(0,\mathbf{I}_D)$ with $D\ge2$ and let $u,v$ be unit
vectors with $\theta=\arccos\langle u,v\rangle\in[0,\pi]$.
The direction $g/\|g\|$ is uniform on $\mathbb S^{D-1}$ and
independent of $\|g\|$. Moreover,
\begin{align*}
 \Pr\{g^\top u>0,\ g^\top v>0\}
 &=\frac{\pi-\theta}{2\pi}
 \end{align*} and \begin{align*}
 2\mathbb E[\sigma(g^\top u)\sigma(g^\top v)]
 &=\frac{\sin\theta+(\pi-\theta)\cos\theta}{\pi}.
\end{align*}
For a fixed unit $\xi$ and a uniform $V\in\mathbb S^{D-1}$,
$\Pr\{\angle(\xi,V)\ge3\pi/4\}\le2^{-(D-1)/2}$.
\end{lemma}
\begin{proof}
The Gaussian density in polar coordinates factors as
$c_D e^{-r^2/2}r^{D-1}\,\mathrm{d}r\,\mathrm{d}\sigma(\omega)$, proving the
radial-direction assertions. Rotate coordinates so that
$u=e_1$ and $v=(\cos\theta)e_1+(\sin\theta)e_2$.
In the first two coordinates write
$(g_1,g_2)=R_2(\cos\phi,\sin\phi)$, where $\phi$ is uniform on
$[0,2\pi)$, independent of $R_2$, and $\mathbb E R_2^2=2$.
The two positive half-circles intersect on an interval of length
$\pi-\theta$, which can be represented as
$[\theta-\pi/2,\pi/2]$. Therefore
\begin{align*}
 \Pr\{g^\top u>0,g^\top v>0\}
 &=\frac1{2\pi}\int_{\theta-\pi/2}^{\pi/2}\mathrm{d}\phi
 =\frac{\pi-\theta}{2\pi},\\
 2\mathbb E[\sigma(g^\top u)\sigma(g^\top v)]
 &=\frac2\pi\int_{\theta-\pi/2}^{\pi/2}
                 \cos\phi\cos(\phi-\theta)\,\mathrm{d}\phi\\
 &=\frac1\pi\int_{\theta-\pi/2}^{\pi/2}
                 [\cos\theta+\cos(2\phi-\theta)]\,\mathrm{d}\phi\\
 &=\frac{(\pi-\theta)\cos\theta+\sin\theta}{\pi}.
\end{align*}
For the cap estimate rotate $\xi$ to $e_1$ and let
$S=\sum_{r=2}^Dg_r^2$. The event in question is
$\{g_1\le-\sqrt S\}$, and $g_1$ is independent of $S$. Thus, we have that
\begin{align*}
 \Pr\{\angle(\xi,V)\ge3\pi/4\}
 &=\mathbb E[\Pr\{g_1\le-\sqrt S\mid S\}]\\
 &\le\mathbb E e^{-S/2}
 =\prod_{r=2}^D\mathbb E e^{-g_r^2/2}
 =2^{-(D-1)/2},
\end{align*}
which completes the proof.\qedhere
\end{proof}

The gradient lower bound in Section~\ref{subsection: gradient lower bound} uses a quantitative lower frame for the frozen first-layer features, which we now prove for one Gaussian ReLU layer with separated inputs.

\begin{lemma}[A coefficient tail of the Gaussian ReLU covariance]
\label{lem:fig-forward-tail}
Let
\begin{align*}
 f(c)=\frac{\sqrt{1-c^2}+(\pi-\arccos c)c}{\pi}
      =\sum_{r\ge0}a_rc^r.
\end{align*}
Its coefficients are nonnegative, sum to one, and, for every
integer $k\ge1$,
\begin{align*}
 T_k:=\sum_{r>k}a_r\ge\frac1{12\pi(k+1)^{3/2}}.
\end{align*}
\end{lemma}

\begin{proof}
The expansion of $f'(c)=1/2+\arcsin(c)/\pi$ gives
$a_0=1/\pi$, $a_1=1/2$, and
\begin{align*}
 a_{2s}=\frac{\binom{2s-2}{s-1}}
                  {\pi4^{s-1}(2s)(2s-1)},\qquad s\ge1,
\end{align*}
with all other positive-degree coefficients zero.
The central-binomial bound
$\binom{2s-2}{s-1}/4^{s-1}\ge1/(2\sqrt s)$ holds also at $s=1$.
Therefore $a_{2s}\ge1/(8\pi s^{5/2})$.
In particular,
\begin{align*}
 T_k\ge\sum_{s=k+1}^\infty a_{2s}
 \ge\frac1{8\pi}\int_{k+1}^\infty x^{-5/2}\,\mathrm{d}x
 =\frac1{12\pi(k+1)^{3/2}}.
\end{align*}
Nonnegativity and the identity $f(1)=1$ prove the remaining claims.
\end{proof}

\begin{lemma}[A finite first-layer feature lower frame]
\label{lem:fig-first-layer-frame}
Let nonzero fixed inputs $\bar{X}_1,\ldots,\bar{X}_{nN}$ satisfy
\begin{align*}
 c_z\sqrt d\le\|\bar{X}_p\|\le C_z\sqrt d,\qquad
 |\langle u_p,u_q\rangle|\le\varrho<1\quad(p\ne q),
 \qquad u_p=\bar{X}_p/\|\bar{X}_p\|.
\end{align*}
Let $\eta\in(0,1)$. Choose $k\ge1$ such that
$\varrho^{k+1}\le1/(2nN)$ and set
\begin{align*}
 \kappa=\frac{c_z^2}{48\pi(k+1)^{3/2}},\qquad
 \epsilon=\frac\kappa{nNC_z^2},\qquad
 s=\log\frac{2(nN)^2}\eta.
\end{align*}
Let $g_1,\ldots,g_m$ be independent standard Gaussian rows and
$q_p=\sqrt{2/m}(\sigma(g_r^\top \bar{X}_p))_{r=1}^m$.
If $m\ge(128/\epsilon)^2s$,
then, with probability at least $1-\eta$, the matrix
$\mathbf{Q}=[q_1\ \cdots\ q_{nN}]$ satisfies
\begin{align*}
 \mathbf{Q}^\top \mathbf{Q}\succeq\kappa d \mathbf{I}_{nN},
 \qquad c_z^2d/2\le\|q_p\|^2\le C_qd\quad\text{for all }p,
 \qquad C_q:=2C_z^2.
\end{align*}
\end{lemma}

\begin{proof}
For a unit input $u$ consider the Hilbert-space feature
$\Psi_k(u)=\bigoplus_{r>k}\sqrt{a_r}\,u^{\otimes r}$.
Its squared norm is $T_k$, and its off-diagonal inner products
have absolute value at most $T_k\varrho^{k+1}$.
For arbitrary real $c_p$, the inequality
$\sum_{p\ne q}|c_pc_q|\le(nN-1)\sum_pc_p^2$ gives
\begin{align*}
 \left\|\sum_pc_p\Psi_k(u_p)\right\|^2
 \ge T_k[1-(nN-1)\varrho^{k+1}]\sum_pc_p^2
 \ge\frac{T_k}2\sum_pc_p^2.
\end{align*}
Adding the orthogonal degrees at most $k$ cannot reduce this norm.
Consequently the population feature Gram matrix
$\mathbf{K}_{pq}=\|\bar{X}_p\|\|\bar{X}_q\|f(\langle u_p,u_q\rangle)$ satisfies
\begin{align}
 \mathbf{K}\succeq\frac{c_z^2d}{24\pi(k+1)^{3/2}}\mathbf{I}_{nN}
       =2\kappa d \mathbf{I}_{nN}.
 \label{eq:fig-population-frame}
\end{align}

For unit $u,v$ and standard Gaussian $g$, the variable $Y=2\sigma(g^\top u)\sigma(g^\top v)$ satisfies $\mathbb E|Y-\mathbb EY|^r\le r!(8e)^r$, and \eqref{eq:iso-scalar-bernstein} of Lemma~\ref{lem:e6-scalar-concentration} gives
\begin{align*}
\Pr\Big\{\Big|m^{-1}\sum_{a=1}^mY_a-\mathbb EY\Big|>16e\big[\sqrt{s/m}+s/m\big]\Big\}\le2e^{-s}.
\end{align*}
The choices above have $\epsilon\le1$ and $m\ge s$.
Thus the deviation threshold is at most $128\sqrt{s/m}\le\epsilon$.
For $\boldsymbol{\Delta}=\mathbf{Q}^\top \mathbf{Q}-\mathbf{K}$, the calculation applies to every
normalized pair $(u_p,u_q)$. Consequently,
\begin{align*}
 \Pr\{\exists p,q:\ |\boldsymbol{\Delta}_{pq}|>C_z^2d\epsilon\}
 &\le\sum_{p=1}^{nN}\sum_{q=1}^{nN}2e^{-s}=2(nN)^2e^{-s}=\eta,
 \end{align*} Moreover,
 \begin{align*}\|\boldsymbol{\Delta}\|_{\rm op}
 &\le\|\boldsymbol{\Delta}\|_F
 \le \sqrt{\sum_{p,q}(C_z^2d\epsilon)^2}
 =nNC_z^2d\epsilon=\kappa d,
 \end{align*} and for all $x\in \mathbb R^{nN}$, we have 
 \begin{align*}
 x^\top \mathbf{Q}^\top \mathbf{Q}x
 &\ge x^\top \mathbf{K}x-\|\boldsymbol{\Delta}\|_{\rm op}\|x\|^2
 \ge\kappa d\|x\|^2.
\end{align*}
Combine this with \eqref{eq:fig-population-frame}.
For the diagonal entries, the same normalized estimate gives
$(1-\epsilon)\|\bar{X}_p\|^2\le\|q_p\|^2\le(1+\epsilon)\|\bar{X}_p\|^2$. Since $\epsilon\le1/2$,
these inequalities give both asserted norm bounds.
\end{proof}

On the data event of Lemma~\ref{lem:isa-geometry} one may take $k=k_*\ge g^{-1}\log(2nN)$ as in Theorem~\ref{theorem: learning error}, so $\kappa^{-1/2}$ is of order $(k+1)^{3/4}$ for fixed norm constants.

\subsection{Perturbation Lemmas}
\label{subsection: perturbation lemmas}

The input layer $\mathbf{W}_0$ and output layer $\mathbf{W}_{L+1}$ remain fixed. For two hidden
parameter tuples $\theta,\theta'$, write $\Delta \mathbf{W}_\ell=\mathbf{W}_\ell'-\mathbf{W}_\ell$
and $\Delta=\theta'-\theta$. We recall the elementary ReLU identities
below and then prove the Gaussian product estimates needed for a
neighborhood whose radius does not decrease with width.

\begin{lemma}[ReLU secant representation]
\label{lem:e2-relu-secant}
For $r,r'\in\mathbb R^m$, let
$\mathbf{D}(r)=\operatorname{diag}(\mathbf 1\{r_k>0\})$.
There is a diagonal matrix $\mathbf{E}(r,r')$ such that $\|\mathbf{E}(r,r')\|_{\rm op}\le1$, and
\begin{align*}
 \sigma(r')-\sigma(r)&=[\mathbf{D}(r)+\mathbf{E}(r,r')](r'-r),\\ \operatorname{supp}\mathbf{E}(r,r')
 &\subseteq\{k:\mathbf1\{r_k>0\}\ne\mathbf1\{r_k'>0\}\}.
\end{align*}
\end{lemma}
\begin{proof}
Set $s_k=[\sigma(r_k')-\sigma(r_k)]/(r_k'-r_k)$ if $r_k'\ne r_k$ and $s_k=\mathbf 1\{r_k>0\}$ otherwise, and $\mathbf E_{kk}=s_k-\mathbf 1\{r_k>0\}$. Since ReLU is monotone and $1$-Lipschitz, $0\le s_k\le1$, so $|\mathbf E_{kk}|\le1$. If the two gates agree then $s_k=\mathbf 1\{r_k>0\}$ and $\mathbf E_{kk}=0$.
\end{proof}

\begin{lemma}[Gate-stability bound]
\label{lemma: gate stability bound}
Let $\mathbf{D}=\mathbf{D}(r)$, $\mathbf{D}'=\mathbf{D}(r')$, and suppose $r'-r=a+b$ with
$\|a\|_2\le A$ and $\|b\|_\infty\le B$.
Let $s_r(u)=|\{k:|r_k|\le u\}|$. For $\tau>0$ with
$\tau\ge2B$,
\begin{align*}
 \|(\mathbf{D}'-\mathbf{D})r'\|_2
 &\le4\tau\sqrt{s_r(2\tau)}+4A.
\end{align*}
\end{lemma}
\begin{proof}
Write $F=\{k:\mathbf{D}_{kk}'\ne \mathbf{D}_{kk}\}$. A changed gate satisfies
$|r_k'|\le|r_k'-r_k|$ and $|r_k|\le|r_k'-r_k|$.
For $S=\{k:|r_k|\le2\tau\}$, these facts give
\begin{align*}
 k\in F\setminus S
 &\Longrightarrow |a_k|
 \ge|r_k'-r_k|-|b_k|
 >2\tau-B\ge3\tau/2,\\
 F&\subseteq S\cup\{k:|a_k|>\tau\}.
\end{align*}
Set $G=F\cap S\cap\{|a_k|\le\tau\}$ and $H=F\setminus G$.
Then $|G|\le s_r(2\tau)$ and $H\subseteq\{|a_k|>\tau\}$, so
\begin{align*}
 k\in G&\Longrightarrow |r_k'|
 \le|r_k|+|a_k|+|b_k|\le2\tau+\tau+\tau/2\le4\tau,\\
 k\in H&\Longrightarrow |r_k'|
 \le|a_k|+B\le|a_k|+\tau/2\le\tfrac32|a_k|,\\
 \|(\mathbf{D}'-\mathbf{D})r'\|_2
 &=\|r_F'\|_2
 \le\|r_G'\|_2+\|r_H'\|_2\\
 &\le4\tau\sqrt{s_r(2\tau)}+\tfrac32\|a_H\|_2
 \le4\tau\sqrt{s_r(2\tau)}+4A,
\end{align*}
which completes the proof.\end{proof}

\begin{lemma}[Small-margin transfer]
\label{lemma: robust small-margin transfer}
Suppose $r-r^{(0)}=a+b$, $\|a\|_2\le A$, $\|b\|_\infty\le B$,
and $s_{r^{(0)}}(u)\le C m^{3/2}u/H+C\Lambda$ for all $u\ge0$.
For every $u\ge0$ and $\tau>0$,
\begin{align*}
 s_r(u)&\le C\left[\frac{m^{3/2}(u+B+\tau)}H+\Lambda\right]
                  +\frac{A^2}{\tau^2},\\
 s_r(u)&\le C'\left[\frac{m^{3/2}(u+B)}H
                  +m(A/H)^{2/3}+\Lambda\right].
\end{align*}
\end{lemma}
\begin{proof}
The coordinatewise triangle inequality and deterministic counting give
\begin{align*}
 |r_k|\le u,\quad |a_k|\le\tau
 &\Longrightarrow |r_k^{(0)}|
 \le|r_k|+|a_k|+|b_k|\le u+\tau+B,\\
 s_r(u)&\le s_{r^{(0)}}(u+B+\tau)
                         +|\{k:|a_k|>\tau\}|\\
 &\le C\left[\frac{m^{3/2}(u+B+\tau)}H+\Lambda\right]
          +\frac1{\tau^2}\sum_{k:|a_k|>\tau}a_k^2\\
 &\le C\left[\frac{m^{3/2}(u+B+\tau)}H+\Lambda\right]
                  +\frac{A^2}{\tau^2}.
\end{align*}
If $A>0$, choose $\tau=(A^2H/m^{3/2})^{1/3}$. Then
\begin{align*}
 \frac{m^{3/2}\tau}H
 &=m(A/H)^{2/3},
 \quad \frac{A^2}{\tau^2}=m(A/H)^{2/3}.
\end{align*}
If $A=0$, let $\tau\downarrow0$ in the first bound.
\end{proof}

\subsubsection{Initialized Gaussian Products}
\label{subsection:e2-initialized-products}
Condition on any $nN$ nonzero augmented inputs $\bar X_p$, not necessarily independent or separated, and let $u_p=\bar X_p/\|\bar X_p\|$. In this subsubsection and the perturbation arguments that follow, $q_{p,\ell}$ and $r_{p,\ell}$ are the features and preactivations at the unit inputs $u_p$, so $q_{p,-1}^{(0)}=u_p$. By positive homogeneity the features at $\bar X_p$ are $\|\bar X_p\|q_{p,\ell}$ with the same gates, and we restore the input norms when bounding the Jacobian. The gate is $\mathbf D(r)=\operatorname{diag}(\mathbf 1\{r_k>0\})$. All probabilities refer to the raw Gaussian law of Section~\ref{subsection: random initialization lemmas}, and spectral acceptance is imposed only after the joint event is formed. The perturbed parameters need not be spectrally feasible. Throughout, $L\ge1$, $m\ge2$, $\ell_m=\log(em)$, and $C,c>0$ are universal constants. This gives the forms of Lemmas~7.1, 7.3 and~7.4 of~\citet{allen2019convergence} that we use, including the zero-feature case and the ungated last layer of a product.

\textbf{One-layer norm ratios.}
Let $h\ne0$, let $y$ be arbitrary, and let
$w\sim\mathcal N(0,2\mathbf{I}/m)$. For every Borel set
$A\subseteq[0,\infty)$, symmetry under $w\mapsto-w$ gives
\begin{align*}
 &\Pr\{\langle w,h\rangle>0,\ \langle w,y\rangle^2\in A\}
 =\Pr\{\langle w,h\rangle<0,\ \langle w,y\rangle^2\in A\}
 \\
 &\hspace{30mm}=\tfrac12\Pr\{\langle w,y\rangle^2\in A\}.
\end{align*}
Thus the gate is independent of the squared test-vector projection, with no orthogonality between $h$ and $y$ required. For a matrix with
independent such rows and $y\ne0$, this proves
\begin{align}
 \label{eq:sc-ratio-law}
 \frac{\|\mathbf{D}(\mathbf{W}h)\mathbf{W}y\|_2^2}{\|y\|_2^2}
 \stackrel{\rm law}=Q:=\frac2m\sum_{r=1}^m\xi_r Z_r^2,\end{align} where
$\xi_r\sim\operatorname{Bernoulli}(1/2)$ and $Z_r\sim\mathcal N(0,1)$, and  where all $2m$ variables on the right are independent. If $h=0$,
the selected gate is zero and $\mathbf{D}(\mathbf{W}h)\mathbf{W}y=0$. We use this identity,
rather than~\eqref{eq:sc-ratio-law}, in that case.

Since $\mathbb E(2\xi Z^2)=1$ and
$\mathbb E(2\xi Z^2)^2=6$, we have $\mathbb EQ=1$ and
$\mathbb E(Q-1)^2=5/m$. Define
$f(t)=\log[(1+(1-4t)^{-1/2})/2]$. On $|t|\le1/8$,
$f(0)=0$, $f'(0)=1$, and $\sup|f''(t)|\le C_0$.
Then, for $|\lambda| \leq m/8$, we have
\begin{align*}
 \log\mathbb E e^{\lambda(Q-1)}
 &=-\lambda+m\log\left[\frac{1+(1-4\lambda/m)^{-1/2}}2\right]
 \\
 &=m\{f(\lambda/m)-\lambda/m\}
 \\
 &\le C_0\lambda^2/m.
\end{align*}
For $t>0$, applying Markov's inequality with each sign and
$|\lambda|=\min\{mt/(2C_0),m/8\}$ gives
\begin{align}
 \Pr(|Q-1|>t)\le2\exp(-c_0m\min\{t^2,t\}).
 \label{eq:sc-one-layer-tail}
\end{align}
All these calculations apply conditionally on preceding layers,
because their incoming forward and test vectors are then fixed.

\begin{lemma}[Feature-norm propagation]
\label{lem:sc-norm-propagation}
For $0<\epsilon\le1/2$ and $m\ge C(L+1)/\epsilon$, with probability
at least $1-CnN(L+1)\exp[-cm\epsilon^2/(L+1)]$,
$1-\epsilon\le\|q_{p,\ell}^{(0)}\|_2\le1+\epsilon$ for every
$p\in[nN]$ and $0\le\ell\le L$.
For $\eta\in(0,1)$, in particular, $m\ge C(L+1)\epsilon^{-2}
\log(enN(L+1)/\eta)$ makes the failure probability at most $\eta$.
\end{lemma}
\begin{proof}
Fix $p$ and write $D_*=L+1$. Until the first zero feature,
\eqref{eq:sc-ratio-law}, conditionally on preceding layers, gives
independent norm ratios with common law $Q$. After the first zero,
append independent auxiliary copies of $Q$. The product identity
holds since the first zero ratio annihilates later products: so, for $1\le k\le D_*$, we have
\begin{align}
 \|q_{p,k-1}^{(0)}\|_2^2=\prod_{j=0}^{k-1}Q_j,
 \label{eq:sc-feature-product-ratios}
\end{align}
and this coupling is for a single input. Now, set $X=Q-1$, $A=\{|X|\le1/2\}$, and
$\zeta=\mathbf1_A\log Q$, with value zero on $A^c$.
Using $|\log(1+x)-x|\le2x^2$ for $|x|\le1/2$, we have
\begin{align}
 |\mathbb E\zeta|
 &\le\mathbb E[|\log(1+X)-X|\mathbf1_A]
       +|\mathbb E[X\mathbf1_{A^c}]|
 \nonumber\\
 &\le2\mathbb EX^2+
       (\mathbb EX^2)^{1/2}\Pr(A^c)^{1/2}
 \le\frac{10}{m}+\sqrt{\frac{10}{m}}e^{-cm}\le C_1/m.
 \label{eq:sc-clipped-log-drift}
\end{align}
Moreover $|\zeta|\le\log2$ and $|\log(1+X)|\le2|X|$ on $A$,
so~\eqref{eq:sc-one-layer-tail} yields
$\Pr(|\zeta|>t)\le2e^{-cmt^2}$ for all $t\ge0$.
For an independent copy $\zeta'$, let $Y=\zeta-\zeta'$.
Then $Y$ is symmetric and
\begin{align*}
 \Pr(|Y|>t)&\le4e^{-cmt^2/4},
 &\mathbb E|Y|^{2r}
 &=\int_0^\infty 2r t^{2r-1}\Pr(|Y|>t)\,\mathrm{d}t
 \le4r!(C_2/m)^r.
\end{align*}
Jensen's inequality and the even-power series now give, for every
$\lambda\in\mathbb R$,
\begin{align}
 \mathbb E e^{\lambda(\zeta-\mathbb E\zeta)}
 &\le\mathbb E e^{\lambda Y}
 \le1+4\sum_{r\ge1}\frac{r!}{(2r)!}
                   (C_2\lambda^2/m)^r
 \nonumber\\
 &\le1+4(e^{C_2\lambda^2/m}-1)
 \le e^{4C_2\lambda^2/m}.
 \label{eq:sc-clipped-log-mgf}
\end{align}
Here $(2r)!\ge(r!)^2$, and
$1+4(e^u-1)\le e^{4u}$ for $u\ge0$.

Let $S_k=\sum_{j<k}(\zeta_j-\mathbb E\zeta)$.
For each $\lambda>0$, the conditional version of
\eqref{eq:sc-clipped-log-mgf} makes
$\exp(\lambda S_k-4C_2k\lambda^2/m)$ a nonnegative
supermartingale with initial value one. Its maximal inequality gives
\begin{align}
 \Pr\{\max_{k\le D_*}S_k\ge t\}
 &\le\exp(-\lambda t+4C_2D_*\lambda^2/m),
 \nonumber\\
 \Pr\{\max_{k\le D_*}|S_k|\ge t\}
 &\le2\exp[-mt^2/(16C_2D_*)],
 \label{eq:sc-max-log-concentration}
\end{align}
where the second line uses both signs and $\lambda=mt/(8C_2D_*)$.
Choose $m\ge2C_1D_*/\epsilon$ and $t=\epsilon/2$.
Outside the truncation event and the event in
\eqref{eq:sc-max-log-concentration}, equations
\eqref{eq:sc-feature-product-ratios} and
\eqref{eq:sc-clipped-log-drift} imply
\begin{align*}
 \max_{1\le k\le D_*}
 \left|\log\|q_{p,k-1}^{(0)}\|_2^2\right|
 \le\max_{k\le D_*}|S_k|+D_*|\mathbb E\zeta|
 \le\epsilon.
\end{align*}
Since $1-\epsilon\le e^{-\epsilon/2}\le e^{\epsilon/2}\le1+\epsilon$, this proves the norm claim. Including all inputs and truncations, the failure probability is at most
\begin{align*}
\sum_{p=1}^{nN}\Big[2e^{-m\epsilon^2/(64C_2D_*)}+\sum_{j<D_*}\Pr(|Q_j-1|>1/2)\Big]
\le CnND_*e^{-c'm\epsilon^2/D_*},
\end{align*}
which is at most $\eta$ once $m\ge D_*(c'\epsilon^2)^{-1}\log(CnND_*/\eta)$.
\end{proof}

For $1\le a\le b\le L$, let \[\mathbf{J}_{p;b:a}\!=\!\mathbf{D}_{p,b}^{(0)}\mathbf{W}_b^{(0)}\cdots \mathbf{D}_{p,a}^{(0)}\mathbf{W}_a^{(0)},\] and
\[\mathbf{U}_{p;b:a}\!=\!\mathbf{W}_b^{(0)}\mathbf{D}_{p,b-1}^{(0)}\mathbf{W}_{b-1}^{(0)} \cdots \mathbf{D}_{p,a}^{(0)}\mathbf{W}_a^{(0)}.\]
In particular,
$\mathbf{U}_{p;a:a}=\mathbf{W}_a^{(0)}$. An empty $\mathbf{J}$-product is the identity.
Write $\mathcal F_j=\sigma(\mathbf{W}_0^{(0)},\ldots,\mathbf{W}_j^{(0)})$.

\begin{lemma}[Propagation of a fixed test vector]
\label{lem:sc-fixed-propagation}
Fix $p,a,b$ and an $\mathcal F_{a-1}$-measurable vector $y$.
Uniformly in the realization of $\mathcal F_{a-1}$,
\begin{align}
 \Pr\{\|\mathbf{J}_{p;b:a}y\|_2>2\|y\|_2\mid\mathcal F_{a-1}\}
 &\le Ce^{-cm/(b-a+1)},
 \nonumber\\
 \Pr\{\|\mathbf{U}_{p;b:a}y\|_2>4\|y\|_2\mid\mathcal F_{a-1}\}
 &\le Ce^{-cm/(b-a+1)}.
 \label{eq:sc-fixed-vector-tail}
\end{align}
\end{lemma}
\begin{proof}
Let $y_{a-1}=y$ and $y_j=\mathbf{D}_{p,j}^{(0)}\mathbf{W}_j^{(0)}y_{j-1}$.
For $0<r\le m/8$, the one-layer calculation and
$u^r\le e^{r(u-1)}$ for $u\ge0$ give
\begin{align*}
 \mathbb E[\|y_j\|_2^{2r}\mid\mathcal F_{j-1}]
 &\le\|y_{j-1}\|_2^{2r}\mathbb E Q^r
 \le\|y_{j-1}\|_2^{2r}e^{C_0r^2/m},
 \\
 \mathbb E[\|y_b\|_2^{2r}\mid\mathcal F_{a-1}]
 &\le\|y\|_2^{2r}e^{C_0(b-a+1)r^2/m}.
\end{align*}
Let $k=b-a+1$, $r=c_1m/k$ and $c_1\le\min\{1/8,\log4/(2C_0)\}$.
If the incoming feature or test vector vanishes, so does the next one and
the first inequality holds. Otherwise, by Markov's inequality,
\begin{align*}
 \Pr\{\|y_b\|_2>2\|y\|_2\mid\mathcal F_{a-1}\}
 \le e^{-r\log4+C_0kr^2/m}
 \le e^{-c_1(\log4)m/(2k)}.
\end{align*}
The zero-vector case is immediate. For the ungated last layer,
conditionally on $\mathcal F_{b-1}$ and a nonzero $y_{b-1}$,
$\|\mathbf{W}_b^{(0)}y_{b-1}\|_2^2/\|y_{b-1}\|_2^2$
has law $(2/m)\chi_m^2$. Hence
\begin{align}
 \Pr\{\|\mathbf{W}_b^{(0)}y_{b-1}\|_2>2\|y_{b-1}\|_2
           \mid\mathcal F_{b-1}\}
 \le\Pr(\chi_m^2>2m)
 \le e^{-(1-\log2)m/2}.
 \label{eq:sc-ungated-last-tail}
\end{align}
The last inequality uses
$\mathbb E e^{\chi_m^2/4}=2^{m/2}$.
For $k=b-a+1\ge2$, the two-event conditional bound is
\begin{align*}
 \Pr\{\|\mathbf{U}_{p;b:a}y\|_2>4\|y\|_2\mid\mathcal F_{a-1}\}&\le\Pr\{\|y_{b-1}\|_2>2\|y\|_2\mid\mathcal F_{a-1}\}\\
 &\qquad+\mathbb E\!\left[
   \Pr\{\|\mathbf{W}_b^{(0)}y_{b-1}\|_2>2\|y_{b-1}\|_2
                     \mid\mathcal F_{b-1}\}
                     \,\middle|\,\mathcal F_{a-1}\right]\\
 &\quad\le e^{-c_1(\log4)m/(2(k-1))}
             +e^{-(1-\log2)m/2}\le2e^{-c'm/k},
\end{align*}
where $c'=\min\{c_1\log4/2,(1-\log2)/2\}>0$.
When $a=b$, the prefix is the identity and
\eqref{eq:sc-ungated-last-tail} alone bounds the exceedance of
$2\|y\|_2$, hence also that of $4\|y\|_2$.
\end{proof}

\textbf{Nets and their probability costs.}
For a coordinate set $S$ of cardinality $r$, let $\mathcal N(S)$
be a deterministic $1/4$-net of its Euclidean unit sphere.
A maximal separated set and the volumes of disjoint radius-$1/8$
balls give $|\mathcal N(S)|\le9^r$. The union over supports of
cardinality exactly $s$ covers all vectors of sparsity at most $s$, such that $\mathcal N_s:=\bigcup_{|S|=s}\mathcal N(S)$, where
\begin{align*}
 |\mathcal N_s|\le\binom ms9^s
 \le(9em/s)^s=:A_s,\qquad
 b_s:=\log A_s\le4s\log(em/s).
\end{align*}
Vectors with smaller supports are included in an $s$-coordinate
subspace.
 Now, if $\mathbf{M}$ is a linear map and $F$ a bilinear form on fixed coordinate
subspaces, approximation via these nets gives
\begin{align*}
 \|\mathbf{M}\|_{\rm op}
 &\le\max_{x\in\mathcal N}\|\mathbf{M}x\|_2+\tfrac14\|\mathbf{M}\|_{\rm op},
 \end{align*}and
 \begin{align}
\sup_{\|u\|=\|v\|=1}|F(u,v)|
 &\le\max_{u_0\in\mathcal N_1,v_0\in\mathcal N_2}|F(u_0,v_0)|
+\tfrac12\sup_{\|u\|=\|v\|=1}|F(u,v)|.
 \label{eq:sc-net-extension}
\end{align}
So, the extension factors are $4/3$ and $2$, respectively.

\begin{lemma}[Initialized intermediate products]
\label{lem:sc-initial-products}
Let $\eta\in(0,1)$, $1\le s\le m$, and set
$\kappa_s=s\log(em/s)+\log(16nNL^2/\eta)$.
Suppose $m\ge CL\log(enNL/\eta)$ and $\kappa_s\le cm/L$.
With probability at least $1-\eta$, simultaneously for every $p,a,b$
and $\mathbf{M}=\mathbf{U}_{p;b:a}$ or $\mathbf{M}=\mathbf{J}_{p;b:a}$ that $\|\mathbf{M}\|_{\rm op}\le C\sqrt L$, and 
\[\begin{cases}
 \|\mathbf{M}v\|_2\le C\|v\|_2,
       & \text{for } \|v\|_0\le s,\\
 \|u^\top \mathbf{M}\|_2\le C\|u\|_2
       & \text{for }\|u\|_0\le s,\\
 |u^\top Mv|\le C\sqrt{\kappa_s/m}\,\|u\|_2\|v\|_2,
       & \text{for }\|u\|_0,\|v\|_0\le s.
\end{cases}\]
The first three assertions alone have failure at most
$CnNL^2e^{-cm/L}$ when $s\log(em/s)\le cm/L$ and
$m\ge CL\log(enNL)$. For products ending at $b$, their event is
$\mathcal F_b$-measurable.
\end{lemma}
\begin{proof}
Let $F_*=nNL^2$, an upper bound on the number of indexed intervals.
Take $A_*=2$ and a universal $c_*\le1$ such that both fixed-vector
failures in~\eqref{eq:sc-fixed-vector-tail}, for lengths at most $L$,
are at most $A_*e^{-c_*m/L}$.
Set $\alpha=c_*/(24\log9)$ and
$q=\lfloor\alpha m/L\rfloor$, and partition $[m]$ into $K$ blocks
$S_1,\ldots,S_K$ of sizes at most $q$. The width assumption ensures
$\frac{\alpha m}{2L}\le q\le\frac{\alpha m}{L}$ and $K=\lceil m/q\rceil\le3L/\alpha$. 

The following are sufficient choices for the universal constants in the
hypotheses. Take $c\le c_*/192$ and
$C\ge\max\{2/\alpha,24C_1/c_*\}$, where
$C_1=3+\log(24\widetilde A/\alpha)$ and
$\widetilde A=A_*+2$. Indeed,
\begin{align*}
 q\log9&\le\frac{c_*m}{24L},\\
 2b_s&\le8\kappa_s\le\frac{c_*m}{24L},\\
 \log(8\widetilde A F_*K/\eta)
 &\le\log(24\widetilde A/\alpha)+3\log(enNL/\eta)\le C_1\log(enNL/\eta)\le\frac{c_*m}{24L}.
\end{align*}
In particular, these choices give the entropy bound
\begin{align*}
 q\log9+2b_s+\log(8\widetilde A F_*K/\eta)
 \le\frac{c_*m}{2L}.
\end{align*}

For each interval, apply the fixed-vector bound on all block nets.
Writing $\mathcal E_1$ for the event that every resulting net norm
$\|\mathbf{U}_{p;b:a}v\|_2$ is at most $4$, its failure is
\begin{align}
 \Pr(\mathcal E_1^c)
 \le\sum_{p,a,b}\sum_{j=1}^K\sum_{v\in\mathcal N(S_j)}
       \Pr(\|\mathbf{U}_{p;b:a}v\|_2>4)
 \le A_*F_*K9^q e^{-c_*m/L}\le\eta/8.
 \label{eq:sc-full-net-failure}
\end{align}
On this event each block restriction has norm at most $16/3$.
For $v_j=\boldsymbol{\Pi}_{S_j}v$, orthogonality of the blocks gives
\begin{align*}
 \|\mathbf{U}_{p;b:a}v\|_2
 \le\tfrac{16}{3}\sum_{j=1}^K\|v_j\|_2
 \le\tfrac{16}{3}\sqrt K\left(\sum_j\|v_j\|_2^2\right)^{1/2}
 \le C\sqrt L\|v\|_2.
\end{align*}
Likewise the event $\mathcal E_2$ imposing the same bound $4$
on every $v\in\mathcal N_s$ has
\begin{align}
 \Pr(\mathcal E_2^c)
 \le A_*F_*A_s e^{-c_*m/L}\le\eta/8.
 \label{eq:sc-sparse-input-net-failure}
\end{align}

For sparse output bounds, fix deterministic unit vectors $u,v$ and
let $y=\mathbf{J}_{p;b-1:a}v$, with $y=v$ if $b=a$.
This vector is $\mathcal F_{b-1}$-measurable. On $\|y\|_2\le2$,
\begin{align}
 u^\top \mathbf{W}_b^{(0)}y\mid\mathcal F_{b-1}
 &\sim\mathcal N(0,2\|y\|_2^2/m),
 \nonumber\\
 \Pr(|u^\top \mathbf{U}_{p;b:a}v|>t)
 &\le\Pr(\|y\|_2>2)
  +\mathbb E\!\left[
    \mathbf1_{\{\|y\|_2\le2\}}
    \Pr(|u^\top \mathbf{W}_b^{(0)}y|>t\mid\mathcal F_{b-1})\right]
 \nonumber\\
 &\le A_*e^{-c_*m/L}+2e^{-mt^2/16}.
 \label{eq:sc-conditional-bilinear-tail}
\end{align}
Take $t=4/\sqrt L$ and let $\mathcal E_3$ impose this bound for
$u\in\mathcal N_s$ and $v$ in every block net. Then
\begin{align}
 \Pr(\mathcal E_3^c)
 \le F_*A_sK9^q(A_*e^{-c_*m/L}+2e^{-m/L})
 \le\widetilde A F_*A_sK9^q e^{-c_*m/L}\le\eta/8.
 \label{eq:sc-sparse-output-net-failure}
\end{align}
Bilinear extension and the block decomposition yield, for every
$s$-sparse $u$ and arbitrary $v$,
\begin{align*}
 |u^\top \mathbf{U}_{p;b:a}v|
 \le\frac8{\sqrt L}\|u\|_2\sum_j\|v_j\|_2
 \le8\sqrt{K/L}\|u\|_2\|v\|_2
 \le C\|u\|_2\|v\|_2.
\end{align*}

Finally let $\mathcal E_4$ impose
$|u^\top \mathbf{U}_{p;b:a}v|\le16\sqrt{\kappa_s/m}$
for $u,v\in\mathcal N_s$. By \eqref{eq:sc-conditional-bilinear-tail} and the net cardinalities,
\begin{align*}
 \Pr(\mathcal E_4^c)
 &\le A_*F_*A_s^2e^{-c_*m/L}
          +2F_*A_s^2e^{-16\kappa_s}
 \\
 &\le\frac\eta8+2F_*e^{8\kappa_s-16\kappa_s}
 \le\frac\eta8+\frac\eta8e^{-7\kappa_s}
 \le\frac\eta4.
\end{align*}
Here $2b_s\le8\kappa_s$ and
$e^{-\kappa_s}\le\eta/(16F_*)$, and the four events have total failure at most
$\eta/8+\eta/8+\eta/8+\eta/4<\eta$.
Since $\mathbf{J}_{p;b:a}=\mathbf{D}_{p,b}^{(0)}\mathbf{U}_{p;b:a}$,
its full and sparse-input bounds follow by contraction. For its
sparse-output and bilinear bounds use
$u^\top \mathbf{J}_{p;b:a}v=(\mathbf{D}_{p,b}^{(0)}u)^\top \mathbf{U}_{p;b:a}v$.
The uniform bounds apply because this gate preserves support and decreases norm, and the constructions for an interval ending at $b$ involve only $\mathcal F_b$. Finally, keeping the unallocated bounds in
\eqref{eq:sc-full-net-failure},
\eqref{eq:sc-sparse-input-net-failure}, and
\eqref{eq:sc-sparse-output-net-failure} gives
\begin{align*}
 \Pr\{\text{one of the first three bounds fails}\}
 \le C F_*K e^{q\log9+b_s-c_*m/L}
 \le C F_*e^{-c'm/L},
\end{align*}
using $b_s\le4s\log(em/s)$ and absorbing $\log K$ under
$m\ge CL\log(enNL)$.\qedhere
\end{proof}

\begin{lemma}[Initialized output products]
\label{lem:sc-initial-backward}
For $a=1,\ldots,L$, set $\mathbf{B}_{p,a}=\mathbf{G}\mathbf{J}_{p;L:a}$, and set
$\mathbf{B}_{p,L+1}=\mathbf{G}$. Let $\eta\in(0,1)$ and $1\le s\le m$, and use $\kappa_s$ above.
If $m\ge CL[d+\log(enNL/\eta)]$ and $\kappa_s\le cm/L$, then,
with probability at least $1-\eta$, simultaneously for all $p,a$, that $\|\mathbf{B}_{p,a}\|_{\rm op}\le C\sqrt{m/d}$, and for all $\|v\|_0 \leq s$ that  $\|\mathbf{B}_{p,a}v\|_2\le C\sqrt{1+\kappa_s/d}\,\|v\|_2$. If $d+\log(16nNL^2/\eta)\le Cs\log(em)$, the sparse bound is
at most $C\sqrt{s\log(em)/d}\,\|v\|_2$.
Both estimates survive right multiplication by any initialized
diagonal gate adjacent to the product.
\end{lemma}
\begin{proof}
Use the same blocks and nets, and let $F_B=nN(L+1)\le2nNL^2$.
The strengthened width assumption also pays for the output sphere:
with $C_2=3+\log(192\widetilde A/\alpha)$, choose additionally
$C\ge24\max\{C_2,\log9\}/c_*$. Then $d\log9\le c_*m/(24L)$ and
\begin{align*}
 \log(32\widetilde A F_BK/\eta)
 &\le C_2\log(enNL/\eta)\le\frac{c_*m}{24L},
 \end{align*} so
\begin{align*} q\log9+2b_s+d\log9+\log(32\widetilde A F_BK/\eta)
 &\le\frac{c_*m}{2L}.
\end{align*}
Now, let $\mathcal H$ be the event that
$\|\mathbf{J}_{p;L:a}x\|_2\le2$ for every block-net vector $x$ and every
$p,a$, including the identity at $a=L+1$.
The fixed-vector bound gives
\begin{align}
 \Pr(\mathcal H^c)
 \le A_*F_BK9^q e^{-c_*m/L}\le\eta/8.
 \label{eq:sc-output-prefix-failure}
\end{align}
Condition now on $\mathcal F_L$. Since $\mathbf{G}$ is independent of this
sigma-field, on $\mathcal H$, for any deterministic unit
$y\in\mathbb R^d$ and any block-net vector $x$,
\begin{align}
 \Pr\!\left\{|y^\top \mathbf{B}_{p,a}x|>
          4\sqrt{m/(dL)}\ \middle|\ \mathcal F_L\right\}
 \le2e^{-2m/L}.
 \label{eq:sc-output-conditional-full-tail}
\end{align}
Indeed, the conditional variance is
$\|\mathbf{J}_{p;L:a}x\|_2^2/d\le4/d$.
Take a $1/4$-net of the output sphere of cardinality at most $9^d$.
Equations~\eqref{eq:sc-output-prefix-failure} and
\eqref{eq:sc-output-conditional-full-tail} bound the full-product
net failure by
\begin{align}
 A_*F_BK9^q e^{-c_*m/L}
       +2F_BK9^{q+d}e^{-2m/L}\le\eta/8+\eta/8.
 \label{eq:sc-output-full-net-failure}
\end{align}
To verify the second inequality explicitly, the width assumption and the block-net dimensions, with constants chosen sufficiently
large, give
$q\log9+d\log9+\log(16F_BK/\eta)\le m/L$.
The second term is therefore at most $(\eta/8)e^{-m/L}$.
Bilinear extension and the orthogonal block decomposition give
\begin{align*}
 \|\mathbf{B}_{p,a}v\|_2
 \le8\sqrt{m/(dL)}\sum_j\|\boldsymbol{\Pi}_{S_j}v\|_2
 \le8\sqrt{mK/(dL)}\|v\|_2
 \le C\sqrt{m/d}\|v\|_2.
\end{align*}

For the sparse bound, let $\mathcal H_s$ impose
$\|\mathbf{J}_{p;L:a}x\|_2\le2$ on all $x\in\mathcal N_s$.
As before,
\begin{align*}
 \Pr(\mathcal H_s^c)
 \le A_*F_BA_s e^{-c_*m/L}\le\eta/8.
\end{align*}
For a standard Gaussian vector $g\in\mathbb R^d$, its chi-square
moment-generating function gives, for $0<\lambda<1/2$,
\begin{align*}
 \log\mathbb E e^{\lambda(\|g\|_2^2-d)}
 =-d\lambda-\tfrac d2\log(1-2\lambda)
 \le\frac{d\lambda^2}{1-2\lambda}.
\end{align*}
For $t>0$, take $\lambda=\sqrt t/(\sqrt d+2\sqrt t)$. Then
\begin{align*}
 \Pr(\|g\|_2^2>d+2\sqrt{dt}+2t)
 &\le\exp\!\left[-\lambda(2\sqrt{dt}+2t)+\frac{d\lambda^2}{1-2\lambda}\right]
 =e^{-t},
 \end{align*} and \begin{align*}
 \Pr(\|g\|_2>\sqrt d+\sqrt{2t})
&\le\Pr(\|g\|_2^2>d+2\sqrt{dt}+2t)\le e^{-t}.
\end{align*}
On $\mathcal H_s$, conditional on $\mathcal F_L$,
$\mathbf{B}_{p,a}x$ has law $(\|\mathbf{J}_{p;L:a}x\|_2/\sqrt d)g$.
Taking $t=8\kappa_s$ gives the explicit sparse-net bound
\begin{align*}
 &\Pr\!\left\{\exists p,a,x\in\mathcal N_s:
       \|\mathbf{B}_{p,a}x\|_2>2(1+4\sqrt{\kappa_s/d})\right\}
 \\
 &\qquad\le\Pr(\mathcal H_s^c)+F_BA_se^{-8\kappa_s}
 \le\frac\eta8+2nNL^2e^{4\kappa_s-8\kappa_s}
 \le\frac\eta8+\frac\eta8e^{-3\kappa_s}
 \le\frac\eta4.
\end{align*}
Extending on each support by the factor $4/3$ gives that for all $\|v\|_0 \leq s$,
\begin{align*}
 \|\mathbf{B}_{p,a}v\|_2
 \le\frac83(1+4\sqrt{\kappa_s/d})\|v\|_2
 \le\frac{8\sqrt{17}}3\sqrt{1+\kappa_s/d}\,\|v\|_2,
\end{align*}
which proves the backward sparsity condition. Together with
\eqref{eq:sc-output-full-net-failure}, the total failure is at most
$\eta/2$, and therefore at most $\eta$ as stated.
All arguments include $a=L+1$. A right diagonal gate decreases norm and preserves support, so the uniform bounds apply to its image.
\end{proof}

\textbf{Normalization and accepted initialization.}
Lemma~\ref{lem:e1-output-normalization} gives
$\|\mathbf{G}\|_{\rm op}\ge c_G\sqrt{m/d}$, with $c_G=1/\sqrt2$. On its intersection with the
preceding events, we have that for all $\|v\|_0\le s$,
\begin{align*}
 \left\|\frac{a_{\rm out}}{\|\mathbf{G}\|_{\rm op}}\mathbf{B}_{p,a}\right\|_{\rm op}
 &\le\frac{a_{\rm out}}{c_G\sqrt{m/d}}C\sqrt{m/d}
 \le Ca_{\rm out},
 \\
 \left\|\frac{a_{\rm out}}{\|\mathbf{G}\|_{\rm op}}\mathbf{B}_{p,a}v\right\|_2
 &\le Ca_{\rm out}\sqrt{\frac{d+\kappa_s}{m}}\,\|v\|_2.
\end{align*}
All failure probabilities are computed under the raw law and divided by $p_{\rm acc}$ under spectral acceptance.

\subsubsection{Forward and Backward Perturbations}
We continue to use unit inputs in the feature and product estimates.

For the Jacobian statements, restore the original inputs and set
$F(\theta)=(\sqrt{w_p}\mathbf{W}_{L+1}q_{p,L}(\theta))_{p=1}^{nN}$, where
$w_p>0$, $\sum_pw_p=1$, and
$H_z^2=\sum_pw_p\|\bar{X}_p\|_2^2$. The selected Jacobian
$\mathbf{J}_\theta$ uses $\sigma'(0)=0$ and the hidden-tuple norm
$\|\theta\|_F^2=\sum_{\ell=1}^L\|\mathbf{W}_\ell\|_F^2$.
The normalized backward matrices are $\mathbf{S}_{p,L}=\mathbf{W}_{L+1}\mathbf{D}_{p,L}$ and
$\mathbf{S}_{p,\ell}=\mathbf{S}_{p,\ell+1}\mathbf{W}_{\ell+1}\mathbf{D}_{p,\ell}$.

\begin{lemma}[Sparse displacement at the support entropy scale]
\label{lem:sharp-sparse-dispersion}
Fix $nN$ normalized inputs and Gaussian hidden initialization as in Section~\ref{subsection: perturbation lemmas}.
For $1\le s\le m$ and $\eta\in(0,1/2)$, let $q=s/m$, and
\begin{align*}\ell_s=\log(em/s),\qquad
 \mathfrak k_s=s\ell_s+\log(32nNL^2/\eta).
\end{align*}
For universal $C,c>0$, suppose
$m\ge CL\log(enNL/\eta)$ and $\mathfrak k_s\le cm/L$.
With probability at least $1-\eta$, simultaneously for every input,
every interval $1\le a\le b\le L$, and every $s$-sparse vector $x$,
the initialized ungated-terminal product $\mathbf{U}_{p;b:a}x$ has a
decomposition $y_1+y_2$ with
\begin{align*}
 \|y_1\|_2\le C\sqrt{\mathfrak k_s/m}\,\|x\|_2,
 \qquad
 \|y_2\|_\infty\le C\sqrt{\ell_s/m}\,\|x\|_2.
\end{align*}
The vector $x$ may depend on all hidden and output matrices and
later parameter perturbations.
\end{lemma}

\begin{proof}
Use Lemma~\ref{lem:sc-initial-products} with failure probability $\eta/2$ and entropy $\mathfrak k_s$ as defined above. Its sparse-input event
$\mathcal E_{\rm prod}$ has failure probability at most $\eta/2$
and, for a universal $C_1\ge1$, gives
\begin{align}
 \|\mathbf{U}_{p;b:a}x\|_2\le C_1\|x\|_2,
 \qquad
 \|\mathbf{J}_{p;b-1:a}x\|_2\le C_1\|x\|_2
 \quad (\|x\|_0\le s).
 \label{eq:sharp-dispersion-prefix}
\end{align}

For every support $S$ of size exactly $s$, take a deterministic
$\sqrt q$-net $\mathcal N_S$ of its Euclidean unit sphere. Their
union $\mathcal N$ covers every $s$-sparse unit vector and satisfies
\begin{align*}
 |\mathcal N|
 &\le\binom ms(1+2/\sqrt q)^s
 \le\exp\{s[\ell_s+\log3+\tfrac12\log(1/q)]\}
 \le e^{3s\ell_s}.
\end{align*}
The final inequality uses $\ell_s=1+\log(1/q)\ge1$.

Write $\mathcal F_{b-1}$ for the sigma-field generated by the input
matrix and hidden matrices through layer $b-1$. Let
$\mathcal E_b\in\mathcal F_{b-1}$ be the event imposing the
sparse-input bounds for all prefixes ending before layer $b$.
Then $\mathcal E_{\rm prod}\subseteq\mathcal E_b$.
For fixed $p,a,b,x\in\mathcal N$, set $u=\mathbf{J}_{p;b-1:a}x$.
Conditionally on $\mathcal F_{b-1}$, we have $Y=\mathbf{W}_b^{(0)}u\sim\mathcal N(0,\sigma^2\mathbf{I}_m)$, and $\sigma^2=2\|u\|_2^2/m\le2C_1^2/m$ on $\mathcal E_b$. This conditioning precedes the last Gaussian layer and ignores the
full product event.

Set $\beta=8C_1\sqrt{\ell_s/m}$ and
$f(y)=\operatorname{dist}(y,[-\beta,\beta]^m)$.
For a scalar $Z\sim\mathcal N(0,\sigma^2)$,
\begin{align*}
 \mathbb E(|Z|-\beta)_+^2
 &=\int_0^\infty 2t\,\mathbb P(|Z|>\beta+t)\,\mathrm{d}t\\
 &\le4\int_0^\infty t
              e^{-(\beta+t)^2/(2\sigma^2)}\,\mathrm{d}t
 \le4\sigma^2e^{-\beta^2/(2\sigma^2)}.
\end{align*}
Consequently, on every conditional history in $\mathcal E_b$,
\begin{align*}
 \mathbb E[f(Y)^2\mid\mathcal F_{b-1}]
 &\le8C_1^2e^{-16\ell_s}\le8C_1^2q^{16},\\
 \mathbb E[f(Y)\mid\mathcal F_{b-1}]&\le3C_1q^8.
\end{align*}
The same bounds hold when $\sigma=0$. Since $f$ is $1$-Lipschitz, Gaussian concentration gives
\begin{align*}
 \mathbb P\{f(Y)>3C_1q^8+t\mid\mathcal F_{b-1}\}
       \le e^{-mt^2/(4C_1^2)}
 \quad\text{on }\mathcal E_b.
\end{align*}
Take $Q=3s\ell_s+\log(2nNL^2/\eta)\le3\mathfrak k_s$ and
$t=2C_1\sqrt{Q/m}$. Let $\mathcal B_{p,a,b,x}$ denote the corresponding threshold
exceedance. Since $\mathcal E_{\rm prod}\subseteq\mathcal E_b$,
\begin{align*}
 \Pr\!\left[\mathcal E_{\rm prod}\cap
       \bigcup_{p,a,b,x\in\mathcal N}\mathcal B_{p,a,b,x}\right]
 &\le\sum_{p,a,b,x\in\mathcal N}
    \mathbb E\!\left[\mathbf1_{\mathcal E_b}
      \Pr(\mathcal B_{p,a,b,x}\mid\mathcal F_{b-1})\right]\\
 &\le nNL^2|\mathcal N|e^{-Q}
 \le nNL^2e^{3s\ell_s-Q}=\eta/2,
 \end{align*} and \begin{align*}
      \Pr\!\left[\mathcal E_{\rm prod}^c\cup
       \bigcup_{p,a,b,x\in\mathcal N}\mathcal B_{p,a,b,x}\right]
 &\le\eta/2+\eta/2=\eta.
\end{align*}

On that event, choose any $s$-sparse unit vector $x$ and a net point
$x_0$ in the same extended support with $\|x-x_0\|_2\le\sqrt q$.
Using~\eqref{eq:sharp-dispersion-prefix}, Lipschitzness of $f$, and
$q^8\le\sqrt q\le\sqrt{\mathfrak k_s/m}$ gives
\begin{align*}
 f(\mathbf{U}_{p;b:a}x)
 &\le3C_1q^8+2C_1\sqrt{Q/m}+C_1\sqrt q\\
 &\le(4+2\sqrt3)C_1\sqrt{\mathfrak k_s/m}
 \le8C_1\sqrt{\mathfrak k_s/m}.
\end{align*}
Coordinatewise clipping of $\mathbf{U}_{p;b:a}x$ to $[-\beta,\beta]^m$
defines $y_2$. Let $y_1=\mathbf{U}_{p;b:a}x-y_2$. These are the claimed
bounds for unit vectors, and homogeneity extends them to all $x$. Uniformity on the fixed event permits adaptive choices of $x$.
\end{proof}

\begin{lemma}[Backward perturbations with exact support entropy]
\label{lem:sharp-backward-perturbation}
Let $1\le s\le m$, let $\mathfrak k_s>0$, and let
$\zeta_s=\sqrt{(d+\mathfrak k_s)/m}$.
Suppose the initialized intermediate products satisfy, simultaneously
for all intervals and supports $|S|,|T|\le s$, that
\begin{itemize}
\item $\|\mathbf{U}^0_{b:a}\|_{\rm op}\le C_0\sqrt L$,
\item $\max\{\|\boldsymbol{\Pi}_S\mathbf{U}^0_{b:a}\|_{\rm op},\|\mathbf{U}^0_{b:a}\boldsymbol{\Pi}_T\|_{\rm op}\}\le C_0$,
\item $\|\boldsymbol{\Pi}_S\mathbf{U}^0_{b:a}\boldsymbol{\Pi}_T\|_{\rm op}\le C_0\sqrt{\mathfrak k_s/m}$.
\end{itemize}
Write $\mathbf{R}_\ell^0=\mathbf{G}\mathbf{D}_L^0\mathbf{W}_L^0\cdots \mathbf{D}_{\ell+1}^0\mathbf{W}_{\ell+1}^0$
for $\ell<L$, $\mathbf{R}_L^0=\mathbf{G}$, and $\mathbf{T}_a^0=\mathbf{R}_a^0\mathbf{D}_a^0$. Suppose also
\begin{align}
 \|\mathbf{T}_a^0\|_{\rm op}\le C_0\sqrt{m/d},
 \qquad
 \|\mathbf{R}_\ell^0\boldsymbol{\Pi}_S\|_{\rm op}
                  \le C_0\sqrt{(d+\mathfrak k_s)/d}.
 \label{eq:sharp-backward-initial-output}
\end{align}
Here $C_0$ is a fixed universal constant. There are universal $C,c>0$
such that if $L\zeta_s\le c$ and $\rho L^2\le c$, the following
holds simultaneously for all diagonal masks
$\mathbf{E}_\ell=\mathbf{D}_\ell^0+\boldsymbol{\Delta}_\ell$ with
$\|\boldsymbol{\Delta}_\ell\|_{\rm op}\le3$ and
$|\operatorname{supp}\boldsymbol{\Delta}_\ell|\le s$, and all weights with
$\|\mathbf{V}_\ell\|_{\rm op}\le\rho$:
\begin{itemize}
 \item $\mathbf{T}_a^{E,V}
:=\mathbf{G}\mathbf{E}_L(\mathbf{W}_L^0+\mathbf{V}_L)\mathbf{E}_{L-1}\cdots(\mathbf{W}_{a+1}^0+\mathbf{V}_{a+1})\mathbf{E}_a$,
\item $\|\mathbf{T}_a^{E,V}-\mathbf{T}_a^0\|_{\rm op}
 \le C\sqrt{m/d}\,(L\zeta_s+\rho L^2)$,
 \item $\|\mathbf{T}_a^{E,V}\|_{\rm op}\le C\sqrt{m/d}$.
 \end{itemize}
The matrices $\boldsymbol{\Delta}_\ell,\mathbf{V}_\ell$ may depend on all initialized
matrices, including $\mathbf{G}$. On the additional event
$\|\mathbf{G}\|_{\rm op}\ge c_G\sqrt{m/d}$, with $c_G=1/\sqrt2$, normalization by
$a_{\rm out}/\|\mathbf{G}\|_{\rm op}$ gives the bounds
\begin{align}
 \left\|\frac{a_{\rm out}}{\|\mathbf{G}\|_{\rm op}}(\mathbf{T}_a^{E,V}-\mathbf{T}_a^0)\right\|_{\rm op}
       \le Ca_{\rm out}(L\zeta_s+\rho L^2),
 \qquad
 \left\|\frac{a_{\rm out}}{\|\mathbf{G}\|_{\rm op}}\mathbf{T}_a^{E,V}\right\|_{\rm op}\le Ca_{\rm out}.
 \label{eq:sharp-backward-normalized}
\end{align}
\end{lemma}

\begin{proof}
Set $\epsilon_s=C_0\sqrt{\mathfrak k_s/m}$ and
$H=C_0\sqrt{m/d}$. Then $\epsilon_s\le C_0\zeta_s$ and the
initialized output restriction in~\eqref{eq:sharp-backward-initial-output}
is at most $H\zeta_s$.

We first prove the intermediate-product bounds used below. For
$1\le a\le b\le L$, set
$\mathbf{M}_{b:a}^{E,0}=\mathbf{W}_b^0\mathbf{E}_{b-1}\mathbf{W}_{b-1}^0\cdots \mathbf{E}_a\mathbf{W}_a^0$.
For an ordered set $I=\{i_1<\cdots<i_k\}\subseteq\{a,\ldots,b-1\}$,
let $\mathbf{M}_I$ be the term in its multilinear expansion that selects
$\boldsymbol{\Delta}_i$ at precisely these masks. For $k\ge1$,
\begin{align*}
 \mathbf{M}_I=\mathbf{U}_{b:i_k+1}^0\boldsymbol{\Delta}_{i_k}\mathbf{U}_{i_k:i_{k-1}+1}^0
          \boldsymbol{\Delta}_{i_{k-1}}\cdots
          \mathbf{U}_{i_2:i_1+1}^0\boldsymbol{\Delta}_{i_1}\mathbf{U}_{i_1:a}^0.
\end{align*}
Each changed mask has norm at most $3$ and support of cardinality
at most $s$. The end products have one sparse restriction, while
all $k-1$ internal products have two. For any external coordinate
sets $S,T$ of size at most $s$, the assumed initialized bounds give $\|\mathbf{M}_I\|_{\rm op}\le C_0^2 3^k\epsilon_s^{k-1}$, and
\begin{align*}
 \max\{\|\boldsymbol{\Pi}_S\mathbf{M}_I\|_{\rm op},\|\mathbf{M}_I\boldsymbol{\Pi}_T\|_{\rm op}\}
 \le C_0 3^k\epsilon_s^k,\qquad 
 \|\boldsymbol{\Pi}_S\mathbf{M}_I\boldsymbol{\Pi}_T\|_{\rm op}\le3^k\epsilon_s^{k+1}.
\end{align*}
The empty term has, respectively, bounds
$C_0\sqrt L$, $C_0$, and $\epsilon_s$.
There are at most $\binom Lk$ terms of size $k$. So,
\begin{align*}
 \|\mathbf{M}_{b:a}^{E,0}\|_{\rm op}
 &\le C_0\sqrt L+C_0^2
               \sum_{k=1}^L\binom Lk3^k\epsilon_s^{k-1}\\
 &\le C_0\sqrt L+3C_0^2L(1+3\epsilon_s)^{L-1}
 \le C_1L,
 \end{align*} and
\begin{align*}
 \max\{\|\boldsymbol{\Pi}_SM_{b:a}^{E,0}\|_{\rm op}, \|\mathbf{M}_{b:a}^{E,0}\boldsymbol{\Pi}_T\|_{\rm op}\}
 &\le C_0\sum_{k=0}^L\binom Lk(3\epsilon_s)^k
 =C_0(1+3\epsilon_s)^L\le C_1,\\
 \|\boldsymbol{\Pi}_SM_{b:a}^{E,0}\boldsymbol{\Pi}_T\|_{\rm op}
 &\le\epsilon_s(1+3\epsilon_s)^L\le C_1\epsilon_s.
\end{align*}
Here $(1+3\epsilon_s)^L\le e^{3L\epsilon_s}$ with $L\epsilon_s\le C_0L\zeta_s$
small. A mask at either endpoint multiplies these bounds by at most $4$,
since $\|\mathbf{E}_\ell\|_{\rm op}\le4$, and preserves an external
coordinate support.

Now expand a product $\mathbf{M}_{b:a}^{E,V}$ in the weight perturbations
$\mathbf{V}_\ell$. A term with $k$ inserted weight perturbations has $k+1$
mask-only intervals. The full norm and each one-sided sparse norm
are bounded, respectively, by
$(C_2L)^{k+1}\rho^k$ and
$C_2(C_2L)^k\rho^k$. For an empty endpoint interval one uses the
identity or its endpoint mask. Summing over insertion locations yields
\begin{align*}
 \|\mathbf{M}_{b:a}^{E,V}\|_{\rm op}
 &\le C_2L\sum_{k=0}^L\binom Lk(C_2L\rho)^k
 =C_2L(1+C_2L\rho)^L\le C_3L,\\
 \max\{\|\boldsymbol{\Pi}_SM_{b:a}^{E,V}\|_{\rm op},
                    \|\mathbf{M}_{b:a}^{E,V}\boldsymbol{\Pi}_T\|_{\rm op}\}
 &\le C_2(1+C_2L\rho)^L\le C_3.
\end{align*}
The final inequalities use
$(1+C_2L\rho)^L\le e^{C_2\rho L^2}$ and the assumed
smallness of $\rho L^2$.

Use the telescoping identity that places initialized
factors on the left and modified factors on the right. For mask-only
backward products it gives
\begin{align*}
 \mathbf{T}_a^E-\mathbf{T}_a^0
   =\sum_{\ell=a}^L \mathbf{R}_\ell^0\boldsymbol{\Delta}_\ell \mathbf{V}_{\ell,a}^E,
\end{align*}
where $\mathbf{V}_{a,a}^E=\mathbf{I}_m$ and, for $\ell>a$,
$\mathbf{V}_{\ell,a}^E=\mathbf{W}_\ell^0\mathbf{E}_{\ell-1}\cdots \mathbf{W}_{a+1}^0\mathbf{E}_a$.
If $S_\ell=\operatorname{supp}\boldsymbol{\Delta}_\ell$, each term obeys
\begin{align*}
 \|\mathbf{R}_\ell^0\boldsymbol{\Delta}_\ell \mathbf{V}_{\ell,a}^E\|_{\rm op}
 &\le\|\mathbf{R}_\ell^0\boldsymbol{\Pi}_{S_\ell}\|_{\rm op}
          \|\boldsymbol{\Delta}_\ell\|_{\rm op}
          \|\boldsymbol{\Pi}_{S_\ell}\mathbf{V}_{\ell,a}^E\|_{\rm op}\\
 &\le3C_3H\zeta_s.
\end{align*}
At $\ell=a$ the last norm is at most one, and elsewhere the
one-sided sparse product bound applies, so
\begin{align}
 \|\mathbf{T}_a^E-\mathbf{T}_a^0\|_{\rm op}\le3C_3HL\zeta_s,
 \qquad \|\mathbf{T}_a^E\|_{\rm op}\le2H
 \label{eq:sharp-backward-mask-bound}
\end{align}
if $c$ is chosen to make $3C_3L\zeta_s\le1$.

With these masks fixed, telescope the weight perturbations:
\begin{align*}
 \mathbf{T}_a^{E,V}-\mathbf{T}_a^E
   =\sum_{\ell=a+1}^L \mathbf{T}_\ell^E \mathbf{V}_\ell
       \mathbf{Q}_{\ell,a}^{E,V},
\end{align*}
where $\mathbf{Q}_{a+1,a}^{E,V}=\mathbf{E}_a$ and longer $\mathbf{Q}$ are the intervening
perturbed products with their endpoint masks, of norm at most $C_3L$
(enlarging $C_3$ for the shortest case). Hence
\begin{align*}
 \|\mathbf{T}_a^{E,V}-\mathbf{T}_a^E\|_{\rm op}
       \le2C_3H\rho L^2.
\end{align*}
Combining with~\eqref{eq:sharp-backward-mask-bound} proves the
difference and full-norm bounds after decreasing $c$ and enlarging
$C$. Division by the separately intersected output-norm bound proves
\eqref{eq:sharp-backward-normalized}.
After the initialized event every step is deterministic and uniform over supports and perturbations.
\end{proof}

\begin{lemma}[Forward perturbations with a width-independent radius]
\label{lem:sharp-forward-perturbation}
Fix $nN$ normalized inputs, let $\eta\in(0,1/2)$, and define $q_0=\rho^{2/3}L$, $\ell_\rho=\log(e/q_0)$, and $\alpha_\rho=L\sqrt{q_0\ell_\rho}=\rho^{1/3}L^{3/2}\sqrt{\ell_\rho}$.

For universal $C,c>0$, suppose $0<q_0<1$,
$\alpha_\rho\le c$, and
$m q_0\ge C\log(128nNL^2/\eta)$.
With probability at least $1-\eta$, simultaneously for every hidden
weight perturbation satisfying
$\max_a\|\mathbf{W}_a-\mathbf{W}_a^{(0)}\|_{\rm op}\le\rho$ and all $p,\ell$,
the preactivation difference has a decomposition
$r_{p,\ell}-r_{p,\ell}^{(0)}=e_{p,\ell,1}+e_{p,\ell,2}$ with $\|e_{p,\ell,1}\|_2\le C\rho L^{3/2}$ and $ \|e_{p,\ell,2}\|_\infty
\le C\rho L^{5/2}\sqrt{\ell_\rho/m}$. Moreover, 
\begin{align*}
 \|\mathbf{D}_{p,\ell}-\mathbf{D}_{p,\ell}^{(0)}\|_0&\le Cm q_0,
 &\|(\mathbf{D}_{p,\ell}-\mathbf{D}_{p,\ell}^{(0)})r_{p,\ell}\|_2
       &\le C\rho L^{3/2},
       \end{align*} 
and
\begin{align*}
 \|r_{p,\ell}-r_{p,\ell}^{(0)}\|_2
 +\|q_{p,\ell}-q_{p,\ell}^{(0)}\|_2
       &\le C\rho L^{5/2}\sqrt{\ell_\rho}.
\end{align*}
The event also gives $1/2\le\|q_{p,\ell}^{(0)}\|_2\le2$ and
$\|q_{p,\ell}\|_2\le3$. Differences at layer zero vanish.
\end{lemma}

\begin{proof}
Let $C_P\ge1$ bound initialized full intermediate products by
$C_P\sqrt L$, and let $C_D\ge1$ be the constant in
Lemma~\ref{lem:sharp-sparse-dispersion}. Fix the numerical constants $C_M=16, A=6C_P, K=C_M+1+4A^2$, and $C_\kappa=2K+1$, $B=2AC_D, D=2AC_D\sqrt{C_\kappa}$. Then, choose $c>0$ small enough that $Dc\leq A/2, Bc\leq 1/2, B\sqrt{K}c\leq A, (A+B)c\leq 1$, and $2Kc^2\leq 1$, 
and $C_\kappa c^2$ lies below the sparsity constants of the
initialized-product and sparse-displacement lemmas.

Let $b=\log(128nNL^2/\eta)$, $s_0=mq_0$, and
$s=\lceil Ks_0\rceil$. Since $\ell_\rho\ge1$ and
$\alpha_\rho\le c$, we have $q_0\le c^2/L^2$.
Increasing $C$ in $s_0\ge Cb$ ensures $s_0\ge1$ and all required
width conditions $m\ge C_*L\log(enNL/\eta)$.
Also $Ks_0\le s\le2Ks_0\le m$. At failure level $\eta/4$,
the exact entropy satisfies
 $\ell_s:=\log(em/s)\le\ell_\rho$, and \begin{align}
 \mathfrak k_s
   :=s\ell_s+\log(128nNL^2/\eta)
   &\le C_\kappa m q_0\ell_\rho,
 &\frac{\mathfrak k_s}{m}
   &\le C_\kappa\alpha_\rho^2/L^2.
 \label{eq:sharp-forward-entropy-check}
\end{align}
This verifies the exact-entropy product conditions.

Intersect initialized feature norm propagation, initialized products,
Lemma~\ref{lem:sharp-sparse-dispersion}, and the raw small-margin
event, each with failure at most $\eta/4$. The latter uses
$\lambda=\log(8nN(L+1)/\eta)\le b$ and $\Lambda=24\lambda$.
Choose $C\ge24$, so $\Lambda\le s_0$.
The feature norm lower bound and the existing conditional Gaussian
small-margin calculation give, on the intersection, that for $u\geq 0$,
\begin{align*}
 |\{k:|(r_{p,a}^{(0)})_k|\le u\}|
       \le C_Mm^{3/2}u+\Lambda
\end{align*}
The four events together fail with probability at most $\eta$.

Fix an input and an arbitrary allowed perturbation. Suppress $p$,
write $\Delta \mathbf{W}_a=\mathbf{W}_a-\mathbf{W}_a^{(0)}$, and let
$x_a=(\mathbf{D}_a-\mathbf{D}_a^{(0)})r_a$.
We prove by induction the bounds $\|e_{a,1}\|_2\le A\rho L^{3/2}$ and $\|e_{a,2}\|_\infty\le B\rho L^{5/2}\sqrt{\ell_\rho/m}$, as well as 
$\|\mathbf{D}_a-\mathbf{D}_a^{(0)}\|_0\le Ks_0$,  $\|x_a\|_2\le2A\rho L^{3/2}$, and
$\|q_a\|_2\le3$.

At layer zero, all the differences vanish. ReLU's exact identities give
\begin{align*}
 q_a-q_a^{(0)}&=\mathbf{D}_a^{(0)}\Delta r_a+x_a,\\
 \Delta r_a&=\Delta \mathbf{W}_aq_{a-1}
       +\mathbf{W}_a^{(0)}\mathbf{D}_{a-1}^{(0)}\Delta r_{a-1}+\mathbf{W}_a^{(0)}x_{a-1}.
\end{align*}
Iterating to layer $\ell$, with
$\mathbf{V}_{\ell,\ell}=\mathbf{I}$ and
$\mathbf{V}_{\ell,a}=\mathbf{U}^0_{\ell:a+1}\mathbf{D}_a^{(0)}$ for $a<\ell$, yields
\begin{align*}
 \Delta r_\ell
  =I_\ell+\sum_{a=2}^\ell \mathbf{U}^0_{\ell:a}x_{a-1},
 \qquad I_\ell=\sum_{a=1}^\ell \mathbf{V}_{\ell,a}\Delta \mathbf{W}_aq_{a-1}.
\end{align*}
By the initialized full-product bound and induction,
$\|I_\ell\|_2\le3C_P\rho L^{3/2}=(A/2)\rho L^{3/2}$.
Every $x_{a-1}$ is $s$-sparse, and Lemma~\ref{lem:sharp-sparse-dispersion}, uniform over adaptive vectors, gives
$\mathbf{U}^0_{\ell:a}x_{a-1}=y_{a,1}+y_{a,2}$. By
\eqref{eq:sharp-forward-entropy-check},
\begin{align*}
 \left\|\sum_{a=2}^\ell y_{a,1}\right\|_2
 &\le LC_D\sqrt{C_\kappa q_0\ell_\rho}\,
                 2A\rho L^{3/2}
   =D\alpha_\rho\rho L^{3/2}
   \le(A/2)\rho L^{3/2},\\
 \left\|\sum_{a=2}^\ell y_{a,2}\right\|_\infty
 &\le LC_D\sqrt{\ell_\rho/m}\,2A\rho L^{3/2}
   =B\rho L^{5/2}\sqrt{\ell_\rho/m}.
\end{align*}
Set $e_{\ell,1}=I_\ell+\sum_a y_{a,1}$ and
$e_{\ell,2}=\sum_a y_{a,2}$.

Take $u_0=q_0/\sqrt m$. Then
$\|e_{\ell,2}\|_\infty/u_0\le B\alpha_\rho\le1/2$.
If a coordinate changes sign and $|(r_\ell^{(0)})_k|>u_0$,
then $|(e_{\ell,1})_k|>u_0/2$. Therefore
\begin{align*}
 \|\mathbf{D}_\ell-\mathbf{D}_\ell^{(0)}\|_0
 &\le C_Mm^{3/2}u_0+\Lambda
                    +4\|e_{\ell,1}\|_2^2/u_0^2\\
 &\le(C_M+1+4A^2)mq_0=Ks_0.
\end{align*}
On a changed-gate coordinate $|(x_\ell)_k|\le|\Delta r_{\ell,k}|$,
so
\begin{align*}
 \|x_\ell\|_2
 &\le\|e_{\ell,1}\|_2+\sqrt{Ks_0}\|e_{\ell,2}\|_\infty\\
 &\le[A+B\sqrt K\alpha_\rho]\rho L^{3/2}
   \le2A\rho L^{3/2}.
\end{align*}
Finally, ReLU is $1$-Lipschitz and
$\rho L^{5/2}\sqrt{\ell_\rho}=\alpha_\rho q_0$, giving
\begin{align*}
 \|q_\ell-q_\ell^{(0)}\|_2\le\|\Delta r_\ell\|_2
 \le(A+B)\rho L^{5/2}\sqrt{\ell_\rho}
 \le(A+B)c\le1.
\end{align*}
Thus $\|q_\ell\|_2\le3$, closing the induction, and doubling gives the summed bound. The event was fixed before the input and perturbation were chosen.
\end{proof}

\begin{lemma}[Width-independent local Jacobian modulus]
\label{lem:sharp-local-jacobian}
For fixed nonzero inputs $\bar{X}_p$, weights $w_p>0$ with $\sum_pw_p=1$,
and $H_z^2=\sum_pw_p\|\bar{X}_p\|_2^2$, define $F$ and its selected
Jacobian $\mathbf{J}_\theta$ as defined above.
Let $\eta\in(0,1/2)$.
For universal $C,c>0$, suppose 
 $0<q_0<1$, $\alpha_\rho\le c$, and $mq_0\ge C\left[d+\log(512nNL^2/\eta)\right]$.
 
Under the joint initialization law, with probability at least $1-\eta$,
simultaneously throughout
$\mathcal B_\rho=\{\theta:\|\theta-\theta^{(0)}\|_F\le\rho\}$, we have that
\begin{align*}
 \|\mathbf{J}_\theta\|_{\rm op}
       &\le Ca_{\rm out}H_z\sqrt L,\\
 \|\mathbf{J}_\theta-\mathbf{J}_{\theta^{(0)}}\|_{\rm op}
       &\le Ca_{\rm out}H_z\rho^{1/3}L^2\sqrt{\ell_\rho}.
\end{align*}
The same event contains normalized initialized feature norms in $[1/2,2]$,
all nearby normalized feature norms at most three,
$\sup_{p,\ell,\theta}\|\mathbf{S}_{p,\ell}(\theta)\|_{\rm op}
\le Ca_{\rm out}$, and
$\sqrt{m/(2d)}\le\|\mathbf{G}\|_{\rm op}\le3\sqrt{m/d}$.
Under spectral acceptance of probability $p_{\rm acc}>0$, the
failure bound becomes $\eta/p_{\rm acc}$.
\end{lemma}

\begin{proof}
Use sparsity $s=\lceil Km q_0\rceil$ with $K$ greater than the
gate-count constant in Lemma~\ref{lem:sharp-forward-perturbation}.
Decrease $c$ after fixing $K$, so $s\le2Km q_0\le m$.
Intersect that lemma, the sharp initialized intermediate products,
the sharp initialized output products, and output normalization,
each with failure at most $\eta/4$. The margin and displacement
failures are already included in the forward lemma.
For $b=d+\log(512nNL^2/\eta)$ and
$\mathfrak k_s=s\log(em/s)+\log(512nNL^2/\eta)$,
the hypotheses imply
$\mathfrak k_s/m\le C_K q_0\ell_\rho$, $d/m\le q_0/C$, and $m\ge C_*Lb$.

The last relation uses $q_0\le c^2/L^2$. With $\zeta_s=\sqrt{(d+\mathfrak k_s)/m}$, we have 
$L\zeta_s\le C_K\alpha_\rho$ and $\rho L^2\le\alpha_\rho^3$.
Decreasing $c$ verifies the hypotheses of Lemma~\ref{lem:sharp-backward-perturbation}, and the output normalization fails with probability at most $e^{-m/2}+e^{-dm/16}\le\eta/4$.

Now, fix a point of the ball. Each individual operator perturbation is
at most $\rho$, and its gate changes are supported on at most $s$
coordinates. The forward and backward lemmas and homogeneity give
\begin{align*}
 \|q_{p,\ell}(\theta)\|_2&\le3\|\bar{X}_p\|_2,\\
 \|q_{p,\ell}(\theta)-q_{p,\ell}^{(0)}\|_2
   &\le C\|\bar{X}_p\|_2\rho L^{5/2}\sqrt{\ell_\rho},\\
 \|\mathbf{S}_{p,\ell}(\theta)\|_{\rm op}&\le Ca_{\rm out},\\
 \|\mathbf{S}_{p,\ell}(\theta)-\mathbf{S}_{p,\ell}^{(0)}\|_{\rm op}
   &\le Ca_{\rm out}(\alpha_\rho+\rho L^2)
    \le Ca_{\rm out}\alpha_\rho,
\end{align*}
where the last inequality uses $\alpha_\rho\le c\le1$ and the sharp Jacobian backward equation. For a hidden tuple $V$, the samplewise selected Jacobian is exactly
$\mathbf{A}_{p,\theta}V
=\sum_{\ell=1}^L \mathbf{S}_{p,\ell}(\theta)\mathbf{V}_\ell q_{p,\ell-1}(\theta)$.
Hence
\begin{align*}
 \|\mathbf{A}_{p,\theta}V\|_2
 \le Ca_{\rm out}\|\bar{X}_p\|_2\sum_{\ell=1}^L\|\mathbf{V}_\ell\|_F
 \le Ca_{\rm out}\|\bar{X}_p\|_2\sqrt L\,\|V\|_F.
\end{align*}
For its difference use the exact two-term expansion
\begin{align*}
 (\mathbf{A}_{p,\theta}-\mathbf{A}_{p,\theta^{(0)}})V
 &=\sum_{\ell=1}^L
       (\mathbf{S}_{p,\ell}(\theta)-\mathbf{S}_{p,\ell}^{(0)})
                  \mathbf{V}_\ell q_{p,\ell-1}(\theta)+\sum_{\ell=1}^L \mathbf{S}_{p,\ell}^{(0)}\mathbf{V}_\ell
                  (q_{p,\ell-1}(\theta)-q_{p,\ell-1}^{(0)}).
\end{align*}
Because $\rho L^{5/2}\sqrt{\ell_\rho}=\alpha_\rho q_0
\le\alpha_\rho$, this gives
\begin{align*}
 \|(\mathbf{A}_{p,\theta}-\mathbf{A}_{p,\theta^{(0)}})V\|_2
 \le Ca_{\rm out}\|\bar{X}_p\|_2\alpha_\rho\sqrt L\,\|V\|_F
 =Ca_{\rm out}\|\bar{X}_p\|_2\rho^{1/3}L^2
       \sqrt{\ell_\rho}\,\|V\|_F.
\end{align*}
For $\|V\|_F=1$, the stacked weighted Jacobian therefore satisfies
\begin{align*}
 \|\mathbf{J}_\theta V\|_2^2
 &=\sum_pw_p\|\mathbf{A}_{p,\theta}V\|_2^2
 \le C^2a_{\rm out}^2L\sum_pw_p\|\bar{X}_p\|_2^2
 =C^2a_{\rm out}^2LH_z^2,\\
 \|(\mathbf{J}_\theta-\mathbf{J}_{\theta^{(0)}})V\|_2^2
 &=\sum_pw_p\|(\mathbf{A}_{p,\theta}
               -\mathbf{A}_{p,\theta^{(0)}})V\|_2^2\\
 &\le C^2a_{\rm out}^2\rho^{2/3}L^4\ell_\rho
                 \sum_pw_p\|\bar{X}_p\|_2^2
 =C^2a_{\rm out}^2H_z^2\rho^{2/3}L^4\ell_\rho.
\end{align*}
Taking square roots and the supremum over $V$ gives the two bounds. The initialized event is uniform over supports, so no independence of the adaptive gates from $\mathbf G$ is used.
\end{proof}

\subsection{Establishing a Semi-Smoothness Property}
\label{subsection: establishing semismoothness property}
Semi-smoothness follows from the residual expansion and the Jacobian bounds of Section~\ref{subsection: perturbation lemmas}.

\begin{corollary}[Local semi-smoothness and gradient upper bound]
\label{cor:depth35-local-semismoothness}
Let $w_{ij}=1/(nN)$, $y=(\sqrt{w_{ij}}U_{ij})_{i,j}$, and
$\mathcal L(\theta)=\|F(\theta)-y\|_2^2$.
At nondifferentiable parameters, $\nabla\mathcal L$ denotes the selected
backpropagation vector with $\sigma'(0)=0$.
Suppose throughout $\mathcal B_\rho$ that
$\|\mathbf{J}_\theta\|_{\rm op}\le\overline J$ and
$\|\mathbf{J}_\theta-\mathbf{J}_{\theta^{(0)}}\|_{\rm op}\le E_\rho$,
where $\overline J=C_Ja_{\rm out}\sqrt{dL}$ and
$E_\rho=C_Ea_{\rm out}\sqrt d\,\rho^{1/3}L^2\sqrt{\log(e/(\rho^{2/3}L))}$,
with fixed constants $C_J,C_E$ absorbing the input-norm bounds,
as given by Lemma~\ref{lem:sharp-local-jacobian} and
Corollary~\ref{cor:cfi-conditional-local-event}. Then for every
$\theta,\theta'\in\mathcal B_\rho$ and $\Delta=\theta'-\theta$,
\begin{align}
 \|\nabla\mathcal L(\theta)\|_F
 &\le2\overline J\sqrt{\mathcal L(\theta)},\nonumber\\
 |\sqrt{\mathcal L(\theta')}-\sqrt{\mathcal L(\theta)}|
 &\le \overline J\|\Delta\|_F,
 \label{eq:depth35-local-upper}\\
 \mathcal L(\theta')
 &\le\mathcal L(\theta)+\langle\nabla\mathcal L(\theta),\Delta\rangle
    +4E_\rho\sqrt{\mathcal L(\theta)}\|\Delta\|_F
    +\overline J^2\|\Delta\|_F^2.
 \label{eq:depth35-semismoothness}
\end{align}
Thus the semi-smoothness constants can be chosen as
$\alpha_\rho^{\rm ss}=4E_\rho$, $b_\rho=0$, and $c_\rho=\overline J^2$.
These hold for arbitrary targets and adaptively selected parameters on the same event.
\end{corollary}
\begin{proof}
The argument is deterministic on the event, with features at the original inputs. Write $q_{ij,\ell}=q_{ij,\ell}(\theta)$,
$q'_{ij,\ell}=q_{ij,\ell}(\theta')$, and
$\Delta \mathbf{W}_\ell=\mathbf{W}'_\ell-\mathbf{W}_\ell$. Parameter inner products use the
Frobenius inner product summed over the hidden layers.

\emph{First-order residual expansion.}
Define the selected
hidden-feature variation and its remainder by $p_{ij,0}=0$ and 
\begin{align*}
p_{ij,\ell}
 =\mathbf{D}_{ij,\ell}\bigl(\mathbf{W}_\ell p_{ij,\ell-1}+\Delta \mathbf{W}_\ell q_{ij,\ell-1}\bigr)
 \end{align*} and 
 \begin{align*}\zeta_{ij}&=q'_{ij,L}-q_{ij,L}-p_{ij,L},
 &\delta v_{ij}&=\mathbf{W}_{L+1}(q'_{ij,L}-q_{ij,L})
                =\mathbf{W}_{L+1}p_{ij,L}+\mathbf{W}_{L+1}\zeta_{ij}.
\end{align*}
Define
\[
 \mathbf{S}_{ij,\ell}=\mathbf{W}_{L+1}\mathbf{D}_{ij,L}\mathbf{W}_L
 \cdots\mathbf{D}_{ij,\ell+1}\mathbf{W}_{\ell+1}\mathbf{D}_{ij,\ell}.
\]
When $\ell=L$ this product is $\mathbf W_{L+1}\mathbf D_{ij,L}$. Then unrolling the recursion gives
\begin{align}
 \mathbf{W}_{L+1}p_{ij,L}=\sum_{\ell=1}^L
              \mathbf{S}_{ij,\ell}\Delta \mathbf{W}_\ell q_{ij,\ell-1},
 \qquad
 \mathbf{J}_\theta\Delta
       =(\sqrt{w_{ij}}\mathbf{W}_{L+1}p_{ij,L})_{i,j}.
 \label{eq:e3-selected-output-variation}
\end{align}
Set $e_{ij}=\mathbf{W}_{L+1}q_{ij,L}-U_{ij}$ and $e'_{ij}=\mathbf{W}_{L+1}q'_{ij,L}-U_{ij}$.
The selected backpropagation formula and the Frobenius pairing yield
\begin{align}
 \nabla_{\mathbf{W}_\ell}\mathcal L(\theta)
 &=2\sum_{i,j}w_{ij}\mathbf{S}_{ij,\ell}^{\top}e_{ij}q_{ij,\ell-1}^{\top},
\end{align} and \begin{align}
     \langle\nabla\mathcal L(\theta),\Delta\rangle
 &=2\sum_{i,j}w_{ij}\sum_{\ell=1}^L
       \langle e_{ij},\mathbf{S}_{ij,\ell}\Delta \mathbf{W}_\ell q_{ij,\ell-1}\rangle
 \nonumber\\
 &=2\sum_{i,j}w_{ij}\langle e_{ij},\mathbf{W}_{L+1}p_{ij,L}\rangle.
 \label{eq:e3-gradient-pairing}
\end{align}
For each $(i,j)$, the exact squared-norm expansion is
\begin{align*}
 \|e'_{ij}\|_2^2
 &=\|e_{ij}+\delta v_{ij}\|_2^2\\
 &=\|e_{ij}\|_2^2+2\langle e_{ij},\delta v_{ij}\rangle
                       +\|\delta v_{ij}\|_2^2\\
 &=\|e_{ij}\|_2^2+2\langle e_{ij},\mathbf{W}_{L+1}p_{ij,L}\rangle
       +2\langle e_{ij},\mathbf{W}_{L+1}\zeta_{ij}\rangle+\|\delta v_{ij}\|_2^2.
\end{align*}
Multiplying by $w_{ij}=1/(nN)$, summing, and
using~\eqref{eq:e3-gradient-pairing} gives the identity
\begin{align}
 &\mathcal L(\theta')-\mathcal L(\theta)
       -\langle\nabla\mathcal L(\theta),\Delta\rangle
 \nonumber\\
 &\qquad=2\sum_{i,j}w_{ij}\langle e_{ij},\mathbf{W}_{L+1}\zeta_{ij}\rangle
               +\sum_{i,j}w_{ij}\|\delta v_{ij}\|_2^2.
 \label{eq:e3-exact-loss-remainder}
\end{align}

\emph{Output increment and remainder bounds.}
Let $\theta_t=\theta+t\Delta$, $0\le t\le1$. Convexity gives
\begin{align*}
 \|\theta_t-\theta^{(0)}\|_F
 \le(1-t)\|\theta-\theta^{(0)}\|_F
       +t\|\theta'-\theta^{(0)}\|_F\le\rho.
\end{align*}
Along the segment each preactivation coordinate is piecewise polynomial in $t$, by induction over layers, so on each of finitely many open intervals it is positive, negative or identically zero, and the selected gates are constant. Hence, outside finitely many points,
\begin{align}
 \dot q_{ij,\ell}(t)
 &=\mathbf{D}_{ij,\ell}(\theta_t)
       \bigl(\Delta \mathbf{W}_\ell q_{ij,\ell-1}(t)
          +(\mathbf{W}_\ell+t\Delta \mathbf{W}_\ell)\dot q_{ij,\ell-1}(t)\bigr),
 \label{eq:e3-segment-chain-rule}
\end{align}
with $\dot q_{ij,0}=0$, and unrolling gives
\begin{align*}
 \mathbf{W}_{L+1}\dot q_{ij,L}(t)
 &=\sum_{\ell=1}^L \mathbf{S}_{ij,\ell}(\theta_t)
                       \Delta \mathbf{W}_\ell q_{ij,\ell-1}(t).
\end{align*}
Thus, $\frac{\mathrm{d}}{\mathrm{d}t}F(\theta_t)=\mathbf{J}_{\theta_t}\Delta$.
Now, since $t\mapsto F(\theta_t)$ is continuous and piecewise polynomial, it is absolutely continuous, and with
$\mathcal R_\theta(\Delta)
 :=(\sqrt{w_{ij}}\mathbf{W}_{L+1}\zeta_{ij})_{i,j}$, one has
\begin{align*}
 F(\theta')-F(\theta)
 &=\int_0^1\mathbf{J}_{\theta_t}\Delta\,\mathrm{d}t,
 \\
 \mathcal R_\theta(\Delta)
 &=F(\theta')-F(\theta)-\mathbf{J}_\theta\Delta
   =\int_0^1(\mathbf{J}_{\theta_t}-\mathbf{J}_\theta)\Delta\,\mathrm{d}t.
\end{align*}
The bounds of Lemma~\ref{lem:sharp-local-jacobian} apply to every
point on the segment and give
\begin{align*}
 \|\mathbf{J}_{\theta_t}-\mathbf{J}_\theta\|_{\rm op}
 &\le\|\mathbf{J}_{\theta_t}-\mathbf{J}_{\theta^{(0)}}\|_{\rm op}
      +\|\mathbf{J}_\theta-\mathbf{J}_{\theta^{(0)}}\|_{\rm op}
 \le2E_\rho.
\end{align*}
Thus the two weighted quantities in
\eqref{eq:e3-exact-loss-remainder} satisfy
\begin{align*}
 \sqrt{\sum_{i,j}w_{ij}\|\delta v_{ij}\|_2^2}
 &=\|F(\theta')-F(\theta)\|_2
 \le\int_0^1\|\mathbf{J}_{\theta_t}\|_{\rm op}\|\Delta\|_F\,\mathrm{d}t
 \le \overline J\|\Delta\|_F,
 \\
 Q:=\sqrt{\sum_{i,j}w_{ij}\|\mathbf{W}_{L+1}\zeta_{ij}\|_2^2}
 &=\|\mathcal R_\theta(\Delta)\|_2\le\int_0^1\|\mathbf{J}_{\theta_t}-\mathbf{J}_\theta\|_{\rm op}
                        \|\Delta\|_F\,\mathrm{d}t
 \le2E_\rho\|\Delta\|_F.
\end{align*}

\emph{The loss bound.} By Cauchy--Schwarz,
\begin{align*}
 2\sum_{i,j}w_{ij}\langle e_{ij},\mathbf{W}_{L+1}\zeta_{ij}\rangle
 \le2\sqrt{\mathcal L(\theta)}\,Q
 \le4E_\rho\sqrt{\mathcal L(\theta)}\|\Delta\|_F.
\end{align*}
Substitution into~\eqref{eq:e3-exact-loss-remainder} now yields
\begin{align*}
 \mathcal L(\theta')-\mathcal L(\theta)
             -\langle\nabla\mathcal L(\theta),\Delta\rangle &\le2\sqrt{\mathcal L(\theta)}\,Q
                    +\sum_{i,j}w_{ij}\|\delta v_{ij}\|_2^2\\
 &\le4E_\rho\sqrt{\mathcal L(\theta)}\|\Delta\|_F
                         +\overline J^2\|\Delta\|_F^2,
\end{align*}
which proves~\eqref{eq:depth35-semismoothness}.
Finally, the selected backpropagation identity and the reverse triangle
inequality give the two remaining conclusions:
\begin{align*}
 \|\nabla\mathcal L(\theta)\|_F
 &=2\|\mathbf{J}_\theta^\top(F(\theta)-y)\|_F\\
 &\le2\|\mathbf{J}_\theta\|_{\rm op}\|F(\theta)-y\|_2
 \le2\overline J\sqrt{\mathcal L(\theta)},\end{align*} and \begin{align*}
 |\sqrt{\mathcal L(\theta')}-\sqrt{\mathcal L(\theta)}|
 &=\bigl|\|F(\theta')-y\|_2-\|F(\theta)-y\|_2\bigr|\\
 &\le\|F(\theta')-F(\theta)\|_2
 \le \overline J\|\Delta\|_F,
\end{align*} which completes the proof of the corollary.\qedhere
\end{proof}

\begin{corollary}[One-step descent by Young's inequality]
\label{cor:e3-young-descent}
Suppose the local bounds in Corollary~\ref{cor:depth35-local-semismoothness}
hold, $E_\rho^2\le\mu/64$, and $h=(8\overline J^2)^{-1}$.
If $\theta,\theta-hg(\theta)\in\mathcal B_\rho$ and
$\|g(\theta)\|_F^2\ge\mu\mathcal L(\theta)$, then
\begin{align*}
 \mathcal L(\theta-hg(\theta))
 &\le\mathcal L(\theta)-\frac h4\|g(\theta)\|_F^2
 \le(1-h\mu/4)\mathcal L(\theta).
\end{align*}
\end{corollary}
\begin{proof}
Write $g=g(\theta)$ and $\mathcal L=\mathcal L(\theta)$.
Apply Young's inequality to $u=\sqrt h\,\|g\|_F/2$ and
$v=4\sqrt h\,E_\rho\sqrt{\mathcal L}$, with $\lambda=1$, we get
\begin{align*}
 4hE_\rho\sqrt{\mathcal L}\|g\|_F
 &=2\left(\frac{\sqrt h}2\|g\|_F\right)
       \left(4\sqrt hE_\rho\sqrt{\mathcal L}\right)\\
 &\le\frac h4\|g\|_F^2+16hE_\rho^2\mathcal L
 \le\frac h4\|g\|_F^2+\frac{h\mu}4\mathcal L
 \le\frac h2\|g\|_F^2,
 \end{align*}and \begin{align*}\mathcal L(\theta-hg)
 &\le\mathcal L-h\|g\|_F^2
       +4hE_\rho\sqrt{\mathcal L}\|g\|_F
       +h^2\overline J^2\|g\|_F^2\\
 &\le\mathcal L-\left(1-\frac12-\frac18\right)h\|g\|_F^2
 \le\mathcal L-\frac h4\|g\|_F^2
 \le(1-h\mu/4)\mathcal L,
\end{align*}
which completes the proof.
\end{proof}

\subsection{Gradient Upper Bound}
\label{subsection: gradient upper bound}

\begin{lemma}[Gradient upper bound]\label{lemma: gradient-upper-bound}
On the local event of Corollary~\ref{cor:cfi-conditional-local-event},
for every $\theta\in\mathcal B_\rho$,
\begin{align*}
 \|\nabla\mathcal L(\theta)\|_F^2
 &\le4\overline J^2\mathcal L(\theta)
 =4C_J^2a_{\rm out}^2dL\,\mathcal L(\theta).
\end{align*}
The estimate also holds at zero preactivations for the selected
backpropagation vector.
\end{lemma}
\begin{proof}
Let $e=F(\theta)-y$ and let $\mathbf{S}_{p,\ell}$ be the backward matrix
in~\eqref{eq:e3-selected-output-variation}. Layerwise differentiation,
the Frobenius pairing, and duality give
\begin{align*}
 \mathbf{g}_\ell&=\frac2{nN}\sum_p
 \mathbf{S}_{p,\ell}^{\top}(\mathbf{W}_{L+1}q_{p,L}-U_p)q_{p,\ell-1}^{\top},
 \end{align*} Thus,
 \begin{align*}
 \langle g,\Delta\rangle_F
 &=\frac2{nN}\sum_{p,\ell}
   \langle \mathbf{W}_{L+1}q_{p,L}-U_p,\mathbf{S}_{p,\ell}\Delta \mathbf{W}_\ell q_{p,\ell-1}\rangle
 =2\langle e,\mathbf{J}_\theta\Delta\rangle,\end{align*} and \begin{align*}
 \|g\|_F
 &=\sup_{\|\Delta\|_F=1}|\langle g,\Delta\rangle_F|
 \le2\|e\|\sup_{\|\Delta\|_F=1}\|\mathbf{J}_\theta\Delta\|\le2\overline J\sqrt{\mathcal L(\theta)}.\end{align*}
 Putting this together, we get \begin{align*}\sum_{\ell=1}^L\|\mathbf{g}_\ell\|_F^2
 &=\|g\|_F^2\le4\overline J^2\mathcal L(\theta),
\end{align*}
which proves the lemma.\qedhere
\end{proof}

\subsection{Inactive Projection}
\label{subsection: inactive projection}
We now show  that the unprojected proposal is feasible before any local descent estimate is used, since the local lemmas apply only inside $\mathcal B_\rho$.

\begin{lemma}[Staying in the neighborhood]
\label{lem:stay-in-neighborhood}
Suppose the initialization has spectral slack $s_{\rm hid}>0$,
$\rho\le s_{\rm hid}$, and the local estimates of
Corollary~\ref{cor:depth35-local-semismoothness} hold in $\mathcal B_\rho$.
Assume $E_\rho^2\le\mu/64$, $0<\mu\le4\overline J^2$, and
$h=(8\overline J^2)^{-1}$. Suppose every actual projected-GD iterate
lying in $\mathcal B_\rho$ satisfies
$\|g_s\|_F^2\ge\mu\mathcal L_s$, and
$8\sqrt{\mathcal L_0}/\sqrt\mu\le\rho/2$.
Then for every $s\ge0$ the projection is inactive and
\begin{align*}
 \sum_{r=0}^{s-1}\|\theta^{(r+1)}-\theta^{(r)}\|_F
 &\le\frac8{\sqrt\mu}
        (\sqrt{\mathcal L_0}-\sqrt{\mathcal L_s})\le\rho/2,
 \\
 \mathcal L_s&\le(1-h\mu/4)^s\mathcal L_0.
\end{align*}
\end{lemma}
\begin{proof}
Set $A_*=8/\sqrt\mu$. We induct on $s$, keeping both the path bound
and the loss bound. At $s=0$ the path sum is zero.
Suppose the conclusions hold through the present iterate and set
$\widetilde\theta^{(s+1)}=\theta^{(s)}-hg_s$.
By Lemma~\ref{lemma: gradient-upper-bound} and
$\sqrt\mu\le2\overline J$,
\begin{align*}
 h\|g_s\|_F&\le2h\overline J\sqrt{\mathcal L_s},\\
 2h\overline J&=\frac1{4\overline J}
 \le\frac1{2\sqrt\mu}\le A_*,\\
 \|\theta^{(s)}-thg_s-\theta^{(0)}\|_F
 &\le\sum_{r<s}\|\theta^{(r+1)}-\theta^{(r)}\|_F+h\|g_s\|_F\\
 &\le A_*(\sqrt{\mathcal L_0}-\sqrt{\mathcal L_s})
       +A_*\sqrt{\mathcal L_s}
 =A_*\sqrt{\mathcal L_0}\le\rho/2,
 \qquad 0\le t\le1.
\end{align*}
Thus the whole proposed segment lies in $\mathcal B_{\rho/2}$.
For each hidden layer, feasibility follows from
\begin{align*}
 \|\widetilde{\mathbf{W}}_\ell^{(s+1)}\|_{\rm op}
 &\le\|\mathbf{W}_\ell^{(0)}\|_{\rm op}
      +\|\widetilde{\mathbf{W}}_\ell^{(s+1)}-\mathbf{W}_\ell^{(0)}\|_{\rm op}\\
 &\le R_{\rm hid}-s_{\rm hid}
      +\|\widetilde\theta^{(s+1)}-\theta^{(0)}\|_F
 \le R_{\rm hid}-s_{\rm hid}+\rho/2\le R_{\rm hid}.
\end{align*}
Consequently $\theta^{(s+1)}=\widetilde\theta^{(s+1)}$.
Only now do we apply Corollary~\ref{cor:e3-young-descent}:
\begin{align*}
 \mathcal L_{s+1}
 &\le\mathcal L_s-\frac h4\|g_s\|_F^2
 \le(1-h\mu/4)\mathcal L_s\le\mathcal L_s.
\end{align*}
If $\mathcal L_s>0$, rationalizing the square roots gives
\begin{align*}
 \sqrt{\mathcal L_s}-\sqrt{\mathcal L_{s+1}}
 &=\frac{\mathcal L_s-\mathcal L_{s+1}}
          {\sqrt{\mathcal L_s}+\sqrt{\mathcal L_{s+1}}}\\
 &\ge\frac{h\|g_s\|_F^2}{8\sqrt{\mathcal L_s}}
 \ge\frac{h\sqrt\mu}8\|g_s\|_F
 =A_*^{-1}\|\theta^{(s+1)}-\theta^{(s)}\|_F,\end{align*} and \begin{align*}
 \sum_{r=0}^{s}\|\theta^{(r+1)}-\theta^{(r)}\|_F
 &\le A_*(\sqrt{\mathcal L_0}-\sqrt{\mathcal L_s})
        +A_*(\sqrt{\mathcal L_s}-\sqrt{\mathcal L_{s+1}})\\
 &=A_*(\sqrt{\mathcal L_0}-\sqrt{\mathcal L_{s+1}}).
\end{align*}
If $\mathcal L_s=0$, then $g_s=2\mathbf{J}_{\theta^{(s)}}^\top e_s=0$
and all subsequent iterates are unchanged, which completes the induction.
\end{proof}

\subsection{Gradient Lower Bound}
\label{subsection: gradient lower bound}
Following the Gaussian reflection approach of
\cite{wang2024evaluatingdesignspacediffusionbased}, we compare two
initializations whose first trained layers differ by reflections of
private Gaussian coordinates, using the gradients of all trained layers and the actual residuals in both runs.

\begin{definition}[Weighted pair and block losses]
For $p=(i,j)$, let $e_{ij}(\theta)=v_\theta(\bar{X}_{ij})-U_{ij}$,
$\ell_i(\theta)=N^{-1}\sum_{j=1}^N\|e_{ij}(\theta)\|^2$, and
$\mathcal L(\theta)=n^{-1}\sum_i\ell_i(\theta)$.
Let $i_*(\theta)$ be the smallest index maximizing $\ell_i(\theta)$.
The weighted residual vector is
$e^{\rm wt}(\theta)=(e_{ij}(\theta)/\sqrt{nN})_{ij}$, so
\begin{align*}
 \|e^{\rm wt}(\theta)\|^2
 &=\frac1{nN}\sum_{i,j}\|e_{ij}(\theta)\|^2
   =\mathcal L(\theta),\\
 \ell_{i_*(\theta)}(\theta)
 &\ge\frac1n\sum_i\ell_i(\theta)=\mathcal L(\theta),\end{align*} and \begin{align*}
 \sum_{j=1}^N\|e_{i_*(\theta)j}(\theta)\|^2
 &\ge N\mathcal L(\theta).
\end{align*}
\end{definition}
As before, $\nabla\mathcal L(\theta)=2\mathbf J_\theta^\top e^{\rm wt}(\theta)$.

\textbf{Gaussian covariance and concentration identities.}
For $c\in[-1,1]$, define
\begin{equation}
 f(c)=\frac{\sqrt{1-c^2}+(\pi-\arccos c)c}{\pi},\qquad
 \chi(c)=1-\frac{\arccos c}{\pi}.
 \label{eq:iso-scalar-maps}
\end{equation}
By Lemma~\ref{lem:e1-gaussian-angle}, for standard Gaussian $g$
and unit vectors $u,v$ with $u^\top v=c$,
\[
 2\mathbb E[\sigma(g^\top u)\sigma(g^\top v)]=f(c),\qquad
 2\mathbb P(g^\top u>0,g^\top v>0)=\chi(c).
\]
In particular, $f'=\chi\in[0,1]$.

\begin{lemma}[Gaussian moment bounds]
\label{lem:e6-scalar-concentration}
Let $X_1,\ldots,X_M$ be independent centered variables and $b>0$.
If $\mathbb E|X_r|^k\le k!b^k$ for all integers $k\ge2$, then
\begin{equation}
 \mathbb P\left\{\left|M^{-1}\sum_{r=1}^M X_r\right|
       >2b[\sqrt{t/M}+t/M]\right\}\le2e^{-t},\qquad t>0.
 \label{eq:iso-scalar-bernstein}
\end{equation}
For $Y=2\sigma(g^\top u)\sigma(g^\top v)$,
\begin{align*}
 \mathbb E|Y-\mathbb EY|^k\le k!(8e)^k.
\end{align*}
For $g\in\mathbb R^m$, any indicator $I(g)$, and any real matrix
$\mathbf{K}$ with $\|\mathbf{K}\|_{\rm op}\le Q$, the variable $Z=I(g)g^\top \mathbf{K}g$
satisfies
\begin{equation}
 \mathbb E|Z-\mathbb EZ|^k\le k!(6emQ)^k.
 \label{eq:iso-quadratic-moments}
\end{equation}
Finally, for $I(g)=\mathbf1_{\{g^\top u>0,g^\top v>0\}}$,
\begin{equation}
 \mathbb E[gg^\top I(g)]=\tfrac12\chi(u^\top v)\mathbf{I}_m+\boldsymbol{\mathcal R}(u,v),
 \qquad \operatorname{rank}\boldsymbol{\mathcal R}\le2,\quad
 \|\boldsymbol{\mathcal R}\|_{\rm op}\le1.
 \label{eq:iso-rank-two}
\end{equation}
\end{lemma}
\begin{proof}
For $b|\lambda|<1$, the assumed moments give
\begin{align*}
 \mathbb Ee^{\lambda X_r}
 &\le1+\sum_{k=2}^\infty(b|\lambda|)^k
  =1+\frac{b^2\lambda^2}{1-b|\lambda|}
  \le\exp\left(\frac{b^2\lambda^2}{1-b|\lambda|}\right),\\
 \mathbb P\left\{\sum_rX_r>Ms\right\}
 &\le\exp\left[-\lambda Ms+
\frac{Mb^2\lambda^2}{1-b\lambda}\right].
\end{align*}
Take $s=2b[\sqrt{t/M}+t/M]$ and
$\lambda=b^{-1}\sqrt{t/M}/(1+\sqrt{t/M})$.
With $v=\sqrt{t/M}$, the exponent is
\begin{align*}
 -\frac{v}{b(1+v)}M\,2b(v+v^2)
       +\frac{Mv^2}{1+v}
 &=-2Mv^2+\frac{Mv^2}{1+v}\le-t.
\end{align*}
Apply the same argument to $-X_r$ for the lower tail.
Since $0\le Y\le(g^\top u)^2+(g^\top v)^2$, Gaussian moments
and $k^k\le e^kk!$ yield
\begin{align*}
 \mathbb E|Y-\mathbb EY|^k
 &\le2^k\mathbb E|Y|^k
 \le2^{2k-1}\bigl[\mathbb E|g^\top u|^{2k}
                      +\mathbb E|g^\top v|^{2k}\bigr]
 \le(8k)^k\le k!(8e)^k,\\
 \mathbb E|Z-\mathbb EZ|^k
 &\le2^kQ^k\mathbb E\|g\|^{2k}
 =2^kQ^k\prod_{r=0}^{k-1}(m+2r)
 \le2^kQ^k(m+2k)^k\le k!(6emQ)^k.
\end{align*}
For the last part, decompose $g$ into its projections on
$\operatorname{span}\{u,v\}$ and its orthogonal complement.
The latter is independent of $I(g)$, and its mixed moments with
the first projection vanish. The correction is consequently
supported on a subspace of dimension at most two. Moreover, $0\preceq\mathbb E[gg^\top I(g)]\preceq \mathbf{I}_m$ and $-\tfrac12\chi(u^\top v)\mathbf{I}_m
 \preceq\boldsymbol{\mathcal R}(u,v)
 \preceq[1-\tfrac12\chi(u^\top v)]\mathbf{I}_m$, which proves $\|\boldsymbol{\mathcal R}\|_{\rm op}\le1$.\looseness=-1
\end{proof}

For later use, $x,y\in[-1,1]$ satisfy
\begin{equation}
 |\chi(x)-\chi(y)|\le\sqrt{|x-y|/2}.
 \label{eq:iso-gate-holder}
\end{equation}
Indeed, with $s=|\arccos x-\arccos y|$, one has
$|x-y|\ge2\sin^2(s/2)\ge2s^2/\pi^2$.

\begin{lemma}[Normalized Gaussian output comparison]
\label{lem:e6-output-comparison}
Draw a $d$ by $m$ matrix $\mathbf G$ with independent Gaussian entries of variance $1/d$ and mean zero. Condition on a finite family
$\mathcal K$ of at most $4(nN)^2L$ real matrices, independent of $\mathbf{G}$,
with $\|\mathbf{K}\|_{\rm op}\le Q$ for every $\mathbf{K}\in\mathcal K$.
Let $\eta\in(0,1)$, $s=\log(16/\eta)$, $t\ge d+s$, and
$m\ge256t$.
Except with probability $8(nN)^2L9^{2d}e^{-t}+2e^{-s}$, for all of $\mathcal K$,
\begin{align*}
 \left\|\frac{\mathbf{G}\mathbf{K}\mathbf{G}^\top}{\|\mathbf{G}\|_{\rm op}^2}
           -\frac{\operatorname{tr}\mathbf{K}}{m}\mathbf{I}_d\right\|_{\rm op}
 \le32Q\sqrt{t/m}.
\end{align*}
\end{lemma}
\begin{proof}
Take a symmetric matrix $\mathbf{A}$ and $\lambda$ with
$2|\lambda|\|\mathbf{A}\|_{\rm op}<1$. Diagonalization gives
\begin{align*}
 \mathbb E e^{\lambda(g^\top \mathbf{A}g-\operatorname{tr}\mathbf{A})}
 &=\prod_j e^{-\lambda\lambda_j(\mathbf{A})}
                      (1-2\lambda\lambda_j(\mathbf{A}))^{-1/2}\\
 &\le\exp\left(
       \frac{\lambda^2\|\mathbf{A}\|_F^2}{1-2|\lambda|\|\mathbf{A}\|_{\rm op}}
           \right).
\end{align*}
Chernoff's inequality therefore yields
\begin{align*}
 \mathbb P\{|g^\top \mathbf{A}g-\operatorname{tr}\mathbf{A}|
       >2\|\mathbf{A}\|_F\sqrt t+2\|\mathbf{A}\|_{\rm op}t\}
 &\le2e^{-t}.
\end{align*}
Fix unit vectors $x,y\in\mathbb R^d$. The scalar
$x^\top \mathbf{G}\mathbf{K}\mathbf{G}^\top y$ is a Gaussian quadratic form.
Apply the preceding estimate to its symmetrized coefficient.
Its coefficient has Frobenius norm at most $\sqrt m Q/d$,
operator norm at most $Q/d$, and mean
$(\operatorname{tr}\mathbf{K})x^\top y/d$.
Take a $1/4$-net $\mathcal N$ of the unit sphere with
$|\mathcal N|\le9^d$. The bilinear net inequality gives
$\|\mathbf{A}\|_{\rm op}\le2\max_{x,y\in\mathcal N}|x^\top \mathbf{A}y|$.
Consequently
\begin{align*}
 \mathbb P\biggl\{\exists \mathbf{K}\in\mathcal K:
   \|\mathbf{G}\mathbf{K}\mathbf{G}^\top-(\operatorname{tr}\mathbf{K})\mathbf{I}_d/d\|_{\rm op}
       >\frac{4Q}{d}(\sqrt{mt}+t)\biggr\}
 &\le \sum_{\mathbf{K}\in\mathcal K}\sum_{x,y\text{ in nets}}2e^{-t}\\
 &\le8(nN)^2L9^{2d}e^{-t}.
\end{align*}
The Gaussian operator-norm upper tail and the first-row
chi-square lower tail also imply
\begin{align*}
 \frac md(1-2\sqrt{s/m})\le\|\mathbf{G}\|_{\rm op}^2
       \le\frac1d(\sqrt m+\sqrt d+\sqrt{2s})^2
\end{align*}
with failure at most $2e^{-s}$. Writing $v=\sqrt{t/m}$,
these inequalities give
$\|\mathbf{G}\|_{\rm op}^2=(m/d)(1+e_G)$ with
$|e_G|\le8v\le1/2$. Hence, using
$|\operatorname{tr}\mathbf{K}|/m\le Q$,
\begin{align*}
 \left\|\frac{\mathbf{G}\mathbf{K}\mathbf{G}^\top}{\|\mathbf{G}\|_{\rm op}^2}
                    -\frac{\operatorname{tr}\mathbf{K}}{m}\mathbf{I}_d\right\|_{\rm op}
 &\le \frac{4Q(v+v^2)}{|1+e_G|}
       +\frac{|e_G|}{|1+e_G|}\frac{|\operatorname{tr}\mathbf{K}|}{m}\\
 &\le8Q(v+v^2)+16Qv\le32Qv,
\end{align*}
which completes the proof of the lemma.
\end{proof}

\textbf{Private Gaussian coordinates in the first trained layer.}
Condition on the frozen first-layer feature matrix
$\mathbf{Q}=[q_p]_{p=1}^{nN}\in\mathbb R^{m\times(nN)}$, and fix a target
group $I\subseteq[nN]$ of cardinality $N$. Let $\boldsymbol{\Pi}_{-I}$ denote
orthogonal projection onto $\operatorname{span}\{q_p:p\notin I\}$,
and set $\mathbf{U}=\mathbf{Q}_I^T(\mathbf{I}_m-\boldsymbol{\Pi}_{-I})\mathbf{Q}_I$.

\begin{lemma}[An exact private-coordinate dilation]
\label{lem:pidr-private-dilation}
Suppose $\mathbf{U}\succeq v \mathbf{I}_N$ for some $v>0$, and
$m-\operatorname{rank}(\mathbf{Q})\ge N$. There is a matrix
$\mathbf{V}\in\mathbb R^{m\times N}$ with orthonormal columns satisfying
\begin{equation}
 \mathbf{V}^T\mathbf{Q}_I=\sqrt v\,\mathbf{I}_N,\qquad \mathbf{V}^T\mathbf{Q}_{-I}=0.
 \label{eq:pidr-private-coordinates}
\end{equation}
Consequently $\boldsymbol{\Pi}=\mathbf{V}\mathbf{V}^T$ is an orthogonal projection and
\begin{equation}
 q_p^T\boldsymbol{\Pi} q_q=v\,\mathbf1_{\{p=q\in I\}}.
 \label{eq:pidr-diagonal-compression}
\end{equation}
For a standard Gaussian row $g\in\mathbb R^m$, the reflection
$\Phi(g)=(\mathbf{I}_m-2\boldsymbol{\Pi})g$ preserves its Gaussian law and fixes
$g^Tq_p$ exactly for every $p\notin I$. If $p\in I$, then
\begin{align*}
 g^Tq_p=\sqrt v\,\xi_p+h_p,\qquad
 \Phi(g)^Tq_p=-\sqrt v\,\xi_p+h_p,
\end{align*}
where the $\xi_p$, $p\in I$, are independent standard Gaussians,
independent of the entire array $(h_p)_{p=1}^{nN}$ and all outside-group
preactivations. The transformation acts on the actual Gaussian row and introduces no auxiliary randomness.
\end{lemma}

\begin{proof}
Let $\mathbf{C}=(\mathbf{I}_m-\boldsymbol{\Pi}_{-I})\mathbf{Q}_I$ and
$\mathbf{V}_0=\sqrt v\,\mathbf{C} \mathbf{U}^{-1}$. Then, we have that
$\mathbf{V}_0^T\mathbf{Q}_I=\sqrt v\,\mathbf{I}_N$, $\mathbf{V}_0^T\mathbf{Q}_{-I}=0$,
and $\mathbf{V}_0^T\mathbf{V}_0=v\mathbf{U}^{-1}\preceq \mathbf{I}_N$.
Every column of $\mathbf{C}$, hence of $\mathbf{V}_0$, lies in
$\operatorname{span}(\mathbf{Q})$. Choose $\mathbf{Z}\in\mathbb R^{m\times N}$
with orthonormal columns in $\operatorname{span}(\mathbf{Q})^\perp$, and set
\begin{align*}
 \mathbf{V}=\mathbf{V}_0+\mathbf{Z}(\mathbf{I}_N-v\mathbf{U}^{-1})^{1/2}.
\end{align*}
Choosing $\mathbf Z$ by Gram--Schmidt on the projected coordinate vectors makes the construction Borel measurable in $\mathbf Q$, so the reflections below are measurable initialization maps (the identity outside the feature event).
The two summands are orthogonal, so $\mathbf{V}^T\mathbf{V}=\mathbf{I}_N$, while the added
summand is orthogonal to every column of $\mathbf{Q}$. This proves
\eqref{eq:pidr-private-coordinates} and
\eqref{eq:pidr-diagonal-compression}.
Decompose $g=\mathbf{V}\xi+g_\perp$. Orthogonal Gaussian projections give
$\xi\sim N(0,\mathbf{I}_N)$ independent of $g_\perp$.
Take $h_p=g_\perp^Tq_p$, and then we may verify that the asserted formulas follow immediately.
\end{proof}

Reflect each initialized row of the \emph{first trained hidden matrix}
independently with probability $1/2$, using this fixed projection.
Thus $\mathbf{W}_1'=\mathbf{W}_1-2\boldsymbol{\Pi}_M\mathbf{W}_1\boldsymbol{\Pi}$, where $\boldsymbol{\Pi}_M$ selects the
Bernoulli-reflected rows. All subsequent hidden matrices and the
normalized output $\mathbf{W}_{L+1}=a_{\rm out}\mathbf{G}/\|\mathbf{G}\|_{\rm op}$ are shared
between the two initial networks. The row involutions commute and preserve the initialization law.

For every outside-group input the two networks have the same preactivations and activations at every trained layer. Since no trained matrix precedes $\mathbf W_1$ and the backward derivative for $\mathbf W_1$ involves only $\mathbf W_2,\ldots,\mathbf W_L$, their Jacobians with respect to all trained matrices also agree there. The difference of the full Jacobians is therefore supported on the target group's output coordinates.

\textbf{The diagonal reflected variance over depth.}
Write $r_p=\|q_p\|>0$, and use $f,\chi$ from \eqref{eq:iso-scalar-maps}.
The two initial networks have the same marginal Gaussian law.
For distinct observations $p\ne q$, their cross-network covariance
also has the same scalar recursion as the marginal covariance.
Indeed, \eqref{eq:pidr-diagonal-compression} gives
$q_p^T(\mathbf{I}_m-2\boldsymbol{\Pi})q_q=q_p^Tq_q$, and both vector norms are
unchanged by reflection. Thus both the first trained-layer ReLU
covariance and its gate-intersection probability have the same
expectation in reflected and unreflected rows. Subsequent layers
use the same fresh Gaussian matrices in the two networks, so
the ordinary $f$ and $\chi$ recursions continue to agree for
every distinct pair.

For a target observation $p\in I$, let $s_p=v/r_p^2\in(0,1]$.
The cross-network correlation after the first trained ReLU and
the separate first trained-layer gate factor are respectively
\begin{align*}
 c_{p,1}=\frac{1+f(1-2s_p)}2,\qquad
 d_{p,1}=\frac{1+\chi(1-2s_p)}2\end{align*} and \begin{align*} c_{p,j}=f^{\circ(j-1)}(c_{p,1}), \end{align*} for $j\geq 1$. In particular $d_{p,1}$ must not be replaced by $\chi(c_{p,1})$.

The deterministic cross-network full-Jacobian covariance on the
diagonal, under the normalized output convention, is
\begin{align*}
 \frac{a_{\rm out}^2r_p^2}{2}
 \left[
 d_{p,1}\prod_{b=2}^L\chi(c_{p,b-1})
 +\sum_{\ell=2}^L c_{p,\ell-1}
                    \prod_{b=\ell}^L\chi(c_{p,b-1})
 \right]\mathbf{I}_d.
\end{align*}
The first term comes from $\mathbf W_1$, whose predecessor is $q_p$. For $\ell\ge2$ the predecessor has correlation $c_{p,\ell-1}$, and the gate-trace recursion gives the product. Each marginal diagonal is $a_{\rm out}^2r_p^2(L/2)\mathbf I_d$.

\begin{lemma}[Depth-uniform diagonal difference signal]
\label{lem:pidr-diagonal-deficit}
For $0<s\le1$, define $c_1=(1+f(1-2s))/2$,
$d_1=(1+\chi(1-2s))/2$, and $c_j=f^{\circ(j-1)}(c_1)$.
For every integer $L\ge1$,
\begin{equation}
 \Delta_L(s):=\frac14\left[
 L-d_1\prod_{b=2}^L\chi(c_{b-1})
       -\sum_{\ell=2}^L c_{\ell-1}
                    \prod_{b=\ell}^L\chi(c_{b-1})\right]
 \ge\frac{L\sqrt s}{96\pi}.
 \label{eq:pidr-deficit-bound}
\end{equation}
Thus the deterministic covariance of
$\mathbf{D}_0=(\mathbf{J}_0-\mathbf{J}'_0)/2$ is diagonal on target-group observations.
Its unweighted block at $p\in I$ is
$a_{\rm out}^2r_p^2\Delta_L(s_p)\mathbf{I}_d$ and obeys
\begin{align*}
 a_{\rm out}^2r_p^2\Delta_L(s_p)
 \ge\frac{a_{\rm out}^2Lr_p\sqrt v}{96\pi}.
\end{align*}
All other deterministic blocks vanish.
\end{lemma}

\begin{proof}
First suppose $L=1$. Since
$\arccos(1-2s)\ge2\sqrt s$,
\begin{align*}
 \Delta_1(s)=\frac{1-d_1}{4}
      =\frac{\arccos(1-2s)}{8\pi}
      \ge\frac{\sqrt s}{4\pi}.
\end{align*}
Now let $L\ge2$, and write $\delta=1-c_1$.
Convexity of $f$ and its endpoint values $f(-1)=0$, $f(1)=1$
give $f(c)\le(1+c)/2$. Hence, $s/2\le\delta\le1/2$. So, for $0\le q\le1$,
\begin{align*}
 0\le f(1-q)-(1-q)
 =\frac1\pi\int_0^q\arccos(1-z)\,\mathrm{d}z
 \le\frac{\sqrt2}{3}q^{3/2}\le\frac12q^{3/2}.
\end{align*}
Let $q_j=1-f^{\circ j}(c_1)$. Then $0<q_j\le\delta\le1/2$
and $q_{j+1}\ge q_j(1-\sqrt{q_j}/2)$.
For $0\le u\le1/2$, $(1-u)^{-1/2}\le1+u$.
It follows then that $q_{j+1}^{-1/2}\le q_j^{-1/2}+1/2$ and $q_j\ge\frac\delta{(1+j\sqrt\delta)^2}.$

Since $\arccos(1-q)\ge\sqrt{2q}$, for $2\le b\le L$,
\begin{align*}
 1-\chi(c_{b-1})
 \ge\frac{\sqrt{2\delta}}{\pi[1+(b-2)\sqrt\delta]}
 \ge\frac{\sqrt{2\delta}}{\pi(1+L\sqrt\delta)}.
\end{align*}
For $2\le\ell\le\lfloor L/2\rfloor+1$, the backward product
contains at least $L/2$ such factors. Consequently
\begin{align}
 1-\prod_{b=\ell}^L\chi(c_{b-1})
 &\ge1-\exp\left[-\frac{L\sqrt{2\delta}}
                            {2\pi(1+L\sqrt\delta)}\right]\notag\\
 &\ge\frac{L\sqrt{2\delta}}{4\pi(1+L\sqrt\delta)}.
 \label{eq:pidr-backward-deficit}
\end{align}
The exponent is at most $\sqrt2/(2\pi)<1$, so the last step
uses $1-e^{-x}\ge x/2$.
Every summand deficit in \eqref{eq:pidr-deficit-bound} is
nonnegative. Since $c_{\ell-1}\le1$, keep the
$\lfloor L/2\rfloor\ge L/3$ terms bounded in
\eqref{eq:pidr-backward-deficit} to get
\begin{align*}
 \Delta_L(s)\ge
 \frac{L^2\sqrt{2\delta}}{48\pi(1+L\sqrt\delta)}
 \ge\frac{L\sqrt s}{96\pi}.
\end{align*}
The final step uses $L/(1+L\sqrt\delta)\ge1/2$ and $2\delta\ge s$. The covariance of $\mathbf D_0$ is the sum of the two marginals minus twice the cross covariance, divided by four. Distinct-observation recursions coincide, and outside the target group the Jacobian difference vanishes exactly.
\end{proof}

\textbf{Finite-width comparison of the reflected initializations.}
Fix nonzero predecessor features $q_p\in\mathbb R^m$,
$p\in[nN]$, weights $w_p\ge0$ with $\sum_pw_p=1$, and an
orthogonal projector $\boldsymbol{\Pi}$ on $\mathbb R^m$. Let
$r_p=\|q_p\|$, $c_{pq}=\langle q_p,q_q\rangle/(r_pr_q)$,
$H^2=\sum_pw_pr_p^2$, and $\mathbf{T}=\mathbf{I}-2\boldsymbol{\Pi}$.
Initialize $\mathbf{W}_1^0$ with independent $\mathcal N(0,2/m)$ entries.
Independently draw $I_r\sim\operatorname{Bernoulli}(p_{\rm mask})$,
$0\le p_{\rm mask}\le1$, and set
$(\mathbf{W}_1^1)_{r,:}=(\mathbf{W}_1^0)_{r,:}\mathbf{T}^{I_r}$.
All later matrices $\mathbf{W}_2,\ldots,\mathbf{W}_L$ are shared by the two
branches and have independent $\mathcal N(0,2/m)$ entries.
The common output is $\mathbf{W}_{L+1}=a_{\rm out}\mathbf{G}/\|\mathbf{G}\|_{\rm op}$, with independent
$\mathbf{G}_{sr}\sim\mathcal N(0,1/d)$.
The first-layer mask and all Gaussian matrices are independent.

For $\alpha\in\{0,1\}$, let $q^\alpha_{p,0}=q_p$ and
$q^\alpha_{p,b}=\operatorname{ReLU}(\mathbf{W}_b^\alpha
q^\alpha_{p,b-1})$, where $\mathbf{W}_b^\alpha=\mathbf{W}_b$ for $b\ge2$.
Let $\mathbf{J}^\alpha$ be the prediction Jacobian of
$(\sqrt{w_p}\mathbf{W}_{L+1}q^\alpha_{p,L})_p$ with respect to all $L$
trainable matrices, evaluated at that branch's initialized
parameter values. Both Jacobians use the same ordinary matrix
coordinate spaces, so $\mathbf J^1$ is not the derivative of the reflected prediction with respect to $\mathbf W_1^0$.

\textbf{The exact deterministic cross recursion.}
Use $f,\chi$ from \eqref{eq:iso-scalar-maps}, and define
\begin{align*}
 \widetilde c_{pq}
 :=\frac{\langle q_p,\mathbf{T}q_q\rangle}{r_pr_q}
 =c_{pq}-\frac{2\langle q_p,\boldsymbol{\Pi} q_q\rangle}{r_pr_q}.
\end{align*}
This is the correlation of $q_p$ and $\mathbf{T}q_q$, hence belongs to
$[-1,1]$. For a pair $(\alpha,p),(\beta,q)$, define
\begin{align}
 C^{\alpha\beta}_{pq,0}&=c_{pq},\notag\\
 C^{\alpha\beta}_{pq,1}
 &=\begin{cases}
 f(c_{pq}),&\alpha=\beta,\\
 (1-p_{\rm mask})f(c_{pq})+
            p_{\rm mask}f(\widetilde c_{pq}),&\alpha\ne\beta,
 \end{cases}\notag\\
 \gamma^{\alpha\beta}_{pq,1}
 &=\begin{cases}
 \chi(c_{pq}),&\alpha=\beta,\\
 (1-p_{\rm mask})\chi(c_{pq})+
            p_{\rm mask}\chi(\widetilde c_{pq}),&\alpha\ne\beta,
 \end{cases}\notag\\
 C^{\alpha\beta}_{pq,b}&=f(C^{\alpha\beta}_{pq,b-1}),\qquad
 \gamma^{\alpha\beta}_{pq,b}=\chi(C^{\alpha\beta}_{pq,b-1})
                    \quad(b\ge2).
 \label{eq:cfi-cross-recursion}
\end{align}
The distinct first-layer $f$ and $\chi$ mixtures are essential:
one cannot replace the first gate mixture by $\chi$ applied to
the mixed first-layer feature correlation.
Define scalar $(nN)\times(nN)$ matrices
\begin{equation}
 \overline{\mathbf K}^{\alpha\beta}_{pq}
 =\frac{\sqrt{w_pw_q}\,r_pr_q}{2}
       \sum_{\ell=1}^L C^{\alpha\beta}_{pq,\ell-1}
                  \prod_{b=\ell}^L\gamma^{\alpha\beta}_{pq,b}.
 \label{eq:cfi-reference-block}
\end{equation}
The two marginal matrices are identical:
$\overline{\mathbf K}^{00}=\overline{\mathbf K}^{11}$.

For each branch define, for $b>\ell$, the gate products by
\begin{align*}
 \mathbf{R}^\alpha_{p,\ell\to\ell}&=\mathbf{D}^\alpha_{p,\ell},\\
 \mathbf{R}^\alpha_{p,\ell\to b}
 &=\mathbf{D}^\alpha_{p,b}\mathbf{W}_b\cdots \mathbf{D}^\alpha_{p,\ell+1}
 \mathbf{W}_{\ell+1}\mathbf{D}^\alpha_{p,\ell}
\end{align*}
Suppose the two-branch product event
\begin{equation}
 \mathcal E_{\rm pr}^{(2)}=
 \{\|\mathbf{R}^\alpha_{p,\ell\to b}\|_{\rm op}
          \le C_{\rm pr}\sqrt{L+1}
     \text{ for all }\alpha,p,1\le\ell\le b\le L\}
 \label{eq:cfi-product-event}
\end{equation}
has failure probability at most $\eta_{\rm pr}^{(2)}$ under the raw Gaussian law,
where $C_{\rm pr}\ge1$ is deterministic.

\begin{lemma}[A coupled initialized isotropic comparison]
\label{lem:cfi-coupled-comparison}
Let $\eta\in(0,1)$ and define
$\tau=2d\log9+\log\frac{512(nN)^2(L+1)^2}{\eta}$ and $v=\sqrt{\tau/m}$. Then, let $\delta=128v,Q_{\rm pr}=C_{\rm pr}^2(L+1),
 z_*=\sqrt{3(L+1)\delta/2},
 \Delta=Lz_*/2+256LQ_{\rm pr}v+4LQ_{\rm pr}/m$ and $\epsilon_{\rm cp}
 =L[3(L+1)\delta+2\Delta+64Q_{\rm pr}v]$.
 
If $m\ge[512(L+1)]^2\tau$, then with  probability at least
$1-\eta_{\rm pr}^{(2)}-\eta$, simultaneously for all
$\alpha,\beta\in\{0,1\}$,
\begin{align}
 \|\mathbf{J}^\alpha(\mathbf{J}^\beta)^\top
             -a_{\rm out}^2(\overline{\mathbf K}^{\alpha\beta}\otimes \mathbf{I}_d)\|_{\rm op}
 &\le a_{\rm out}^2H^2\epsilon_{\rm cp},
 \label{eq:cfi-four-comparisons}\\
 \epsilon_{\rm cp}
 &\le2048C_{\rm pr}^2(L+1)^3(\tau/m)^{1/4}.
 \label{eq:cfi-polynomial-error}
\end{align}
Consequently, for $\mathbf{D}=(\mathbf{J}^0-\mathbf{J}^1)/2$ and
$\overline{\mathbf K}_D=(\overline{\mathbf K}^{00}+\overline{\mathbf K}^{11}
                 -\overline{\mathbf K}^{01}-\overline{\mathbf K}^{10})/4$,
\begin{align}
 \|\mathbf{D}\mathbf{D}^\top-a_{\rm out}^2(\overline{\mathbf K}_D\otimes \mathbf{I}_d)\|_{\rm op}
       &\le a_{\rm out}^2H^2\epsilon_{\rm cp},\notag\\
 \|\mathbf{J}^0(\mathbf{J}^0)^\top-\mathbf{J}^1(\mathbf{J}^1)^\top\|_{\rm op}
       &\le2a_{\rm out}^2H^2\epsilon_{\rm cp}.
 \label{eq:cfi-difference-and-marginals}
\end{align}
\end{lemma}

\begin{proof}
We first control the $2nN$ forward features, then their mixed
backward traces, and finally the common Gaussian output. The first
trained layer is handled using its exact Bernoulli mixture law.

\emph{First-layer forward estimates.}
Conditional on $I_r=0$ or $1$, each normalized cross-branch row
product has the form
$Y=2\operatorname{ReLU}(g^\top u)\operatorname{ReLU}(g^\top v)$
for two unit vectors, with correlation $c_{pq}$ or
$\widetilde c_{pq}$. Thus its mean is exactly the first-layer
$f$ mixture in \eqref{eq:cfi-cross-recursion}. In the same-branch
case orthogonality of $\mathbf{T}$ leaves the correlation equal to $c_{pq}$.
Across row indices these mixture variables are independent.
The bound $Y\le(g^\top u)^2+(g^\top v)^2$ gives
$\mathbb E|Y-\mathbb EY|^s\le s!(8e)^s$ for integers $s\ge2$,
including after averaging over the independent mask. Hence the scalar Bernstein
estimate \eqref{eq:iso-scalar-bernstein} gives error at most
$\delta=128\sqrt{\tau/m}$ for every normalized forward average.
Each branch's squared norms have expectation-preserving multiplier
one, as its rows keep the Gaussian marginal law.

\emph{Later forward estimates.}
For $b\ge2$, condition on the full coupled history through $b-1$,
including the mask. The common $\mathbf{W}_b$ has fresh independent
Gaussian rows. The ordinary conditional ReLU covariance is
$f(c_{\rm emp})$ for each pair in the $2nN$-feature batch.
Apply the estimates on the measurable prefix event of positive
predecessor norms. A first failed estimate occurs while this prefix
event still holds, so its conditional failure is at most $2e^{-\tau}$. Successful diagonal estimates imply all needed norms
remain positive. Since $f$ is $1$-Lipschitz and
$(L+1)\delta\le1/4$, simultaneously, we have that for $1\leq b\leq L$, $|c^{\alpha\beta}_{pq,b}-C^{\alpha\beta}_{pq,b}|\le3b\delta$, and 
\begin{align}\|q^\alpha_{p,b}\|\|q^\beta_{q,b}\|\le2r_pr_q,\qquad 
 |\langle q^\alpha_{p,b},q^\beta_{q,b}\rangle -r_pr_qC^{\alpha\beta}_{pq,b}|\le6(L+1)\delta r_pr_q.
 \label{eq:cfi-forward-error}
\end{align}
For $b=0$ the inner products are exact. Indeed, for each branch the successful diagonal estimates give
\begin{align*}
 (1-\delta)^b
 &\le\frac{\|q^\alpha_{p,b}\|^2}{r_p^2}\le(1+\delta)^b,\end{align*}and thus, $|\frac{\|q^\alpha_{p,b}\|\|q^\beta_{q,b}\|}{r_pr_q}-1|
 \le2(L+1)\delta$, so
\begin{align*}\left|c^{\alpha\beta}_{pq,1}-C^{\alpha\beta}_{pq,1}\right|
 &\le\frac{2\delta}{1-\delta}\le3\delta,
 \end{align*} and \begin{align*}
 \left|c^{\alpha\beta}_{pq,b}-C^{\alpha\beta}_{pq,b}\right|
 &\le3\delta+
     \left|f(c^{\alpha\beta}_{pq,b-1})-f(C^{\alpha\beta}_{pq,b-1})\right|\le3\delta+3(b-1)\delta=3b\delta.
\end{align*}
Combining the correlation and norm-ratio errors proves the final
line of \eqref{eq:cfi-forward-error}.

\emph{Initial traces and their fresh-row propagation.}
For $\ell=1$, the trace
$m^{-1}\operatorname{tr}(\mathbf{D}^\alpha_{p,1}\mathbf{D}^\beta_{q,1})$ is an
average of independent Bernoulli variables of mean
$\gamma^{\alpha\beta}_{pq,1}/2$.
Its error is at most $\sqrt{\tau/(2m)}$ except with probability
$2e^{-\tau}$. This is the second, gate-mixture modification
at the first layer. For $\ell\ge2$, the initial trace is a
conditional Bernoulli average of mean
$\chi(c^{\alpha\beta}_{pq,\ell-1})/2$ under the fresh common
$\mathbf{W}_\ell$.

For $b>\ell$, let
$\mathbf{K}_{b-1}=\mathbf{R}^\alpha_{p,\ell\to b-1}
              (\mathbf{R}^\beta_{q,\ell\to b-1})^\top$.
Here necessarily $b\ge2$, so the same fresh Gaussian row $g_r$
is used in both factors. Consequently the trace recursion is
\begin{align*}
 t_b&=\frac2{m^2}\sum_{r=1}^m
  \mathbf1_{\{g_r^\top q^\alpha_{p,b-1}>0,g_r^\top q^\beta_{q,b-1}>0\}}
                   g_r^\top \mathbf{K}_{b-1}g_r,\end{align*}
                   and 
$\mathbb E[t_b\mid\text{coupled history through }b-1]
 =\chi(c^{\alpha\beta}_{pq,b-1})t_{b-1}
                +\frac2m\operatorname{tr}(\mathbf{K}_{b-1}\boldsymbol{\mathcal R})$,
where the rank-two correction satisfies
$\operatorname{rank}\boldsymbol{\mathcal R}\le2$ and
$\|\boldsymbol{\mathcal R}\|_{\rm op}\le1$, as proved in
\eqref{eq:iso-rank-two}. On the two-branch prefix product event,
$\|\mathbf{K}_{b-1}\|_{\rm op}\le Q_{\rm pr}$.
The gated quadratic concentration in
\eqref{eq:iso-quadratic-moments} therefore gives the step error
$256Q_{\rm pr}v+4Q_{\rm pr}/m$.
All bounds hold on measurable prefix events.

For $b\ge2$, the gate H\"older inequality
\eqref{eq:iso-gate-holder} and \eqref{eq:cfi-forward-error}
bound the deterministic gate mismatch by $z_*$.
At $b=1$ the specified mixture mean is exact.
Write $\bar t_b=\tfrac12\prod_{r=\ell}^b
\gamma^{\alpha\beta}_{pq,r}$. Its values lie in $[0,1/2]$,
and all its multipliers lie in $[0,1]$. The preceding estimates give
\begin{align*}
 |t_b-\bar t_b|
 &\le |t_{b-1}-\bar t_{b-1}|+z_*/2
                         +256Q_{\rm pr}v+4Q_{\rm pr}/m,\\
 |t_L-\bar t_L|
 &\le \sum_{b=\ell}^L
          [z_*/2+256Q_{\rm pr}v+4Q_{\rm pr}/m]\\
 &\le Lz_*/2+256LQ_{\rm pr}v+4LQ_{\rm pr}/m=\Delta.
\end{align*}
The initial Bernoulli error is at most $v/\sqrt2$ and is
included in the first $256Q_{\rm pr}v$ summand. Therefore
\begin{align*}
 \left|\frac1m\operatorname{tr}
   \bigl(\mathbf{R}^\alpha_{p,\ell\to L}
            (\mathbf{R}^\beta_{q,\ell\to L})^\top\bigr)
   -\frac12\prod_{b=\ell}^L\gamma^{\alpha\beta}_{pq,b}\right|
 \le\Delta.
\end{align*}

\emph{The common output and operator assembly.}
Condition on both hidden networks and the mask. Each mixed product
$\mathbf{K}=\mathbf{R}^\alpha_{p,\ell\to L}(\mathbf{R}^\beta_{q,\ell\to L})^\top$
is now fixed, with $\|\mathbf{K}\|_{\rm op}\le Q_{\rm pr}$ and
$\|\mathbf{K}\|_F\le\sqrt mQ_{\rm pr}$ on
$\mathcal E_{\rm pr}^{(2)}$.
Lemma~\ref{lem:e6-output-comparison}, applied conditionally
to the mixed family and its common normalizer, gives
\begin{align*}
 \left\|\frac{\mathbf{G}\mathbf{K}\mathbf{G}^\top}{\|\mathbf{G}\|_{\rm op}^2}
                    -\frac{\operatorname{tr}\mathbf{K}}{m}\mathbf{I}_d\right\|_{\rm op}
 \le32Q_{\rm pr}v.
\end{align*}

The exact cross-Jacobian blocks, in the ordinary parameter
coordinates specified above, are
\begin{align*}
 (\mathbf{J}^\alpha(\mathbf{J}^\beta)^\top)_{pq}
 =a_{\rm out}^2\sqrt{w_pw_q}\sum_{\ell=1}^L
 \langle q^\alpha_{p,\ell-1},q^\beta_{q,\ell-1}\rangle
       \frac{\mathbf{G} \mathbf{R}^\alpha_{p,\ell\to L}
                   (\mathbf{R}^\beta_{q,\ell\to L})^\top \mathbf{G}^\top}
                    {\|\mathbf{G}\|_{\rm op}^2}.
\end{align*}
Let $\mathbf{A}=\mathbf{J}^\alpha(\mathbf{J}^\beta)^\top-
a_{\rm out}^2(\overline{\mathbf K}^{\alpha\beta}\otimes \mathbf{I}_d)$.
The forward, trace, and output estimates imply
\begin{align*}
 \|\mathbf{A}_{pq}\|_{\rm op}
 &\le a_{\rm out}^2\sqrt{w_pw_q}r_pr_q\epsilon_{\rm cp},\\
 |x^\top \mathbf{A}y|
 &\le\sum_{p,q}\|x_p\|\|\mathbf{A}_{pq}\|_{\rm op}\|y_q\|\\
 &\le a_{\rm out}^2\epsilon_{\rm cp}
     \left(\sum_p\sqrt{w_p}r_p\|x_p\|\right)
     \left(\sum_q\sqrt{w_q}r_q\|y_q\|\right)\\
 &\le a_{\rm out}^2H^2\epsilon_{\rm cp}\|x\|\|y\|.
\end{align*}
Taking the supremum over unit $x,y$ proves
\eqref{eq:cfi-four-comparisons}.
For the polynomial estimate, $1/m\le v\le\sqrt v$.
Substitute $Q_{\rm pr}=C_{\rm pr}^2(L+1)$ and
$z_*=8\sqrt{3(L+1)}\sqrt v$ to obtain
\begin{align*}
 \epsilon_{\rm cp}
 &=384L(L+1)v+L^2z_*+512L^2Q_{\rm pr}v
          +8L^2Q_{\rm pr}/m+64LQ_{\rm pr}v\\
 &\le(384+8\sqrt3+520+64)
          C_{\rm pr}^2(L+1)^3\sqrt v\\
 &\le2048C_{\rm pr}^2(L+1)^3(\tau/m)^{1/4}.
\end{align*}

There are $4(nN)^2L$ forward pair/layer choices. For the traces,
each of the $4(nN)^2$ pairs has
$\sum_{\ell=1}^L(L-\ell+1)=L(L+1)/2$ initial or recursive
steps. The output has $4(nN)^2L$ mixed products. With
$s=\log(16/\eta)$, the total additional failure is therefore
\begin{align*}
\sum_{\alpha,\beta,p,q}\sum_{b=1}^L2e^{-\tau}
&+\sum_{\alpha,\beta,p,q}\sum_{\ell=1}^L\sum_{b=\ell}^L2e^{-\tau}
 +8(nN)^2L9^{2d}e^{-\tau}+2e^{-s}\\
 &\quad\le[8(nN)^2L+4(nN)^2L(L+1)+8(nN)^2L9^{2d}]e^{-\tau}
                    +\eta/8\\
 &\quad=\eta\left[
   \frac{8L+4L(L+1)}{512\,9^{2d}(L+1)^2}
       +\frac{8L}{512(L+1)^2}+\frac18\right]\le\eta.
\end{align*}
Intersecting the two-branch product event adds at most
$\eta_{\rm pr}^{(2)}$ to this failure bound.
Finally expand $\mathbf{D}\mathbf{D}^\top$ as one quarter of the four cross
products. Their four error terms average to
$a_{\rm out}^2H^2\epsilon_{\rm cp}$.
Subtract the two equal deterministic marginal references for
the second claim in \eqref{eq:cfi-difference-and-marginals}.
\end{proof}

\textbf{The product event for the coupled pair.}
Conditional on $\mathbf Q$, $\mathbf W_1^1$ has the law of $\mathbf W_1^0$ and is independent of $\mathbf W_2,\ldots,\mathbf W_L$. Any product estimate for one Gaussian marginal therefore applies to each branch, and $\eta_{\rm pr}^{(2)}\le2\eta_{\rm pr}$ by a union bound. Each mixed product is bounded by the product of the two operator norms.

\begin{corollary}[Local perturbation bounds conditional on fixed features]
\label{cor:cfi-conditional-local-event}
In the fixed-$\mathbf{Q}$ setting of this subsection, let
$u_\rho=\rho^{2/3}L$, $\ell_\rho=\log(e/u_\rho)$, and
$\alpha_\rho=L\sqrt{u_\rho\ell_\rho}$.
There are universal constants $C,c,C_J,C_E,C_{\rm pr}>0$
such that, if $0<u_\rho<1$, $\alpha_\rho\le c$, and $m u_\rho\ge C[d+\log(512nNL^2/\eta_{\rm loc})]$,
where $\eta_{\rm loc}\in(0,1/2)$, then each Gaussian marginal
has an event of conditional probability at least
$1-\eta_{\rm loc}$ on which, throughout its own product-Frobenius
ball of radius $\rho$, then
\begin{align}
 \|\mathbf{J}^\alpha_\theta\|_{\rm op}
       &\le C_Ja_{\rm out}H\sqrt L,\notag\\
 \|\mathbf{J}^\alpha_\theta-\mathbf{J}^\alpha\|_{\rm op}
       &\le C_Ea_{\rm out}H\rho^{1/3}L^2\sqrt{\ell_\rho}.
 \label{eq:cfi-conditional-local-bounds}
\end{align}
This event contains the marginal product event in \eqref{eq:cfi-product-event}. For the coupled pair the two local events and \eqref{eq:cfi-four-comparisons} hold together with failure at most $2\eta_{\rm loc}+\eta$.
\end{corollary}

\begin{proof}
The proof of Lemma~\ref{lem:sharp-local-jacobian} applies to this conditional model. Normalize the fixed features as $q_p/r_p$, so that base norms are one, base perturbations vanish, no frozen input matrix is needed, and the feature-norm propagation has $L$ Gaussian transitions instead of $L+1$. The product and sparse-dispersion proofs condition on fixed preceding features and never take a net in the input space, so the width condition keeps the output dimension $d$. The small-margin counts follow conditionally at every trained layer, and the output-product bounds use $\mathbf G$ unchanged. The same support entropy, backward perturbation and samplewise Jacobian estimates therefore give, for every increment $V=(\mathbf V_1,\ldots,\mathbf V_L)$,
\begin{align*}
 \|\boldsymbol{\mathsf A}^\alpha_{p,\theta}V\|_2
 &\le C_Ja_{\rm out}r_p\sqrt L\,\|V\|_F,\\
 \|(\boldsymbol{\mathsf A}^\alpha_{p,\theta}-\boldsymbol{\mathsf A}^\alpha_{p,0})V\|_2
 &\le C_Ea_{\rm out}r_p\rho^{1/3}L^2\sqrt{\ell_\rho}\,\|V\|_F.
\end{align*}
Here $\boldsymbol{\mathsf A}^\alpha_{p,\theta}$ is the unweighted prediction
Jacobian at input $p$. The factor $r_p$ is restored by positive
homogeneity from the normalized input $q_p/r_p$.
Consequently, for $\|V\|_F=1$,
\begin{align*}
 \|\mathbf{J}^\alpha_\theta V\|_2^2
 &=\sum_pw_p\|\boldsymbol{\mathsf A}^\alpha_{p,\theta}V\|_2^2
 \le C_J^2a_{\rm out}^2L\sum_pw_pr_p^2=C_J^2a_{\rm out}^2H^2L,\\
 \|(\mathbf{J}^\alpha_\theta-\mathbf{J}^\alpha)V\|_2^2
 &=\sum_pw_p\|(\boldsymbol{\mathsf A}^\alpha_{p,\theta}
                     -\boldsymbol{\mathsf A}^\alpha_{p,0})V\|_2^2\\
 &\le C_E^2a_{\rm out}^2\rho^{2/3}L^4\ell_\rho\sum_pw_pr_p^2
 =C_E^2a_{\rm out}^2H^2\rho^{2/3}L^4\ell_\rho.
\end{align*}
Taking square roots and then the supremum over $V$ proves
\eqref{eq:cfi-conditional-local-bounds}.

The joint local event of Lemma~\ref{lem:sharp-local-jacobian} includes the initialized products, and $\mathbf R^\alpha_{p,\ell\to b}=\mathbf J^\alpha_{p;b:\ell+1}\mathbf D^\alpha_{p,\ell}$ gives the product event~\eqref{eq:cfi-product-event}. Each reflected marginal has the same conditional Gaussian law, so a union bound gives the two-event claim, and Lemma~\ref{lem:cfi-coupled-comparison} adds at most $\eta$.
\end{proof}

\textbf{Private innovations and the diagonal difference.}
If the projector satisfies
$\langle q_p,\boldsymbol{\Pi} q_q\rangle=\kappa d\,\mathbf1_{\{p=q\in i\}}$
for one fixed group $i$, then
$\widetilde c_{pq}=c_{pq}$ unless $p=q$ belongs to that group.
Thus \eqref{eq:cfi-cross-recursion} and
\eqref{eq:cfi-reference-block} imply that $(\overline{\mathbf K}_D)_{pq}=0$, unless $p=q$  belongs to group $i$.
The finite-width error is bounded by
\eqref{eq:cfi-difference-and-marginals}, while the diagonal
entries are bounded below by Lemma~\ref{lem:pidr-diagonal-deficit}.
These initialization events can be evaluated at any pair of actual
residual arrays. The local event controls their current Jacobians.

\textbf{Probability of non-cancellation under row reflection.}
Let $X\sim\mu$ be the complete raw initialization. Suppose
$\Phi_1,\ldots,\Phi_b$ are commuting measurable involutions
preserving $\mu$. For $s\in\{0,1\}^b$, write
$\Phi_s=\Phi_1^{s_1}\cdots\Phi_b^{s_b}$.
The fixed-group private-coordinate row reflections above satisfy
these hypotheses conditional on the frozen feature matrix.

Let $M=(M_1,\ldots,M_b)$ be independent of $X$, with independent
$M_r\sim\operatorname{Bernoulli}(p_r)$ and $0\le p_r\le1/2$.
The reflected initialization is $X'=\Phi_M X$. Both seeds run
the projected GD algorithm. Its current-state map
$T_k$ can be nonlinear and noninjective.

\begin{lemma}[A random reflected pair detects squared bad mass]
\label{lem:rrba-squared-mass}
For every measurable event $B$ of the initial seed, including an
event defined through its actual GD output,
\begin{equation}
 \mathbb P\{X\in B,\ \Phi_MX\in B\}\ge\mu(B)^2.
 \label{eq:rrba-positive-pairing}
\end{equation}
More precisely, if $\mathcal I$ is the sigma-field invariant under
all the $\Phi_r$, then the left side is at least
$\mathbb E[\mathbb P(B\mid\mathcal I)^2]$.
When all $p_r=1/2$, equality holds in this stronger bound.
\end{lemma}

\begin{proof}
Let $f=\mathbf1_B$ and, for a fixed seed $x$, define the finite
cube function $f_x(s)=f(\Phi_sx)$. Averaging over an additional
uniform cube point $S$, invariance of $\mu$ gives
\begin{equation}
 \mathbb E[f(X)f(\Phi_MX)]
   =\mathbb E_X\mathbb E_{S,M}[f_X(S)f_X(S\mathbin\oplus M)].
 \label{eq:rrba-orbit-average}
\end{equation}
Expand $f_x$ in Walsh characters
$\chi_A(s)=(-1)^{\sum_{r\in A}s_r}$, $A\subseteq[b]$.
Their orthogonality under uniform $S$ gives $\mathbb E_S[\chi_A(S)\chi_B(S\mathbin\oplus M)]=\chi_B(M)\mathbb E_S[\chi_A(S)\chi_B(S)]
   =\mathbf1_{\{A=B\}}\chi_A(M)$. So,
\begin{align*}
 \mathbb E_M\chi_A(M)
 &=\prod_{r\in A}\mathbb E(-1)^{M_r}
   =\prod_{r\in A}(1-2p_r).
\end{align*}
Thus,
\begin{equation}
 \mathbb E_{S,M}[f_x(S)f_x(S\mathbin\oplus M)]
 =\sum_{A\subseteq[b]}\widehat f_x(A)^2
                         \prod_{r\in A}(1-2p_r)
 \ge\widehat f_x(\varnothing)^2.
 \label{eq:rrba-walsh-noise}
\end{equation}
Every coefficient product is nonnegative. The orbit average
$\widehat f_X(\varnothing)=2^{-b}\sum_sf(\Phi_sX)$ is invariant.
For every bounded $\mathcal I$-measurable $h$,
\begin{align*}
 \mathbb E[h(X)\widehat f_X(\varnothing)]
 &=2^{-b}\sum_s\mathbb E[h(X)f(\Phi_sX)]\\
 &=2^{-b}\sum_s\mathbb E[h(\Phi_sX)f(\Phi_sX)]
 =\mathbb E[h(X)f(X)].
\end{align*}
Thus $\widehat f_X(\varnothing)=\mathbb E[f\mid\mathcal I]$.
Equations \eqref{eq:rrba-orbit-average}--\eqref{eq:rrba-walsh-noise}
prove the stronger statement; Jensen's inequality proves
\eqref{eq:rrba-positive-pairing}. If every $p_r=1/2$, only
$A=\varnothing$ remains in the Walsh sum, giving equality.
\end{proof}

Now, for two initialized networks let $\mathbf{J}_0,\mathbf{J}_1$ be their weighted
prediction Jacobians, in the same parameter coordinates. Set
$\mathbf{S}=(\mathbf{J}_0+\mathbf{J}_1)/2$ and $\mathbf{D}=(\mathbf{J}_0-\mathbf{J}_1)/2$. At two possibly different
current parameter states, let $e_0,e_1$ be the actual weighted
residuals, and let $u=(e_0+e_1)/2$, $v=(e_0-e_1)/2$, and
$\overline{\mathcal L}=(\|e_0\|^2+\|e_1\|^2)/2$.
The initialization and residuals may have arbitrary dependence.

\begin{lemma}[Full-gradient reflection identity]
\label{lem:fjr-compensation}
For $\widetilde g_s=2\mathbf{J}_s^\top e_s$, one has
\begin{align}
 \frac{\|\widetilde g_0\|^2+\|\widetilde g_1\|^2}{2}
 &=4\left\{\|\mathbf{S}^\top u\|^2+\|\mathbf{S}^\top v\|^2
       +\|\mathbf{D}^\top u\|^2+\|\mathbf{D}^\top v\|^2
       +2u^\top(\mathbf{S}\mathbf{D}^\top+\mathbf{D}\mathbf{S}^\top)v\right\},\notag\\
 \mathbf{S}\mathbf{D}^\top+\mathbf{D}\mathbf{S}^\top&=\frac12(\mathbf{J}_0\mathbf{J}_0^\top-\mathbf{J}_1\mathbf{J}_1^\top).
 \label{eq:fjr-exact-identity}
\end{align}
Suppose $\|\mathbf{J}_0\mathbf{J}_0^\top-\mathbf{J}_1\mathbf{J}_1^\top\|_{\rm op}\le2\tau$ and
\begin{equation}
 \|\mathbf{D}^\top u\|^2+\|\mathbf{D}^\top v\|^2
                  \ge\nu\overline{\mathcal L},
 \label{eq:fjr-reflected-signal}
\end{equation}
where $\nu\ge\tau\ge0$. If the two actual current Jacobians
$\boldsymbol{\mathsf J}_s$ obey $\|\boldsymbol{\mathsf J}_s-\mathbf{J}_s\|_{\rm op}\le\varepsilon$
and $g_s=2\boldsymbol{\mathsf J}_s^\top e_s$, then
\begin{align*}
 \frac{\|g_0\|^2+\|g_1\|^2}{2}
 \ge4[\sqrt{\nu-\tau}-\varepsilon]_+^2
                              \overline{\mathcal L}.
\end{align*}
\end{lemma}

\begin{proof}
Write
$\mathbf{J}_0^\top e_0=(\mathbf{S}^\top u+\mathbf{D}^\top v)+(\mathbf{D}^\top u+\mathbf{S}^\top v)$ and
$\mathbf{J}_1^\top e_1=(\mathbf{S}^\top u+\mathbf{D}^\top v)-(\mathbf{D}^\top u+\mathbf{S}^\top v)$.
Consequently the parallelogram identity gives
\begin{align*}
 \frac{\|2\mathbf{J}_0^\top e_0\|^2+\|2\mathbf{J}_1^\top e_1\|^2}{2}
 &=4\|\mathbf{S}^\top u+\mathbf{D}^\top v\|^2
       +4\|\mathbf{D}^\top u+\mathbf{S}^\top v\|^2\\
 &=4\{\|\mathbf{S}^\top u\|^2+\|\mathbf{S}^\top v\|^2+
       \|\mathbf{D}^\top u\|^2+\|\mathbf{D}^\top v\|^2\}\\
 &\quad+8u^\top(\mathbf{S}\mathbf{D}^\top+\mathbf{D}\mathbf{S}^\top)v,
 \end{align*} and
 \begin{align*}\mathbf{S}\mathbf{D}^\top+\mathbf{D}\mathbf{S}^\top
 &=\tfrac14[(\mathbf{J}_0+\mathbf{J}_1)(\mathbf{J}_0-\mathbf{J}_1)^\top
                    +(\mathbf{J}_0-\mathbf{J}_1)(\mathbf{J}_0+\mathbf{J}_1)^\top]\\
 &=\tfrac12(\mathbf{J}_0\mathbf{J}_0^\top-\mathbf{J}_1\mathbf{J}_1^\top).
\end{align*}
It follows that
\begin{align*}
 |2u^\top(\mathbf{S}\mathbf{D}^\top+\mathbf{D}\mathbf{S}^\top)v|
 \le2\tau\|u\|\|v\|
 \le\tau(\|u\|^2+\|v\|^2)=\tau\overline{\mathcal L}.
\end{align*}
Discard the nonnegative $\mathbf{S}$ terms and use
\eqref{eq:fjr-reflected-signal}. This gives an initialized pair
gradient norm at least $2\sqrt{(\nu-\tau)\overline{\mathcal L}}$.
In the pair norm
$\|(a,b)\|_{\rm pair}^2=(\|a\|^2+\|b\|^2)/2$,
the actual and initialized gradient pairs differ by at most
$\sqrt{2\sum_{s=0}^1
           \|(\boldsymbol{\mathsf J}_s-\mathbf{J}_s)^\top e_s\|^2}\le2\varepsilon\sqrt{\overline{\mathcal L}}$, and the reverse triangle inequality proves the conclusion.
\end{proof}

Comparing both marginal covariances with one deterministic reference controls the cancellation term in \eqref{eq:fjr-exact-identity}, while the signal comes from the reflected difference $\mathbf D$ on the selected residual group.

\begin{lemma}[Selecting the first failing iterate]
\label{lem:fjr-first-failure}
For each target group $i$, let the fixed commuting initialization
reflections and independent Bernoulli mask satisfy
Lemma~\ref{lem:rrba-squared-mass}. Suppose an event
$\mathcal E_i(X,M)$, of failure probability at most $\eta_i$,
implies the following assertion. For every pair of actual trajectory
states in their respective parameter neighborhoods whose maximizing
residual group is $i$ in both states,
\begin{equation}
 \|g(\theta)\|^2+\|g(\theta')\|^2
          \ge\lambda[\mathcal L(\theta)+\mathcal L(\theta')].
 \label{eq:fjr-arbitrary-time-pair}
\end{equation}
The two states need not occur at the same iteration. Then the raw
probability that any iterate of the actual trajectory, while inside
its neighborhood, violates $\|g\|^2\ge\lambda\mathcal L$ is at
most $\sum_{i=1}^n\sqrt{\eta_i}$.
\end{lemma}

\begin{proof}
For a seed with a violating iterate inside its neighborhood, choose
the first such iterate and break maximizing-group ties by the
smallest index, a measurable selection. Let $B_i$ be the seed
event that this selection exists and has maximizing group $i$.
If both reflected seeds belong to $B_i$, their selected states
contradict \eqref{eq:fjr-arbitrary-time-pair}, unless
$\mathcal E_i$ fails. Thus Lemma~\ref{lem:rrba-squared-mass} gives
\begin{align*}
 \mathbb P(B_i)^2
 &\le\mathbb P(X\in B_i,\Phi_M^{(i)}X\in B_i)
 \le\mathbb P(\mathcal E_i^c)\le\eta_i,
 \end{align*} and \begin{align*} 
 \Pr\{\text{some local iterate violates the gradient bound}\}
 &=\Pr\left(\bigcup_{i=1}^nB_i\right)
 =\sum_{i=1}^n \Pr(B_i)
 \le\sum_{i=1}^n\sqrt{\eta_i},
\end{align*}
which completes the proof.
\end{proof}

\begin{theorem}[Lower bound on gradient]
\label{thm: gradient lower bound appendix}

Condition on the data event of
Lemma~\ref{lem:isa-geometry}. Let $\eta\in(0,1/2)$ and suppose
the first-feature width condition of
Lemma~\ref{lem:fig-first-layer-frame} holds at failure level
$\eta$, with its constants $\kappa$ and $C_q=2C_z^2$.
Let $c_r=c_z/2$, assume $m\ge nN+N$, and define
\begin{align*}
 \mu=\frac{c_ra_{\rm out}^2dL\sqrt\kappa}{384\pi n^2N}.
\end{align*}
Choose the radius and width so that
Corollary~\ref{cor:cfi-conditional-local-event} holds with failure
$\eta$ for each Gaussian marginal, with
$\|\mathbf{J}_\theta-\mathbf{J}_{\theta^{(0)}}\|_{\rm op}\le E_\rho$ throughout
its radius-$\rho$ ball and $E_\rho^2\le\mu/64$.
Suppose also that the coupled comparison holds at its stated
width and failure level $\eta$, with
$a_{\rm out}^2C_qd\epsilon_{\rm cp}\le\mu$.
Then, under the raw Gaussian initialization, except with
probability at most $\eta+n\sqrt{3\eta}$, every actual projected
GD iterate that belongs to its own radius-$\rho$ ball satisfies
\begin{align*}
 \|\nabla\mathcal L(\theta^{(s)})\|_F^2
       \ge\mu\mathcal L(\theta^{(s)}).
\end{align*}
The statement holds simultaneously over all integer iteration
indices. If initialization is conditioned on spectral acceptance
of probability $p_{\rm acc}>0$, its failure is at most
$(\eta+n\sqrt{3\eta})/p_{\rm acc}$.
\end{theorem}
\begin{proof}
The first-feature event $\mathcal E_Q$ has probability at least
$1-\eta$, and on it we have 
$\mathbf{Q}^\top \mathbf{Q}\succeq\kappa d \mathbf{I}_{nN}$, and 
 \begin{align*}\|q_p\|^2
 &\ge\left(1-\frac\kappa{nNC_z^2}\right)\|\bar{X}_p\|^2
 \ge\frac12 c_z^2d\ge c_r^2d,
 \end{align*} along with 
 $\|q_p\|^2\le C_qd$ and
 $H_q^2:=\frac1{nN}\sum_p\|q_p\|^2\le C_qd$.
 
Fix any $\mathbf{Q}$ in this event and a group $i$ chosen before
the hidden rows are drawn. For $b\in\mathbb R^N$,
\begin{align*}
 b^\top \mathbf{Q}_i^\top(\mathbf{I}-\boldsymbol{\Pi}_{-i})\mathbf{Q}_ib
 &=\inf_{c\in\mathbb R^{nN-N}}\|\mathbf{Q}_ib-\mathbf{Q}_{-i}c\|^2\\
 &\ge\inf_c\kappa d(\|b\|^2+\|c\|^2)
 \ge\kappa d\|b\|^2,\\
 m-\operatorname{rank}\mathbf{Q}&\ge m-nN\ge N.
\end{align*}
Apply Lemma~\ref{lem:pidr-private-dilation} with $v=\kappa d$.
Reflect an independent Bernoulli-$(1/2)$ mask of rows in the
first trained layer using the resulting fixed-group projector.
Conditional on $\mathbf{Q}$, both marginal initializations have the same
Gaussian law. The joint local and coupled-comparison event
$\mathcal E_i$ has failure bounded by
\begin{align*}
 \mathbb P(\mathcal E_i^c\mid \mathbf{Q})
 &\le\mathbb P((\mathcal E_{\rm loc}^{0})^c\mid \mathbf{Q})
      +\mathbb P((\mathcal E_{\rm loc}^{1})^c\mid \mathbf{Q})\\
 &\quad+\mathbb P(\mathcal E_{\rm cp}^c
                \cap\mathcal E_{\rm loc}^{0}
                \cap\mathcal E_{\rm loc}^{1}\mid \mathbf{Q})
 \le\eta+\eta+\eta=3\eta.
\end{align*}
The conclusions of $\mathcal E_i$ hold uniformly over both parameter balls.

Write $\mathbf{J}_0,\mathbf{J}_1$ for the initialized Jacobians and
$\mathbf{D}=(\mathbf{J}_0-\mathbf{J}_1)/2$. Let $\boldsymbol{\mathcal D}_i$ be their deterministic
reflected-difference covariance, including the observation weights
$1/(nN)$. Lemma~\ref{lem:pidr-diagonal-deficit} and the coupled
comparison give that for $p$ in group $i$,
\begin{align*}
 (\boldsymbol{\mathcal D}_i)_{pp}
 &\succeq\frac{a_{\rm out}^2L\|q_p\|\sqrt{\kappa d}}{96\pi nN}\mathbf{I}_d
 \succeq\frac{c_ra_{\rm out}^2dL\sqrt\kappa}{96\pi nN}\mathbf{I}_d,
 \end{align*} while for $p\neq q$ or $p\notin i$, $(\boldsymbol{\mathcal D}_i)_{pq}=0$. Moreover, we have
\[\|\mathbf{D}\mathbf{D}^\top-\boldsymbol{\mathcal D}_i\|_{\rm op}\le\mu,\qquad
 \|\mathbf{J}_0\mathbf{J}_0^\top-\mathbf{J}_1\mathbf{J}_1^\top\|_{\rm op}\le2\mu.\]
Take any two actual states in their respective balls, with
weighted residuals $e_0,e_1$, whose maximizing block is $i$ in
both states. With $u=(e_0+e_1)/2$, $v=(e_0-e_1)/2$, and
$\overline{\mathcal L}=(\|e_0\|^2+\|e_1\|^2)/2$, the
weighted block-loss identities imply
\begin{align*}
 u^\top\boldsymbol{\mathcal D}_i u+v^\top\boldsymbol{\mathcal D}_i v
 &=\frac12\sum_{s=0}^1e_s^\top\boldsymbol{\mathcal D}_i e_s\\
 &\ge\frac{c_ra_{\rm out}^2dL\sqrt\kappa}{192\pi nN}
                  \sum_{s=0}^1\sum_{j=1}^N\|(e_s)_{ij}\|^2\\
 &=\frac{c_ra_{\rm out}^2dL\sqrt\kappa}{192\pi n^2N}
                 [\ell_i(\theta)+\ell_i(\theta')]\ge\frac{c_ra_{\rm out}^2dL\sqrt\kappa}{96\pi n^2N}
                    \overline{\mathcal L}
   =4\mu\overline{\mathcal L}
\end{align*} Thus,
\begin{align*}\|\mathbf{D}^\top u\|^2+\|\mathbf{D}^\top v\|^2
 &\ge u^\top\boldsymbol{\mathcal D}_i u+v^\top\boldsymbol{\mathcal D}_i v
                       -\mu(\|u\|^2+\|v\|^2)
 \ge3\mu\overline{\mathcal L}.
\end{align*}
Here $(e_s)_{ij}$ denotes a weighted residual coordinate.
Lemma~\ref{lem:fjr-compensation}, with parameters
$(\nu,\tau,\varepsilon)=(3\mu,\mu,E_\rho)$, therefore yields
\begin{align*}
 \frac{\|\nabla\mathcal L(\theta)\|^2+
                  \|\nabla\mathcal L(\theta')\|^2}{2}
 &\ge4(\sqrt{2\mu}-E_\rho)^2\overline{\mathcal L}\\
 &\ge4(\sqrt2-1/8)^2\mu\overline{\mathcal L}
 \ge\mu\overline{\mathcal L}.
\end{align*}
This holds at arbitrary, possibly different, iterations of the two runs, so it is \eqref{eq:fjr-arbitrary-time-pair} with $\lambda=\mu$. Lemma~\ref{lem:fjr-first-failure}, applied conditionally on $\mathbf Q$ with $\eta_i=3\eta$, bounds the conditional probability of a violating local iterate by $n\sqrt{3\eta}$, with no union over time. Adding $\mathbb P(\mathcal E_Q^c)\le\eta$ gives the raw bound, and dividing by $p_{\rm acc}$ gives the bound under acceptance.
\end{proof}

\begin{proof}[Proof of Theorem~\ref{theorem: learning error}]
We now choose the radius, gain, width, and step size and combine the
preceding events. Take $k=k_*$ in
Lemma~\ref{lem:fig-first-layer-frame}, and let
$c_*=c_z^2/(768\pi\sqrt{48\pi})$. Thus the lower-bound constant in
Theorem~\ref{thm: gradient lower bound appendix} is
\begin{align*}
 \mu&=\frac{(c_z/2)a_{\rm out}^2dL\sqrt\kappa}{384\pi n^2N}
 =\frac{c_*a_{\rm out}^2dL}{n^2N(k_*+1)^{3/4}}.
\end{align*}
Choose a fixed $\varepsilon_0\in(0,1)$ sufficiently small for the
local lemmas, and select
\begin{align}
 \rho=\min\!\left\{s_{\rm hid},
 \left[\frac{\varepsilon_0}
 {L^3n^2N(k_*+1)^{3/4}
       \log(en^2NL^2(k_*+1)^{3/4})}\right]^{3/2}\right\}, \label{eq:e6-radius-gain}
       \end{align} with 
$a_{\rm out}=cR_{\rm hid}^{-L}\ge
 \frac{64n\sqrt N(k_*+1)^{3/8}}{\rho\sqrt{c_*L}}$. Note that we may take equality in the gain bound. For a sufficiently large fixed
constant $C$, it suffices to take $m\ge Ca_{\rm out}^2\left[d\log(C/\rho)+\log(CnNL/\delta)\right]$, and $h=\frac1{8C_J^2a_{\rm out}^2dL}$, where $C_J,C_E$ dominate the constants of
Corollary~\ref{cor:cfi-conditional-local-event}, including the factor
$\sqrt{C_q}$, and $C$ may depend on the fixed target-norm and spectral-slack
constants, all fixed before sampling.

We verify the radius and width conditions explicitly. Only within this
calculation, abbreviate
$\chi=[n^2N(k_*+1)^{3/4}]^{-1}$,
$\ell=\log(eL^2/\chi)$, and $\eta=(\delta/(64n))^2$.
Since $x\log(e/x)$ is increasing on $(0,1)$ and
$u_\rho=\rho^{2/3}L\le\varepsilon_0\chi/(L^2\ell)$,
\begin{align*}
 L^2u_\rho\log(e/u_\rho)
 &\le\frac{\varepsilon_0\chi}{\ell}
       [\ell+\log\ell+\log(1/\varepsilon_0)]\le\varepsilon_0[2+\log(1/\varepsilon_0)]\chi,\\
 E_\rho^2
 &=C_E^2a_{\rm out}^2d\rho^{2/3}L^4\log(\frac{e}{u_\rho})\le C_E^2\varepsilon_0[2+\log \frac{1}{\varepsilon_0}]a_{\rm out}^2dL\chi
 \le\frac{c_*a_{\rm out}^2dL\chi}{64}=\frac\mu{64}.
\end{align*}
The final inequality and the smallness hypotheses of the local lemmas
hold by choosing $\varepsilon_0$ sufficiently small. This also gives
$0<u_\rho<1$ and $\rho<1$.
The gain bound and the choice of $\rho$ imply
\begin{align*}
 a_{\rm out}^2\ge\frac{4096}{c_*\rho^2L\chi}
 \ge\frac{4096}{c_*\varepsilon_0^3}
             L^8\chi^{-4}\ell^3,\quad
 (nN)^2\kappa^{-2}
 =\left(\frac{48\pi}{c_z^2}\right)^2
            n^2N^2(k_*+1)^3
 \le C\chi^{-4},
 \end{align*}
 and thus, we have 
$\frac1{u_\rho a_{\rm out}^2}\le\frac{c_*}{4096}\rho^{4/3}\chi\le C$ and
 \begin{align*}\left[\frac{2048C_{\rm pr}^2(L+1)^3C_q}
                   {c_*L\chi}\right]^4
 &\le C L^8\chi^{-4}\le Ca_{\rm out}^2.
\end{align*}
Moreover $\log(1/\eta)=2\log(64n/\delta)$, so
$d+\log(512(nN)^2(L+1)^2/\eta)$ is at most a fixed multiple of
$d\log(C/\rho)+\log(CnNL/\delta)$. Increasing $C$ therefore gives, simultaneously, that $m\ge nN+N$, and \[m\ge\left(\frac{128nNC_z^2}{\kappa}\right)^2\log\frac{2(nN)^2}{\eta},\quad  mu_\rho\ge C\left[d+\log\frac{512nNL^2}{\eta}\right],\]
 which in turn gives that $m\ge17408(L+1)^2\log\frac{8nN(L+1)}\eta$, $m\ge\max\left\{d,2\log(2/\eta),\frac{16}{d}\log(2/\eta)\right\}$, and 
$m\ge32C_z^2a_{\rm out}^2d(1+\sqrt{2\log(nN/\eta)/d})^2$. The same width satisfies the four spectral-acceptance bounds in
\eqref{eq:e1-acceptance-width}. For the coupled comparison, let
$t=2d\log9+\log(512(nN)^2(L+1)^2/\eta)$. The last bound on the
fourth power above gives
\begin{align*}
 m&\ge t\max\left\{[512(L+1)]^2,
 \left[\frac{2048C_{\rm pr}^2(L+1)^3C_q}{c_*L\chi}\right]^4\right\},\\
 a_{\rm out}^2C_qd\epsilon_{\rm cp}
 &\le2048C_{\rm pr}^2a_{\rm out}^2C_qd(L+1)^3(t/m)^{1/4}
 \le c_*a_{\rm out}^2dL\chi=\mu.
\end{align*}
At equality in the gain condition,
$\rho^{-1}$, $a_{\rm out}$, and the sufficient width are polynomial in
$n,N,d,L,g^{-1}$ and $\log(1/\delta)$, up to logarithmic factors.
None depends on $\epsilon_{\rm train}$.

We next combine the probability events. Lemma~\ref{lem:isa-geometry}
gives a data event with failure at most
$\delta_{\rm data}$ as given there. On that event the inputs have norms
in $[c_z\sqrt d,C_z\sqrt d]$, the targets have norms at most $3\sqrt d$,
and $|\langle u_p,u_q\rangle|\le1-g$ for $p\ne q$. In particular,
$(1-g)^{k_*+1}\le e^{-g(k_*+1)}\le(2nN)^{-1}$.
Consequently Theorem~\ref{thm: gradient lower bound appendix} gives the lower bound at every local iterate with raw conditional failure at most $\eta+n\sqrt{3\eta}$. Keep also the base run's local event and the feature, output-normalization and initialized-prediction events of Section~\ref{subsection: random initialization lemmas}, each with failure at most $\eta$. By Lemma~\ref{lem:e1-initialized-predictions} they give $\mathcal L_0\le16d$. Conditional on the data event, the union bound therefore gives failure
probability at most $(\eta+n\sqrt{3\eta})+4\eta=5\eta+n\sqrt{3\eta}$.
These probabilities are under the Gaussian law. Spectral acceptance
has probability at least $1/2$ by Lemma~\ref{lem:e1-spectral-acceptance}. So, the conditional initialization failure is at most
\begin{align*}
 \frac{5\eta+n\sqrt{3\eta}}{\mathbb P(\mathcal E_{\rm acc})}
 &\le 2[5\eta+n\sqrt{3\eta}]
 =\frac{10\delta^2}{4096n^2}+\frac{\sqrt3\,\delta}{32}
 \le\delta.
\end{align*}
Acceptance is independent of the data, so the joint success probability
is at least $1-\delta-\delta_{\rm data}$. Now, we verify containment and descent on this event. The gain
condition, initial loss bound, and local Jacobian estimate imply
$\frac{8\sqrt{\mathcal L_0}}{\sqrt\mu}
 \le\frac{32}{a_{\rm out}\sqrt{c_*L\chi}}\le\rho/2$, and 
$\frac\mu{\overline J^2}=\frac{c_*\chi}{C_J^2}\le4,
 h=\frac1{8\overline J^2}$, and $E_\rho^2\le\mu/64$.
 
Lemma~\ref{lem:stay-in-neighborhood} first proves feasibility and locality
of each proposed step, and then applies the Young-inequality estimate.
Its induction yields, for every $K\ge0$,
\begin{align*}
 \|\theta^{(K)}-\theta^{(0)}\|_F
 &\le\sum_{s<K}\|\theta^{(s+1)}-\theta^{(s)}\|_F\le\rho/2,\\
 \mathcal L_K
 &\le(1-h\mu/4)^K\mathcal L_0\le16d\left(1-\frac{c_*}{32C_J^2n^2N(k_*+1)^{3/4}}\right)^K,
 \end{align*} and \begin{align*}
 K\ge\frac{32C_J^2}{c_*}n^2N(k_*+1)^{3/4}
                        \log\frac{16d}{\epsilon_{\rm train}} \implies \mathcal L_K\le\epsilon_{\rm train}.
\end{align*}
Taking $c_0=c_*/(32C_J^2)$ proves the result. In the independent-source
experiment $k_*+1=O((1-T)^{-2}\log(2nN))$. For shared sources the same
calculation uses $k_*+1=O(g^{-1}\log(2nN))$ and accounts for the mesh spacing.
\end{proof}

\section{Proofs of the sampling guarantees}\label{app:sampling}

For $\pi_0=\mathcal N(0,I_d)$ and $\pi_1$ supported on $[0,1]^d$, write $X_t=(1-t)G+tY$, $G\sim\pi_0$ independent of $Y\sim\pi_1$. Let $\pi_t=\operatorname{Law}(X_t)$ and $v^*(x,t)=\mathbb E[Y-G\mid X_t=x]$. For any smooth compactly supported test function $\phi$,
\[
 \frac{\mathrm{d}}{\mathrm{d}t}\mathbb E\phi(X_t)
  =\mathbb E\langle\nabla\phi(X_t),Y-G\rangle
  =\int \langle\nabla\phi(x),v^*(x,t)\rangle\,\pi_t(\mathrm{d}x).
\]
Consequently $\pi_t$ is the law of the $v^*$ ODE starting from $\pi_0$ on $[0,T]$. To see uniqueness of this flow representation, let $s=1-t$ and $m_t(x)=\mathbb E[Y\mid X_t=x]$. The Gaussian posterior gives $v^*=(m_t(x)-x)/s$. Differentiating its normalized Gaussian weights gives $\nabla_x v^*=t\operatorname{Cov}(Y\mid X_t=x)/s^3-I_d/s$. The conditional covariance has operator norm at most $d$. Thus $v^*$ has a finite spatial Lipschitz bound on each $[0,T]$, has at most linear growth, and is smooth on this interval. Transporting test functions by its inverse flow in the preceding identity gives uniqueness.

Suppose a learned field $f$ is continuous and globally $L_x$-Lipschitz in space on $[0,T]$. Set
\[
 \mathcal E_T(f)=\frac1T\int_0^T\mathbb E_{X\sim\pi_t}\|f(X,t)-v^*(X,t)\|^2\,\mathrm{d}t .
\]
Initialize the $f$ and $v^*$ flows at the same Gaussian point. Subtract their equations, adding and subtracting $f$ on the true path. Gronwall's inequality, Minkowski's integral inequality, and Cauchy--Schwarz then give
\begin{equation}
 W_2(\pi_T^f,\pi_T)
 \le\int_0^T e^{L_x(T-t)}
       \big(\mathbb E_{\pi_t}\|f-v^*\|^2\big)^{1/2}\mathrm{d}t
 \le T e^{L_xT}\sqrt{\mathcal E_T(f)} .\label{eq:flow-pop-stability}
\end{equation}
This expression uses the learned field's spatial stability and averages the velocity error under the interpolations. The coupling $(X_T,Y)$ gives $W_2(\pi_T,\pi_1)\le(1-T)\sqrt{\mathbb E\|G-Y\|^2}\le(1-T)\sqrt{2d}$.

\subsection{Euler error on uniform and adaptive meshes}
For this numerical comparison, suppose additionally that $\|f(x,t)\|\le K$ and $\|f(x,t)-f(x,s)\|\le\int_s^t a(r)\,\mathrm{d}r$ for $0\le s\le t\le T$, with $a\ge0$ integrable. Let $q(t)=L_xK+a(t)$. Couple the exact and Euler flows from the same Gaussian and interpolate each Euler step linearly. Inside interval $j$, the interpolated Euler state moves by at most $K(t-t_{j-1})$ from its starting point. The local drift error at that state is bounded by $\int_{t_{j-1}}^t q(r)\,\mathrm{d}r$. Applying Gronwall and integrating gives
\begin{equation}
 W_2(\pi_T^{\rm Euler},\pi_T^f)
 \le e^{L_xT}\sum_{j=1}^N\int_{t_{j-1}}^{t_j}(t_j-r)q(r)\,\mathrm{d}r .\label{eq:flow-mesh}
\end{equation}
When $a\equiv L_t$, the bound is $e^{L_xT}(L_xK+L_t)\sum_jh_j^2/2$, or $e^{L_xT}(L_xK+L_t)T^2/(2N)$ on a uniform mesh. Together with \eqref{eq:flow-pop-stability} and the terminal coupling this yields a conditional population-error bound for the sampler. More generally, if $q$ is positive and nondecreasing, choose the $N$ intervals to have equal $\int\sqrt q$. For every interval $[u,v]$,
\[
 \int_u^v(v-r)q(r)\,\mathrm{d}r
 =\int_{u\le r\le s\le v}q(r)\,\mathrm{d}r\,\mathrm{d}s
 \le\frac12\left(\int_u^v\sqrt{q(r)}\,\mathrm{d}r\right)^2.
\]
It follows that \eqref{eq:flow-mesh} is at most $e^{L_xT}(\int_0^T\sqrt q)^2/(2N)$. So, if $a(t)=\gamma_U(1-t)^{-4}$, this is bounded by
\[
 \frac{e^{L_xT}}{2N}
 \left[T\sqrt{L_xK}+\sqrt{\gamma_U}\big((1-T)^{-1}-1\big)\right]^2 .
\]
The numerical cost thus depends on the regularity of the learned field as $T\to1$.

\section{Lower Bounds for the Trained Sampler}
\label{app:gd-terminal}

\subsection{A terminal lower bound from rotations fixing the target observations}
\label{app:rotation-terminal}

\begin{proposition}[Terminal error for an anisotropic product distribution]
\label{prop:rotation-terminal}
Let $d$ be even, $n<d/2$ and $k=d/2-n$. Let $\pi_1$ have independent coordinates, uniform on $[1/4,3/4]$ (standard deviation $\sigma_1=1/(4\sqrt3)$) in the first $d/2$ coordinates and on $[3/8,5/8]$ ($\sigma_2=1/(8\sqrt3)$) in the rest. Train the network of Section~\ref{sec:hidden-gd} with either design, stop at a fixed iteration or a finite stopping time determined by the losses, and let $P_T$ be the terminal law, given the training draws and initialization, of the ODE or of an Euler sampler on any grid ending at $T$. For every realization of the targets,
\[
 \Pr\!\left\{W_2(P_T,\pi_1)\ge
 \sqrt{k/2}\,(\sigma_1-\sigma_2)\ \middle|\ Y_1,\ldots,Y_n\right\}\ge\tfrac12 .
\]
over the Gaussian training sources and the accepted initialization.
\end{proposition}

\begin{proof}
Fix the targets and let $V=\operatorname{span}\{Y_1,\ldots,Y_n\}$. Choose $k$-dimensional subspaces $E,F\perp V$ of the first and second coordinate blocks, and let $R$ exchange orthonormal bases of $E$ and $F$ and fix $(E\oplus F)^\perp$. Then $R$ is an orthogonal involution and $RY_i=Y_i$ for every $i$.

In a second run rotate every training source by $R$, replace $A$ by $AR^\top$ and $W_{L+1}$ by $RW_{L+1}$, and keep the time column and hidden matrices. This preserves the conditional law of sources, initialization and acceptance. Since $f'(Rx,t)=Rf(x,t)$ and $Y_i-RG=R(Y_i-G)$, the losses agree as functions of the hidden parameters, so the iterates and any loss-based stopping rule agree. Starting the second sampler at $R$ times the first rotates the trajectories, so the two terminal laws $P_T$ and $R_\#P_T$ have the same law given the targets.

For any coupling $(X,Y)$ of $\pi_1$ and $R_\#\pi_1$, centering and the reverse triangle inequality give
\[
 \mathbb E\|P_E(X-Y)\|^2
 \ge\left(\sqrt{\operatorname{tr}\operatorname{Cov}(P_E X)}
            -\sqrt{\operatorname{tr}\operatorname{Cov}(P_E Y)}\right)^2
 = k(\sigma_1-\sigma_2)^2.
\]
The same holds on $F$, so $W_2(\pi_1,R_\#\pi_1)\ge\sqrt{2k}(\sigma_1-\sigma_2)$. Since $R^2=I$, $W_2(P_T,\pi_1)+W_2(R_\#P_T,\pi_1)\ge W_2(\pi_1,R_\#\pi_1)$, and the two runs have the same conditional law.
\end{proof}

Theorem~\ref{thm:gd-terminal-counterexample} follows with $d=4n$, $N=n$ and $T=1-1/n$, where $k=n$ and $\sqrt{n/2}(\sigma_1-\sigma_2)=\sqrt n/(8\sqrt6)$, by a union bound with Theorem~\ref{theorem: learning error} at $\delta=1/n$ (the targets satisfy $\|Y_i\|\ge\sqrt d/4$).

\subsection{Euler sampling for a point target}

\begin{proposition}[A terminal lower bound for the hidden-layer GD iterate]
\label{prop:point-terminal}
Let $\pi_1=\delta_b$ for $b\in[0,1]^d$. Condition on the training data in
Section~\ref{sec:hidden-gd}, and let $f$ be any fixed checkpoint of its
projected GD algorithm, at any width. Set
$S=\operatorname{span}(\{b\}\cup\{U_{ij}\}_{i,j})$ and
$q=d-\dim S$. From an independent $Z_0\sim\mathcal N(0,I_d)$, run
$B\le q$ Euler steps on any fixed grid, and write $\nu_f$ for the
terminal law conditional on $f$. For $q>0$ and $0<\epsilon<1$,
\[
 \Pr_{\rm init}\!\left\{W_2^2(\nu_f,\delta_b)\ge(1-\epsilon)q
                 \mid\text{training data}\right\}
 \ge 1-\frac{B}{q\epsilon}.
\]
The same holds at a stopping time determined by the losses.
\end{proposition}
\begin{proof}
Let $P$ project onto $S^\perp$. Independently draw $O$ uniformly from
the orthogonal group on $S^\perp$ and extend it by the identity on $S$.
Replacing the readout $G$ by $OG$ preserves its law and the acceptance event and rotates every field by $O$. The losses agree since $OU_{ij}=U_{ij}$, and $O^\top O$ cancels in backpropagation, so $Of$ and $f$ have the same conditional law.
Fix $f$ and a start $z$. Each Euler step for $Of$ uses $O$ only through $Oa$, $a=Pf(Z_j,t_j)$. Revealing $O$ one direction per step, each image is uniform on the sphere orthogonal to the previous ones, so the span $V_B$ of the images, which contains each queried $Oa$, is a uniform $B$-dimensional subspace of $S^\perp$ given $f,z$.

It follows that $P(Z_B-z)\in V_B$. Since $Pb=0$,
$\|Z_B-b\|^2\ge\|Pz\|^2-\|\Pi_{V_B}Pz\|^2$. For each $z$, orthogonal
invariance gives $\mathbb E_O\|\Pi_{V_B}Pz\|^2=(B/q)\|Pz\|^2$.
Consequently $C(O)=\mathbb E_{Z_0}\|\Pi_{V_B}PZ_0\|^2$ has
$\mathbb E_O C(O)=B$, and $W_2^2(\nu_{Of},\delta_b)\ge q-C(O)$.
Markov's inequality and the equality in law of the two fields give the
claim. Since $V_B$ has the same law for every start, $\|\Pi_{V_B}PZ_0\|^2\sim\chi_B^2$, and Jensen's inequality gives $\mathbb E_O e^{\lambda C(O)}\le(1-2\lambda)^{-B/2}$
for $0<\lambda<1/2$.
\end{proof}

For $b=\tfrac12\mathbf1$, $d=8n$, $n$ shared paths, $N=n$ and $B=n$ Euler steps to $T=1-1/d$, we have $q\ge6n$, and $\lambda=1/3$ gives squared terminal error at least $3d/8$ with probability at least $1-(\sqrt3/e)^n$. With Theorem~\ref{theorem: learning error} at $\delta=1/n$, this holds jointly with $\mathcal L_{\rm emp}\le1/n$ with probability tending to one, while the exact velocity $(b-x)/(1-t)$ gives $(1-T)^2(d+\|b\|^2)=5/(4d)$.

For one Euler step, positive homogeneity gives an obstruction at fixed $d$ with any number of targets. With $Z_0=R\Theta$, $R=\|Z_0\|$, the terminal point is $R(\Theta+Tv(\Theta,0))$, and minimizing $\mathbb E_R\|R u-b\|^2$ over $u$ for each direction gives
\[
 W_2^2(\nu_v,\delta_b)\ge
 \left(1-\frac{(\mathbb E R)^2}{d}\right)\|b\|^2 .
\]
The coefficient is positive since $\mathbb E R^2=d$ and $\operatorname{Var}R>0$.

\section{Numerical experiments on flow-matching samplers}\label{experiments}

The following experiments measure how training-set size, optimization time, dimension, and the number of integration steps affect samples from a learned flow on clustered synthetic targets. The plots report a Wasserstein error denoted by $W_2(\widehat\rho_n^{\rm FM},\mu)$, where $\mu=\pi_1$ is the target and $\widehat\rho_n^{\rm FM}$ is the generated law. The six figures report the original synthetic runs. Corollary~\ref{cor:all-layers} concerns a schedule that chooses the numbers of training and Euler steps as functions of the number of targets. The sweeps below vary these quantities one at a time and report the resulting finite-sample errors. Our experiment code is linked at \url{https://github.com/emiletimothy/E2E_Flow_Matching.git}.

\begin{figure}[htbp]
    \centering
    \includegraphics[width=.6\linewidth]{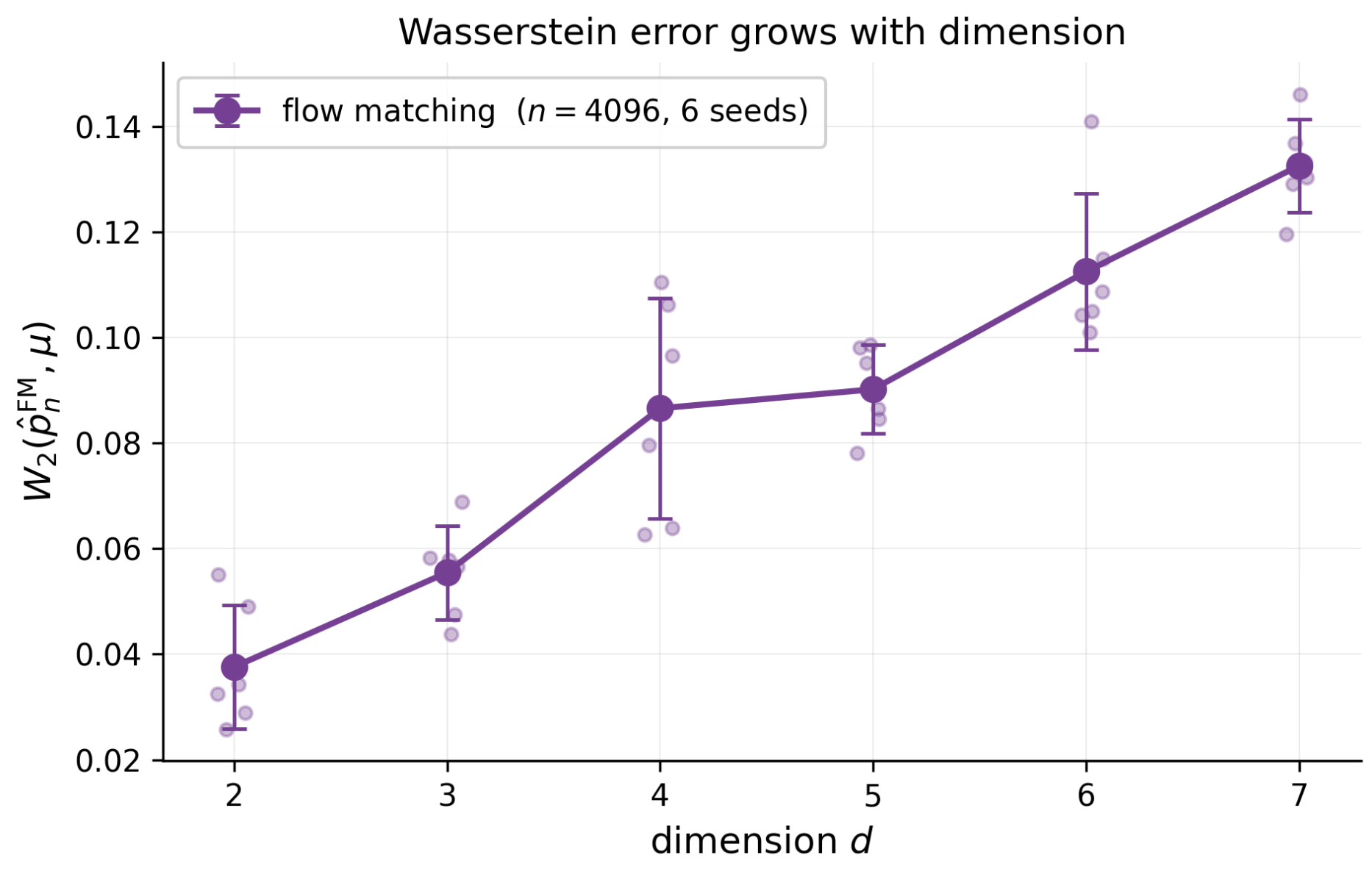}
    \caption{Terminal Wasserstein error for $d=2,\ldots,7$, with $4096$ training points and six seeds each.}
    \label{fig:exp-dimension}
\end{figure}

\begin{figure}[htbp]
    \centering
    \includegraphics[width=.7\linewidth]{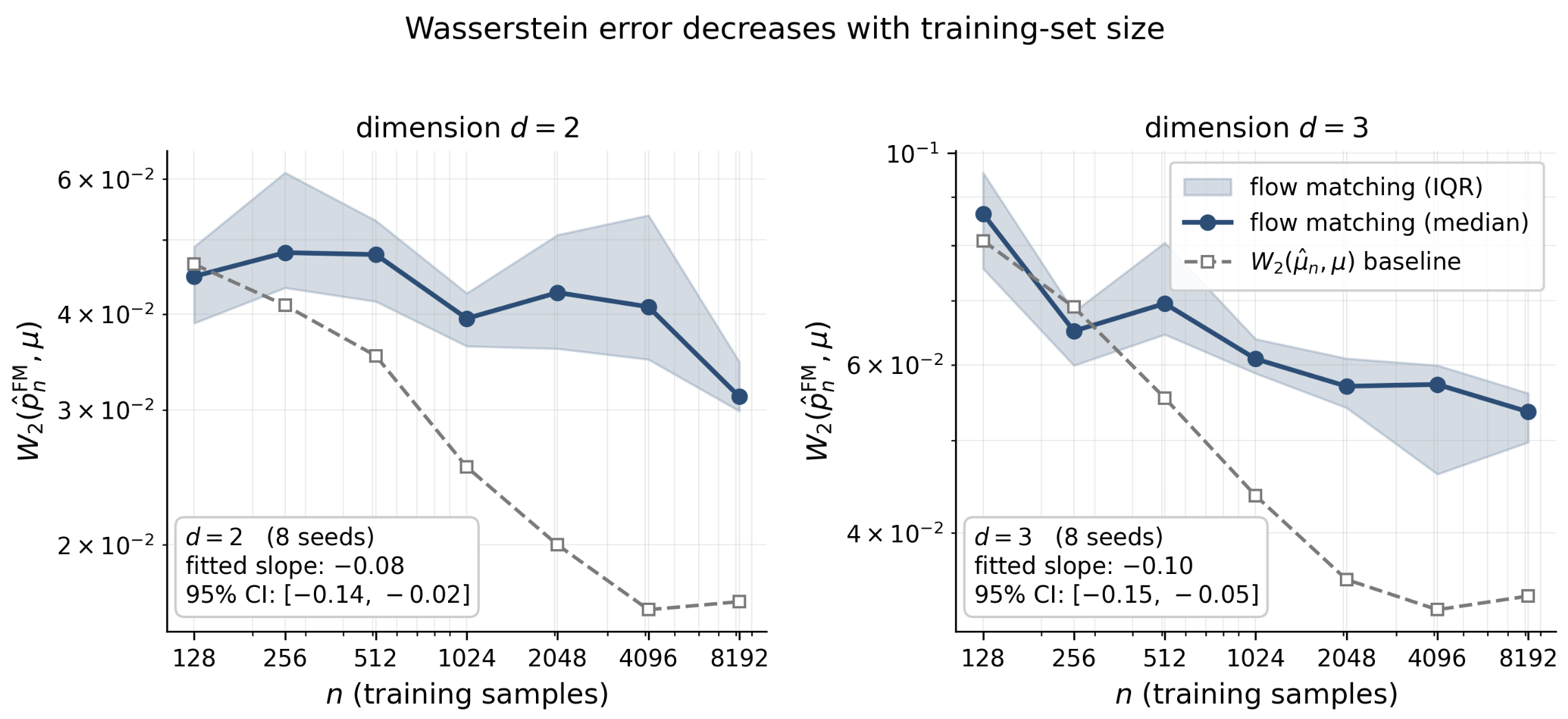}
    \caption{Sample-size sweep in $d=2$ and $d=3$. The learned sampler and the empirical training measure are compared with the same target. Annotations give fitted slopes with confidence intervals.}
    \label{fig:exp-sample-size}
\end{figure}

\textbf{Dimension and sample size.}
With $n=4096$ training observations and six seeds per dimension, the reported error increases from approximately $0.04$ in dimension two to $0.13$ in dimension seven (Figure~\ref{fig:exp-dimension}). At fixed dimension, increasing the training-set size from $128$ to $8192$ generally reduces the error (Figure~\ref{fig:exp-sample-size}). The fitted log-log slopes are $-0.08$ in two dimensions and $-0.10$ in three. Each panel shows the median and interquartile range across eight seeds. These slopes describe the observed range of sample sizes. The dashed curve gives the reported discrepancy $W_2(\widehat\mu_n,\mu)$ of the empirical training distribution. At the largest sample sizes, both learned flows exceed this comparator.

\begin{figure}[htbp]
    \centering
    \includegraphics[width=.6\linewidth]{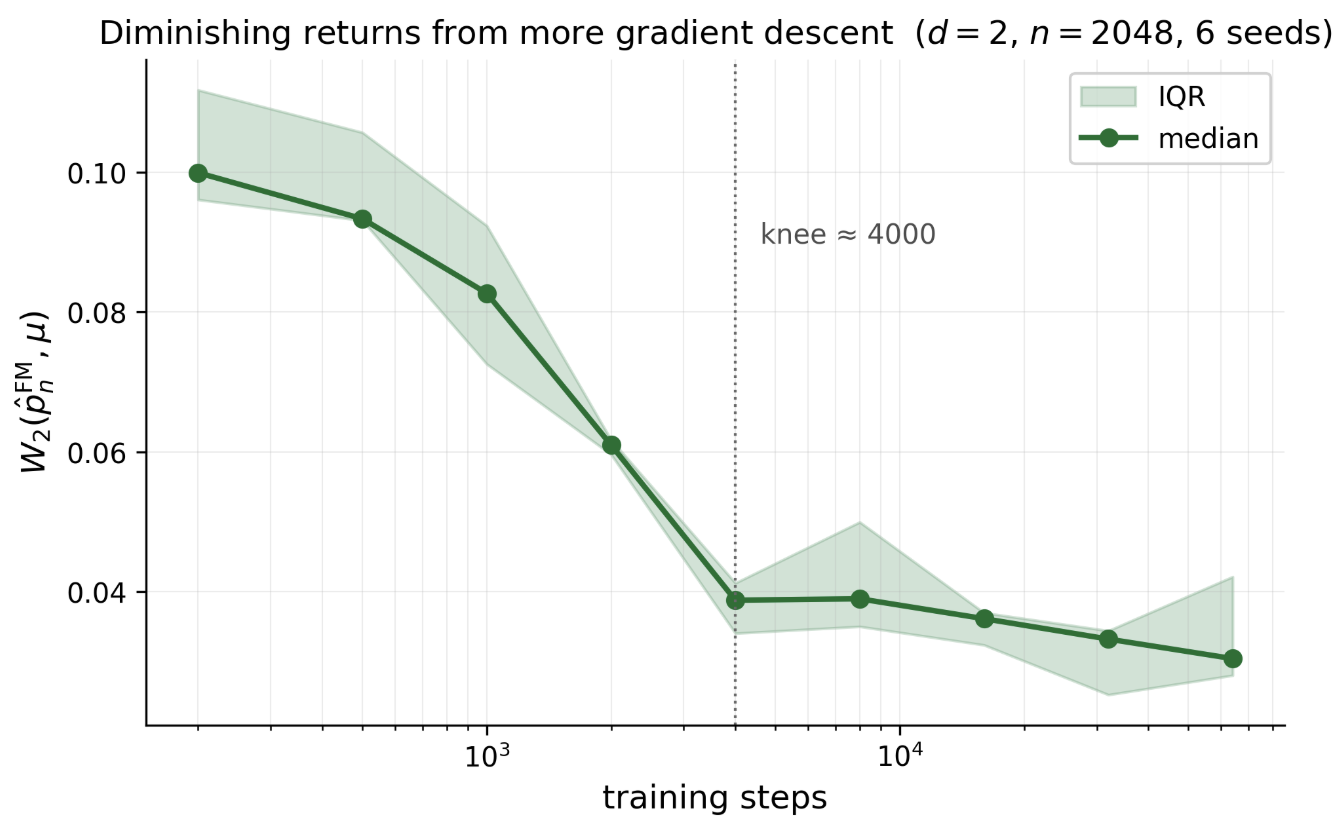}
    \caption{Terminal Wasserstein error versus training iterations in a two-dimensional experiment with $2048$ training observations. Line and band show the median and interquartile range over six seeds.}
    \label{fig:exp-training}
\end{figure}

\begin{figure}[htbp]
    \centering
    \includegraphics[width=0.9\linewidth]{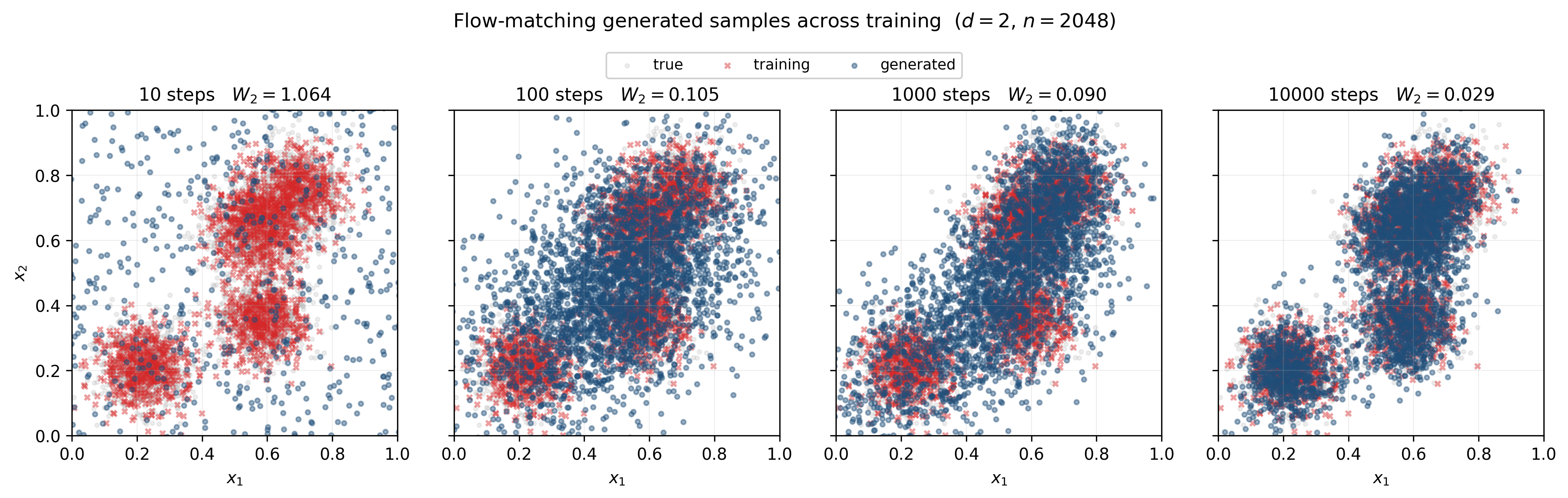}
    \caption{Target, training, and generated points in the two-dimensional training run. Each panel labels the checkpoint and its reported Wasserstein error.}
    \label{fig:exp-training-samples}
\end{figure}

\textbf{Training iterations.}
For $d=2$ and $n=2048$, the median terminal error falls rapidly during the early iterations, followed by smaller improvements beyond roughly $4000$ steps (Figure~\ref{fig:exp-training}). In the illustrated run, the error is $1.064$, $0.105$, $0.090$, and $0.029$ after $10$, $100$, $1000$, and $10000$ steps, respectively (Figure~\ref{fig:exp-training-samples}). The generated points initially spread across the plotting window and progressively concentrate around the target clusters. The ordinate measures sample quality after integration. The empirical regression loss is a different observable.

\begin{figure}[htbp]
    \centering
    \includegraphics[width=.5\linewidth]{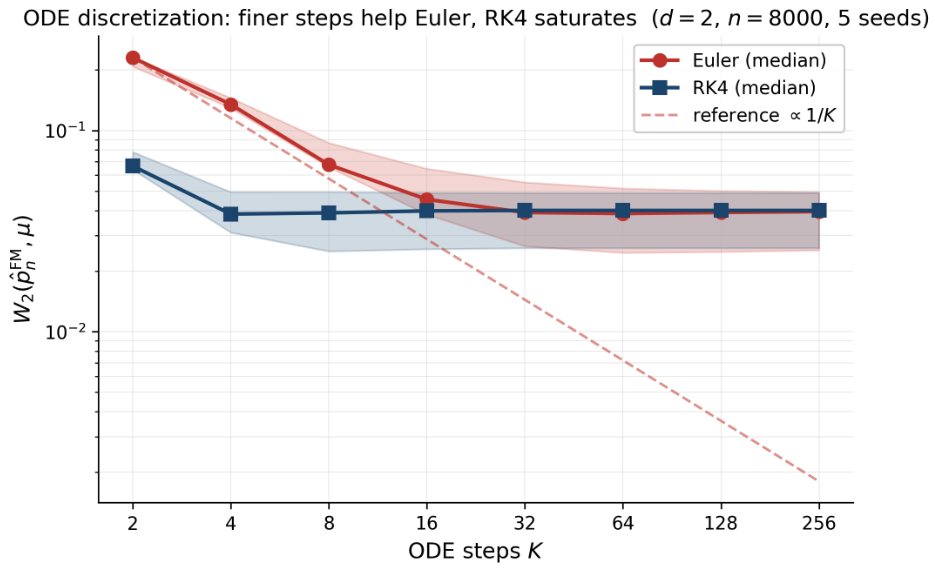}
    \caption{Terminal Wasserstein error against the number of integration steps. The curves show median errors for Euler and RK4 over five seeds.}
    \label{fig:exp-integration}
\end{figure}

\textbf{Numerical integration.}
Figure~\ref{fig:exp-integration} compares Euler and classical fourth-order Runge--Kutta integration with $2$ to $256$ steps, with $d=2$, $n=8000$, and five seeds. Euler benefits from refining the coarse grid and approaches the same terminal error as RK4 at finer resolutions. RK4 reaches this range in fewer steps. Each RK4 step uses four velocity evaluations, compared with one for Euler. The dashed $1/K$ guide illustrates first-order scaling for $K$ steps. The error also includes learning error.

\begin{figure}[htbp]
    \centering
    \includegraphics[width=.5\linewidth]{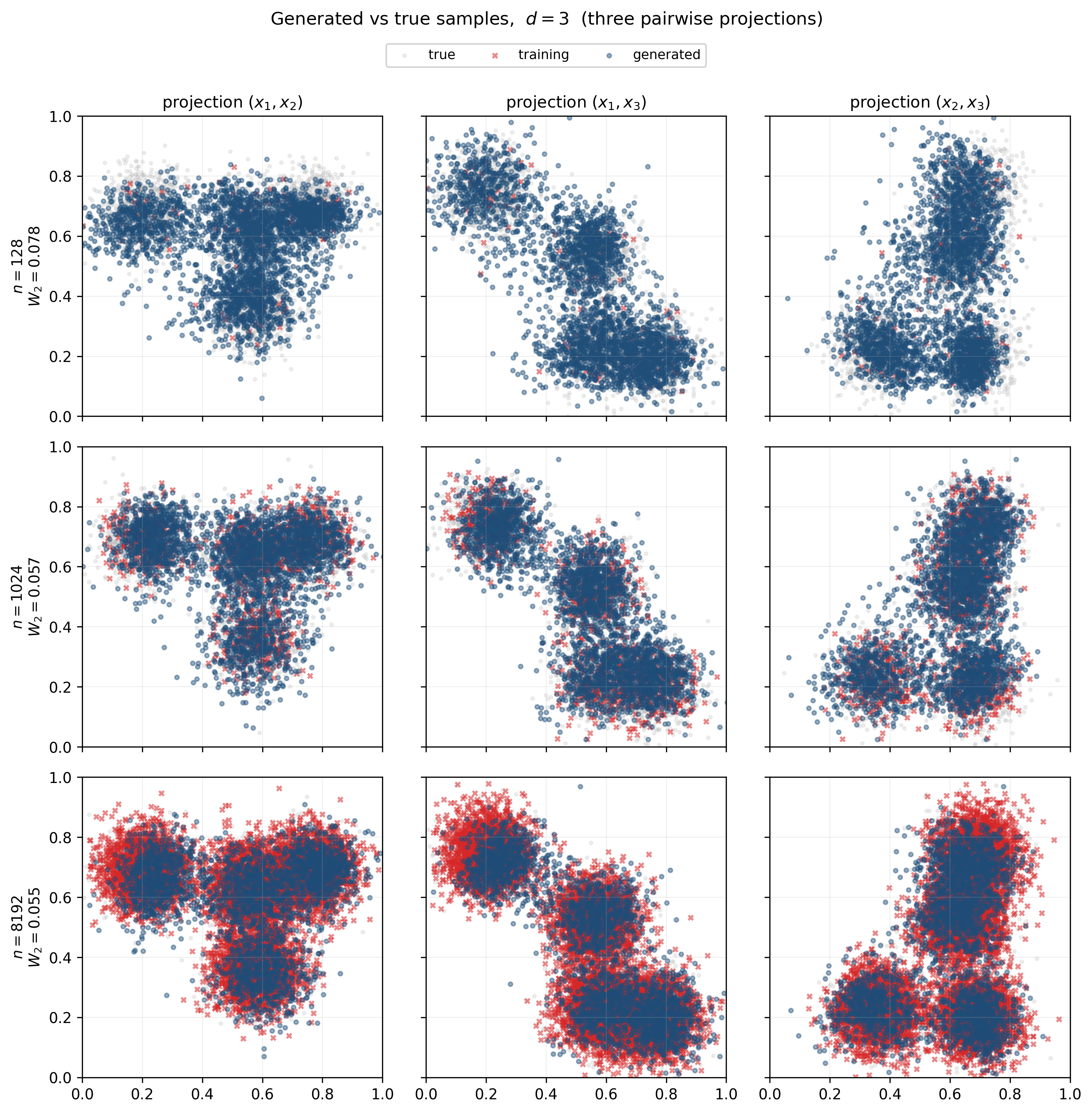}
    \caption{Three pairwise projections of target, training, and generated samples in $d=3$. Rows correspond to $128$, $1024$, and $8192$ training observations.}
    \label{fig:exp-data-samples}
\end{figure}

\textbf{Generated samples in three dimensions.}
Figure~\ref{fig:exp-data-samples} shows each coordinate pair for three training-set sizes. The generated points capture the main cluster structure at $n=128$, and the reported errors are $0.078$, $0.057$, and $0.050$ for $n=128$, $1024$, and $8192$. The projections show where the training and generated points concentrate and complement the reported scalar errors.

\end{document}